\documentclass{article}

\input{glyphtounicode}
\usepackage{cmap}
\usepackage[utf8]{inputenc}
\usepackage[T1]{fontenc}
\usepackage[protrusion=true,expansion=false]{microtype}
\AtBeginDocument{\spaceskip=0.33em plus 0.22em minus 0.04em\xspaceskip=0.42em plus 0.26em minus 0.04em}
\usepackage{graphicx}
\usepackage{booktabs}
\usepackage{amsmath,amssymb,amsthm,mathtools}
\usepackage{xcolor}
\usepackage{array}
\usepackage{enumitem}
\usepackage{accsupp}
\PassOptionsToPackage{hyphens}{url}
\usepackage{url}
\usepackage{xurl}

\usepackage[hyperfootnotes=false]{hyperref}
\usepackage[preprint]{icml2027}
\hypersetup{pdfsubject={Preprint},pdfauthor={Hongyi Luo, Qing Cheng, Daniel Cremers, Liqiu Meng}}
\makeatletter
\renewcommand{\printAffiliationsAndNotice}[1]{\global\icml@noticeprintedtrue%
  {\let\thefootnote\relax\footnotetext{\hspace*{-\footnotesep}\Notice@String}}%
}
\makeatother
\usepackage[capitalize,noabbrev]{cleveref}

\makeatletter
\AtBeginDocument{\let\icml@origurl\url\renewcommand{\url}[1]{\,\icml@origurl{#1}}}
\makeatother

\theoremstyle{plain}
\newtheorem{theorem}{Theorem}
\newtheorem{proposition}{Proposition}
\newtheorem{corollary}{Corollary}
\newtheorem{apptheorem}{Theorem}[section]
\newtheorem{appproposition}[apptheorem]{Proposition}
\newtheorem{appcorollary}[apptheorem]{Corollary}
\newtheorem{lemma}{Lemma}[section]
\theoremstyle{definition}

\theoremstyle{remark}
\newtheorem{remark}{Remark}[section]
\newtheorem{example}{Example}[section]
\crefname{apptheorem}{Theorem}{Theorems}
\crefname{appproposition}{Proposition}{Propositions}
\crefname{appcorollary}{Corollary}{Corollaries}

\newenvironment{restatement}[1]{%
  \par\medskip\noindent\textbf{#1.}\ \itshape
}{\par\medskip}

\DeclareMathOperator{\Var}{Var}
\DeclareMathOperator{\Cov}{Cov}
\DeclareMathOperator{\TV}{TV}
\newcommand{\E}{\mathbb{E}}
\newcommand{\R}{\mathbb{R}}
\newcommand{\1}{\mathbf{1}}
\newcommand{\SE}{\mathrm{SE}}
\newcommand{\MSE}{\mathrm{MSE}}
\DeclareRobustCommand{\OneFit}{\mbox{\BeginAccSupp{method=escape,ActualText=OneFit}\textsc{OneFit}\EndAccSupp{}}}
\newcommand{\SEmult}[1][K,b]{(1+\mu_{#1})^{1/2}}
\newcommand{\mK}{m_K}
\newcommand{\hOF}[1][c]{h_{\mathrm{OF}}(#1)}
\newcommand{\hOFdef}{h_{\mathrm{OF}}}
\newcommand{\naivese}{s_0}
\newcommand{\ofse}{s_{\mathrm{OF}}}
\newcommand{\stopthresh}{2.05\,s_0}
\newcommand{\snx}[2]{s_{#1}(#2)}
\newcommand{\codereponote}{the open-source repository at \url{https://github.com/bghjmn32/onefit-cv} provides the verified Lean~4 declarations listed in Table~\ref{tab:formal-map} ($3$ standard axioms, $0$ \texttt{sorry}, verified by Lean~4, \texttt{leanchecker}, and \texttt{nanoda}) together with the \texttt{cvtrace} package, frozen experimental archives, arithmetic certificates, and deterministic reproduction scripts}
\icmltitlerunning{One More Fit Can Eliminate Variance Overestimation in Model Comparison}

\begin{document}

\twocolumn[{
\icmltitle{One More Fit Can Eliminate Variance Overestimation\texorpdfstring{\\}{ }in Cross-Validated Model Comparison}

\vspace{-0.08in}
\begin{center}
{\normalsize\textbf{Hongyi Luo}\textsuperscript{1}\quad \textbf{Qing Cheng}\textsuperscript{1,2}\quad \textbf{Daniel Cremers}\textsuperscript{1,2}\quad \textbf{Liqiu Meng}\textsuperscript{1}}\\[4pt]
{\small \textsuperscript{1}TU M\"unchen, Munich, Germany\quad \textsuperscript{2}MCML (Munich Center for Machine Learning), Munich, Germany}\\[2pt]
{\small\texttt{\{hongyi.luo, qing.cheng, cremers, liqiu.meng\}@tum.de}}\\[2pt]
{\small Code: \url{https://github.com/bghjmn32/onefit-cv}}
\end{center}

\icmlkeywords{Cross-Validation, Model Comparison, Variance Estimation, Statistical Inference, Stability}

\vskip 0.14in
}]

\printAffiliationsAndNotice{}

\begin{abstract}
A standard cross-validation table scores each observation once, making a benign fold-wide shift in paired loss differences nearly indistinguishable from cross-fold error coupling. Keeping the original risk-difference estimate and realized fold-average target unchanged, any nonnegative table-only estimator with global expected variance control across symmetric algorithms incurs a worst-case expected variance ratio of at least about 4.52 on 10-fold additive shifts with 200 observations per fold. Adding one prespecified overlapping fit per model (\OneFit{}) scores selected observations twice so differencing and within-cell centering cancel fold-wide shifts, preserving global expected variance control while remaining exact in expectation on additive shifts. In five-fold Gaussian nested least squares with two added variables and unknown signal across the unit ball, \OneFit{} achieves certified uniform asymptotic coverage and adaptive expected length without estimating the signal. Across tabular, classification, and sparse regression benchmarks, \OneFit{} repairs severe undercoverage of standard within-fold intervals, increases directional detections over no-refit bounds sharing the same global variance guarantee, and retains most detections of nested cross-validation at a small fraction of its refitting cost.
\end{abstract}
\newpage

\section{Introduction}
\label{sec:intro}
When a candidate beats a baseline in $K$-fold cross-validation~\citep{stone1974cross,geisser1975predictive,arlot2010survey,bouthillier2021accounting,erickson2025tabarena}, practitioners need reliable uncertainty bounds for the fitted models' lead. Standard practice averages paired out-of-fold loss differences into $\hat\Delta$ and pairs it with average within-fold variance $\hat D$ to form $\hat\Delta \pm 1.96\,s_0$, where $s_0 = (\hat D/N)^{1/2}$. Because training sets share $(K-2)/K$ of the sample, cross-fold error covariance $C$ can push scaled MSE $V = D + C$ well above $D$~\citep{bengio2004no,bayle2020cross,bates2024cross,bayle2026relative}.

Reading only the initial $K$-fold table scores each validation point once. A fold-wide shift in paired loss differences shifts fold risk equally and cancels from error ($C=0$), whereas observation-varying perturbations induce cross-fold coupling up to $\mu_{K,b} D$ (Figure~\ref{fig:overlap-mech}a). Under global expected variance control across symmetric algorithms, any nonnegative table-only estimator must cover both regimes and therefore pays a worst-case expected variance ratio of at least $1+\mu_{K,b}$ on additive shifts (about 4.52$\times$ at $K=10, b=200$). Existing remedies either run hundreds to thousands of refits via nested CV~\citep{bates2024cross} or alter resampling to target unconditional averages~\citep{dietterich1998approximate,nadeau2003inference}.

We resolve this ambiguity by scoring a prespecified subset twice while keeping $\hat\Delta$ and the realized fold-average target $\theta$ unchanged (Figure~\ref{fig:overlap-mech}b). \OneFit{} fixes an extra validation fold $I'$ before viewing the data, intersecting each fold in cells $C_k = I_k \cap I'$, and refits each model once on $S \setminus I'$. Differencing shared observations removes observation effects, and cell centering removes fold-wide shifts. Adding the resulting overlap spread $Q$ to $\hat D$ ensures global expected variance control while cutting worst-case additive-shift overestimation from $1+\mu_{K,b}$ to 1. When the initial interval already contains zero at the same critical value, low-end stopping skips the extra fit without changing any directional call.

We evaluate \OneFit{} alongside competitors without overlap refitting: fixed first-order $\mK$ (1.453 at $K=10$, 1.500 at $K=5$), finite-sample guaranteed $\SEmult$ (2.13$\times$ at $K=10,b=200$), marginal stability intervals~\citep{bayle2026relative}, and regime-specific plug-in intervals~\citep{xu2026comparing}.

\paragraph{Contributions.}
\begin{enumerate}[label=(\arabic*),leftmargin=1.5em,itemsep=0pt,topsep=1pt]
\item \emph{Lower bound without refitting (Section~\ref{sec:setup}):} Under global expected variance control on symmetric algorithms, every nonnegative table-only estimator incurs a worst-case additive-shift ratio of at least $1+\mu_{K,b}$ (about 4.52$\times$ at $K=10,b=200$), separate from width bounds (Theorem~\ref{thm:zero-fit-lb}, Remark~\ref{rem:var-vs-width}).
\item \emph{One extra fit and uniform unknown-signal coverage (Section~\ref{sec:overlap}):} One overlap fit yields $Q$ so $\hat D+Q$ ensures global expected variance control (Theorem~\ref{thm:one-fit}) and cuts additive-shift overestimation to 1 (Corollary~\ref{cor:shift-sep}). On five-fold Gaussian nested OLS with two added variables and unknown signal across the unit ball, \OneFit{} gives certified uniform asymptotic 95\% coverage (miscoverage $\le 4.358\%$) and $O(N^{-1}+N^{-1/2}\|\beta\|_2)$ adaptive expected width without estimating $\beta$, answering the nested-OLS case of \citet[Section~8]{xu2026comparing} (Theorem~\ref{thm:nested-ols}).
\item \emph{Refitting savings and marginal intervals (Section~\ref{sec:stopping-peers}):} Low-end stopping abstains when $|\hat\Delta|\le \stopthresh$ without refitting, preserving every directional call of full \OneFit{} when full intervals are unneeded, whereas two-sided stopping and envelope minima break variance control. Proposition~\ref{prop:prop61} orders widths vs.\ \citet{bayle2026relative} Prop.~6.1.
\item \emph{Experiments and formalization (Sections~\ref{sec:experiments}--\ref{sec:related}):} Benchmarks evaluate coverage repair, same-guarantee detection gains, and runtime savings relative to 2,850-fit nested CV across linear, sparse, and tabular tasks, and Lean~4 verifies core finite-sample results (Appendix Table~\ref{tab:formal-map}).
\end{enumerate}
\section{Variance Estimation Without Refitting}
\label{sec:setup}

Let $S=(Z_1,\dots,Z_N)\sim P^N$ contain $N=Kb$ independent observations split into $K\ge 2$ equal folds $\mathcal{I}=(I_1,\dots,I_K)$ of size $b\ge 2$. Algorithms $A,B$ train on $S_{-k} = S\setminus I_k$ ($L = (K-1)b$) with seeds $\Xi_{\mathrm{fit}}=(\omega_1,\dots,\omega_K)$, giving predictors $\hat f_{A,-k},\hat f_{B,-k}$, with $(\mathcal{I},\Xi_{\mathrm{fit}})\perp S$.

\paragraph{The realized fold-average target.}
For fold $k$ and a fresh observation $z$, write $\delta_{-k}(z) = \ell(\hat f_{A,-k},z)-\ell(\hat f_{B,-k},z)$ (negative favors $A$). Following \citet{dudoit2005asymptotics}, \citet{bayle2020cross}, and \citet[Section~2.1]{xu2026comparing}, we target the realized $k$-fold test error difference:
\begin{equation}
\label{eq:estimand}
\theta := \frac{1}{K}\sum_{k=1}^K \theta_k,
\qquad
\theta_k := \E_{Z\sim P}\big[\delta_{-k}(Z)\,\big|\, S,\mathcal{I},\Xi_{\mathrm{fit}}\big].
\end{equation}
This averages the current $K$ fitted pairs' test risks over $Z\sim P$ given $(S,\mathcal{I},\Xi_{\mathrm{fit}})$, whereas \citet{bates2024cross} study $\E[\theta]$.

With $k(i)$ denoting observation $i$'s fold, define
\[
d_i = \delta_{-k(i)}(Z_i),
\qquad
\hat\Delta = \frac{1}{N}\sum_{i=1}^N d_i,
\qquad
\bar d_k = \frac{1}{b}\sum_{i\in I_k} d_i.
\]
The average within-fold variance $\hat D$, between-fold variance $S^2$, and naive standard error $\naivese$ are defined by
\begin{align}
\hat D &:= \frac{1}{K}\sum_{k=1}^K \frac{1}{b-1}\sum_{i\in I_k}(d_i-\bar d_k)^2,
\quad
\naivese := (\hat D / N)^{1/2}, \label{eq:Dhat}\\
S^2 &:= \frac{1}{K-1}\sum_{k=1}^K (\bar d_k-\hat\Delta)^2. \label{eq:S2}
\end{align}
Both variances combine exactly into the pooled out-of-fold variance (Lemma~\ref{lem:total-var}):
\begin{equation}
\label{eq:total-var-decomp}
\frac{1}{N}\sum_{i=1}^N (d_i-\hat\Delta)^2 = \frac{b-1}{b}\hat D + \frac{K-1}{K}S^2.
\end{equation}
Setting centered residuals $J_i = d_i-\theta_{k(i)}$, within-fold conditional independence yields the exact MSE identity (Lemma~\ref{lem:mse-s2}):
\begin{equation}
\label{eq:mse-decomp}
V := N\,\E\big[(\hat\Delta-\theta)^2\big] = D + C,
\end{equation}
with
\[
D = \frac{1}{N}\sum_{i=1}^N \E[J_i^2] = \E[\hat D],
\quad
C = \frac{1}{N}\sum_{k(i)\neq k(j)}\E[J_i J_j].
\]
Thus $\hat D$ estimates $D$ without bias, whereas $S^2$ mixes cross-fold error covariance with variation in the true fold risks $\theta_k$ (under constant $\theta_k$, $\E[bS^2] = D - C/(K-1)$).

\begin{figure*}[t]
\centering
\includegraphics[width=0.82\textwidth]{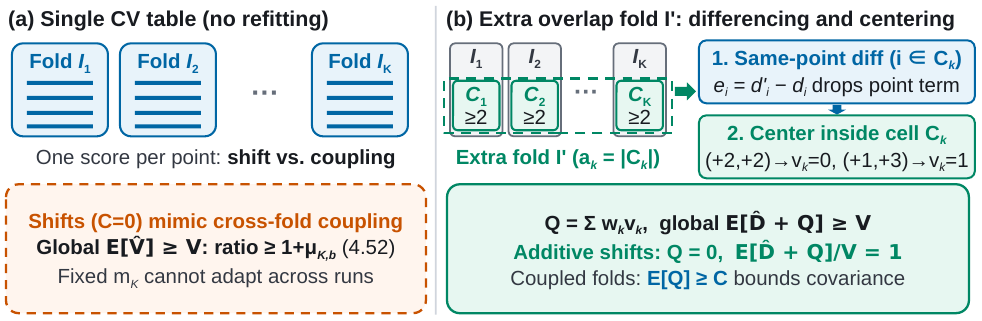}
\caption{\textbf{Scoring selected observations twice separates fold-wide shifts from cross-fold coupling.} (a)~Without refitting, global expected variance control forces a worst-case ratio of at least $1+\mu_{K,b}$ (4.52 at $K=10, b=200$) on additive shifts (Theorem~\ref{thm:zero-fit-lb}), while fixed $\mK$ cannot adapt across runs. (b)~An overlap fold $I'$ cancels shifts to give $Q=0$ and ratio 1 (Corollary~\ref{cor:shift-sep}) while satisfying $\E[Q]\ge C$ under coupling (Theorem~\ref{thm:one-fit}).}
\label{fig:overlap-mech}
\end{figure*}

\paragraph{A lower bound without refitting.}
Cross-fold coupling from training overlap is bounded via the combinatorial constant (empty product 1 at $K=2$, so $\mu_{2,b}=1$)
\begin{equation}
\label{eq:mu-kb}
\mu_{K,b} := (K-1)\prod_{j=0}^{K-3}\frac{(K-2)b - j}{(K-1)b - 1 - j}.
\end{equation}
For all $K\ge 2$ and $b\ge 1$, $\mu_{K,b}\ge 1$, decreasing in $b$ toward $\mu_{K,\infty}=(K-1)((K-2)/(K-1))^{K-2}$ for $K\ge 3$ (Lemma~\ref{lem:mu-lower}). Here $1+\mu_{K,b}$ ($\SEmult$) equals 2.00 (1.41$\times$) at $K=2$, 2.69 (1.64$\times$) at $K=5,b=400$, and 4.52 (2.13$\times$) at $K=10,b=200$ (six-digit values in Appendix~\ref{app:anova-mu}). Interaction degree $s\in\{1,\dots,L\}$ counts simultaneously interacting training points in the Hoeffding decomposition, with cross-fold weight peaking at $s=K-1$.

As a heuristic reference across folds $I_1,\dots,I_K$, we also track the fixed first-order multiplier
\begin{equation}
\label{eq:mk-def}
\mK^2 := 1 + \frac{K}{K-1} = 1 + \frac{N}{L},
\end{equation}
giving 1.453 ($K=10$) and 1.500 ($K=5$). It echoes \citet{nadeau2003inference} and pads the degree-one factor 2 without higher-order guarantees (Figure~\ref{fig:overlap-mech}a contrasts fixed $\mK$ with the worst-case bound).

\begin{theorem}[Variance lower bound without refitting]
\label{thm:zero-fit-lb}
Fix $K\ge 2$ and $b\ge 2$. Consider the class $\mathcal{F}_{\mathrm{sym}}$ of paired problems $(A,B,P)$ on $S\sim P^N$ where $(\mathcal{I},\Xi_{\mathrm{fit}})$ is independent of $S$, $\E[d_i^2]<\infty$, and conditional on $\mathcal{I}$, the $K$ single-fit paired loss-difference random maps share the same marginal law and are invariant in distribution under permutations of their $L$ training observations. Let $\hat V=\hat V((d_i)_{i=1}^N,\mathcal{I},U)\ge 0$ be any measurable table-only estimator with independent randomization $U$.
\begin{enumerate}[label=(\alph*),leftmargin=1.5em,itemsep=0.5pt,topsep=1pt]
\item Across $\mathcal{F}_{\mathrm{sym}}$, $C\le \mu_{K,b}(D-D_0)\le \mu_{K,b}D$ where $D_0 = \Var(\E[J_i\mid Z_i])$, with equality $C/D=\mu_{K,b}$ at degree $K-1$. Thus $\hat V_{\mathrm{guar}} = (1+\mu_{K,b})\hat D$ obeys $\E[\hat V_{\mathrm{guar}}]\ge D+C$.
\item If $\E[\hat V]\ge D+C$ uniformly over $\mathcal{F}_{\mathrm{sym}}$, then even on $C=0$ (where $V=D$),
\begin{equation}
\label{eq:thm1-lb}
\sup_{(A,B,P)\in\mathcal{F}_{\mathrm{sym}},\,C=0,\,D>0}\frac{\E[\hat V]}{D} \ge 1 + \mu_{K,b}.
\end{equation}
\end{enumerate}
\end{theorem}

A strongly coupled problem ($C/D\to\mu_{K,b}$) and a benign-shift problem ($C=0$) in $\mathcal{F}_{\mathrm{sym}}$ induce nearly identical tables (Appendix~\ref{app:thm1-proof}), forcing conservative table-only rules to pay for coupling on both.

\begin{remark}[Expected variance versus expected width]
\label{rem:var-vs-width}
Global $\E[\hat V]\ge D+C$ alone does not lower-bound expected width: scaling $\hat V$ by $q^{-1}\1\{B_q=1\}$ for independent $B_q\sim\mathrm{Bernoulli}(q)$ preserves $\E[\hat V]$ while shrinking $\E[(\hat V/N)^{1/2}]$ by $q^{1/2}\to 0$, contributing $(1-q)\mathbb{P}(\hat\Delta\neq\theta)$ to miscoverage (Proposition~\ref{prop:var-vs-width}).
\end{remark}
\section{Variance Estimation and Uniform Coverage with One Extra Fit}
\label{sec:overlap}

\paragraph{The overlap estimator.}
Fix one extra validation fold $I'\subset\{1,\dots,N\}$ of size $b$ before viewing the data, and refit $\hat f'_A,\hat f'_B$ once on $S' = S\setminus I'$ with seed $\omega'$, keeping $\hat\Delta$ and $\theta$ tied to the initial $K$ folds. On each overlap cell $C_k = I_k\cap I'$ ($a_k = |C_k|$), scoring shared points twice gives $e_i = d'_i - d_i$ ($i\in C_k$), canceling observation effects $u(Z_i)$ (Figure~\ref{fig:overlap-mech}b). In a two-point cell $C_k$, changes of +2 and +2 indicate a fold-wide shift and center to 0, whereas +1 and +3 share mean +2 yet center to $-1$ and $+1$, capturing relative variation across points induced by changing the training set. Within valid cells ($2\le a_k < b$), define the centered cell spread $v_k$ (dividing by 2 converts difference variance to variance minus covariance) and nonnegative weighted sum $Q$:
\begin{align}
v_k &:= \frac{1}{2(a_k-1)}\sum_{i\in C_k}(e_i - \bar e_k)^2, \label{eq:vk-def}\\
Q &:= \sum_{k=1}^K w_k v_k, \label{eq:Q-def}
\end{align}
setting $v_k = 0$ for $a_k\in\{0,1,b\}$, with $\bar e_k = a_k^{-1}\sum_{i\in C_k} e_i$ for $a_k\ge 1$.

Each cell compares training sets differing by $b-a_k$ points, so $\sum_{k=1}^K w_k(b-a_k)\ge L$ spans one training set. Under shared seed, fixed-seed row symmetry, exact degree-one symmetric-kernel expansion, and $\sum_k w_k(b-a_k)=L$, $\E[Q]=D_1=C$ without inflating $D_0$. Experiments use $a_k=b/K\ge 2$ and $w_k=1$ ($Q=\sum_{k=1}^K v_k$). When $K\mid N$ and $N\ge 2K^2$, quasi-uniform cells $a_k\in\{\lfloor b/K\rfloor,\lceil b/K\rceil\}\ge 2$ with $w_k=1$ satisfy $\sum_{k=1}^K(b-a_k)=L$ (singletons: Remark~\ref{rem:singleton-cell}, small $N$: Example~\ref{ex:n100}). Theorem~\ref{thm:one-fit} requires $N=Kb$, so trim when $K\nmid N$ unless cross-size stability holds.

\begin{theorem}[Expected variance control with one extra fit]
\label{thm:one-fit}
Let $S=(Z_1,\dots,Z_N)\sim P^N$ with $N=Kb$, $K\ge 2$, $b\ge 2$, and $L=(K-1)b$. Assume:
\begin{enumerate}[label=\textnormal{(R\arabic*)},leftmargin=2.1em,itemsep=0pt,topsep=1pt]
\item $(\mathcal{I},I',(w_k)_{k=1}^K,\omega_1,\dots,\omega_K,\omega')$ is jointly independent of $S$.
\item Conditional on $(\mathcal{I},I',(w_k))$, the paired loss-difference random map is invariant in distribution under permutations of its $L$ training observations.
\item $A$ and $B$ may differ, and conditional on $(\mathcal{I},I',(w_k))$, all $K+1$ fits share the same marginal random-map law.
\end{enumerate}
Suppose $\E[d_i^2]<\infty$, $|I'|=b$, $w_k\ge 0$ is positive only on valid overlap cells $2\le a_k<b$, and $\sum_{k=1}^K w_k(b-a_k)\ge L$. Then
\begin{equation}
\label{eq:thm2-ineq}
\E[\hat D + Q] \ge D + C = N\,\E\big[(\hat\Delta-\theta)^2\big].
\end{equation}
\end{theorem}

Computing $\hat D+Q$ in Theorem~\ref{thm:one-fit} needs only training and loss calls (no derivatives). Conditioning on the split in \textnormal{(R2)--(R3)} is essential, as seed-dependent splits can break \eqref{eq:thm2-ineq} (Example~\ref{ex:seed-dep-split}).

\paragraph{Eliminating overestimation on additive shifts.}
Let $\mathcal{P}_{\mathrm{sym}}$ be the common class satisfying Theorem~\ref{thm:zero-fit-lb} and \textnormal{(R1)--(R3)} on a fixed valid overlap design, with a common conditional law for the single-fit map $F(T,\cdot)$. Define the additive-shift subclass $\mathcal{P}_{\mathrm{shift}}\subset\mathcal{P}_{\mathrm{sym}}$ via a seed-free measurable $u:\mathcal{Z}\to\R$ ($0<\Var_P(u)<\infty$) such that
\begin{equation}
\label{eq:shift-def}
F(T,z) = u(z) + v(T) \quad \text{a.s.},
\end{equation}
where $v(T)$ depends only on the training set and fit randomness. Both laws in Theorem~\ref{thm:zero-fit-lb}(b) lie in $\mathcal{P}_{\mathrm{sym}}$, with the $C=0$ law in $\mathcal{P}_{\mathrm{shift}}$ (Appendices~\ref{app:thm1-proof} and~\ref{app:shift-cor-proof}).

\begin{corollary}[Separation on additive paired-loss shifts]
\label{cor:shift-sep}
Among variance estimators obeying $\E[\hat V]\ge V$ uniformly over $\mathcal{P}_{\mathrm{sym}}$:
\begin{enumerate}[label=(\alph*),leftmargin=1.5em,itemsep=0.5pt,topsep=1pt]
\item Every nonnegative table-only estimator $\hat V\ge 0$ satisfies $\sup_{\mathcal{P}_{\mathrm{shift}}}\E[\hat V]/V \ge 1+\mu_{K,b}$ (4.52$\times$ at ten folds of 200), attained by $(1+\mu_{K,b})\hat D$.
\item With one prespecified overlap fit, $\hat D+Q$ obeys $\E[\hat D+Q]\ge V$ on $\mathcal{P}_{\mathrm{sym}}$, while on every problem in $\mathcal{P}_{\mathrm{shift}}$ both $Q=0$ a.s.\ and $\E[\hat D+Q]/V = 1$.
\end{enumerate}
\end{corollary}

Exactness in Corollary~\ref{cor:shift-sep}(b) relies on the additive-shift structure~\eqref{eq:shift-def}: outside $\mathcal{P}_{\mathrm{shift}}$, zero cross-fold covariance ($C=0$) need not force $Q=0$, so $\E[\hat D+Q]/V$ can exceed $1$ (Appendix~\ref{app:shift-cor-proof}).

\paragraph{From expected variance to interval coverage.}
Define the \OneFit{} standard error and half-width by
\begin{equation}
\label{eq:of-interval}
\ofse := \big((\hat D + Q)/N\big)^{1/2},
\qquad
\hOF := c\,\ofse,
\end{equation}
with default $c=2.05$ ($\hOFdef = \hOF[2.05]$, $I_N = \hat\Delta \pm \hOFdef$). Under local drift, $\hat\Delta-\theta$ can degenerate to skewed quadratic chaos while $Q$ retains chi-square noise, so $c=2.05$ calibrates two-sided 95\% coverage on certified limit families (tails can be unequal, Tables~\ref{tab:xu-paired}--\ref{tab:xu-transition}). Expected variance control alone does not ensure 95\% coverage (Proposition~\ref{prop:cov-ce}). Theorem~\ref{thm:coverage-limit} separates finite-sample tails from asymptotics.

\begin{theorem}[Coverage decomposition and asymptotic regimes]
\label{thm:coverage-limit}
Assume $V>0$, with standardized error $W_N = N^{1/2}(\hat\Delta-\theta)/V^{1/2}$ and variance ratio $R_N = (\hat D+Q)/V$.
\begin{enumerate}[label=(\alph*),leftmargin=1.5em,itemsep=0.5pt,topsep=1pt]
\item \emph{Finite-sample bound.} Under Theorem~\ref{thm:one-fit}, for every $\eta\in(0,1)$ and $c>0$,
\begin{align}
\label{eq:three-term}
\mathbb{P}\big(|\hat\Delta-\theta|>\hOF\big)
&\le \mathbb{P}\big(|W_N|>c(1-\eta)^{1/2}\big) \nonumber\\
&\quad + \mathbb{P}\big(R_N<1-\eta\big),
\end{align}
giving $2\Phi(-c(1-\eta)^{1/2})+2\delta_N+\epsilon_N$ under Kolmogorov error $\delta_N$ and lower-tail probability $\epsilon_N$.
\item \emph{Asymptotic regimes.}
\emph{Pointwise shift limit:} Fix $K\ge 2, c>0, P$, and $N$-free $u:\mathcal{Z}\to\R$ ($0<\Var_P(u)<\infty$). Along $N=Kb\to\infty$ under \textnormal{(R1),(R3)}, if $(F_N(T,Z)-u(Z))-(F_N(T,\tilde Z)-u(\tilde Z))=0$ a.s.\ for independent $Z,\tilde Z\sim P$ independent of $T$, then $Q=0$ a.s., $\hat D\xrightarrow{\mathbb{P}}\Var_P(u)$, and $\mathbb{P}(|\hat\Delta-\theta|>\hOF)\to 2\Phi(-c)$ pointwise.
\emph{Quadratic-chaos limit:} Fix $K\ge 2$ under shared seed $\omega$, uniform cells $a_k=b/K\ge 2$ with unit weights $w_k=1$, and the finite-dimensional bilinear expansion, $(2+\delta)$-moment, and three remainder conditions of Appendix~\ref{app:thm3-proof}. For any sequence with converging local drift $h_N\to h\in\R^p$, $(N(\hat\Delta-\theta),N\hat D,NQ)$ converges weakly to the fixed-$K$ limit $\mathcal{L}(p,\Sigma,A)$ (score covariance $\Sigma$, cross-kernel $A$). On the rank-one symmetric-kernel subclass ($p=1, A^2=\Sigma$, zero remainder), outward-rounded verification certifies miscoverage $\le 4.961\%$ at $c=2.05$ for every fixed $K\ge 2$ and its $K\to\infty$ limit (over drift, $c=1.96$ peaks at 5.83\% for $K=10$ and 6.08\% as $K\to\infty$). With an orthogonal Gaussian remainder, 5\% certification at $c=2.05$ holds on the $K\to\infty$ limit family and for every fixed $K\ge 2$ in $L_{\mathrm{far}} = (((\tau-4)_+)^2+\sigma^2)^{1/2}\ge 44$ (aligned drift $\tau$, remainder SD $\sigma$). Under the same shared-seed, uniform-cell, unit-weight ($w_k=1$), finite-dimensional bilinear expansion, moment, and three remainder conditions of Appendix~\ref{app:thm3-proof} at fixed $K\ge 2$, a diverging drift scale $\sigma_N\to\infty$ with $r_N^2 = (\sigma_N^2+\operatorname{tr}\Sigma)/N$ yields
\[
\left(\frac{N^{1/2}(\hat\Delta-\theta)}{r_N},\, \frac{\hat D}{r_N^2},\, \frac{Q}{r_N^2}\right) \Rightarrow \big(\mathcal{N}(0,1),\, 1,\, 0\big)
\]
with limiting miscoverage $2\Phi(-c)$.
\end{enumerate}
\end{theorem}

\paragraph{Uniform coverage under unknown nested-regression signal.}
\citet[Section~8]{xu2026comparing} (who also pose Lasso selection inference) ask when one interval adapts across unknown local signal strengths while keeping paired cancellation. At $\beta=0$, second-order bilinear interactions of scale $N^{-1}$ drive positive cross-fold coupling missed by $\hat D$, whereas fixed $\beta\neq 0$ yields $N^{-1/2}\|\beta\|_2$ first-order test noise. We resolve this on their five-fold Gaussian nested OLS design~\citep[Section~S6.2]{xu2026comparing} over unknown $N$-varying $\beta\in\R^2$ ($\|\beta\|_2\le 1$, two added variables): uniform overlap ($N=25a, a\ge 2, L=4N/5, w_k=1$), i.i.d.\ $Z_i=(W_i,V_i,Y_i)$ with independent $W_i\sim\mathcal{N}(0,I_3)$, $V_i\sim\mathcal{N}(0,I_2)$, $\varepsilon_i\sim\mathcal{N}(0,1)$, and $Y_i = W_i^\top\gamma_0 + V_i^\top\beta + \varepsilon_i$ (fixed $\gamma_0\in\R^3$), comparing full $(W,V)$ vs.\ reduced $W$ OLS under squared loss (no intercept) with $I_N = \hat\Delta \pm 2.05\,\ofse$.

Set $\tau_N^2 = N\|\beta\|_2^2(1+\|\beta\|_2^2/2)$ ($\tau_N\ge 0$) and $r_N^2 = 4(\tau_N^2+2)/N$. For independent $X,Y\sim\mathcal{N}(0,1)$, $A_8\sim\chi^2_8$, and $H_2\sim\chi^2_2$, define
\begin{align}
T_\tau &:= X(X+\tau) + Y^2 - A_8/4, \label{eq:t-tau}\\
S_\tau &:= (X+\tau)^2 + Y^2 + 7A_8/32 + 5H_2/8. \label{eq:s-tau}
\end{align}
Here $\E[T_\tau]=0$ and $\E[T_\tau^2]=\E[S_\tau]=\tau^2+5$. Along $\tau_N\to\tau<\infty$, $(N(\hat\Delta-\theta), N(\hat D+Q)) \Rightarrow (-2T_\tau, 4S_\tau)$, where the null limit $-2T_0$ is due to \citet[Section~4.1, Eq.~(14)]{xu2026comparing} (archived-code paired replication in Table~\ref{tab:nested-ols-exp}). When $\tau_N\to\infty$, dividing $(\hat\Delta-\theta,\hat D+Q)$ by $(N^{-1/2}r_N, r_N^2)$ converges to $(\mathcal{N}(0,1),1)$ as $Q/r_N^2\xrightarrow{\mathbb{P}} 0$.

\begin{theorem}[Uniform coverage and adaptive precision in nested least squares]
\label{thm:nested-ols}
In the five-fold Gaussian nested least-squares design above with unknown $\|\beta\|_2\le 1$ and full interval $I_N = \hat\Delta \pm 2.05\,\ofse$:
\begin{enumerate}[label=(\alph*),leftmargin=1.5em,itemsep=0.5pt,topsep=1pt]
\item \emph{Uniform asymptotic 95\% coverage:}
\begin{align}
\label{eq:thm4-cov}
&\limsup_{\substack{N\to\infty\\25\mid N}}\sup_{\|\beta\|_2\le 1}\mathbb{P}_\beta(\theta \notin I_N) \nonumber\\
&\qquad = \sup_{\tau\ge 0}\mathbb{P}\big(|T_\tau| > 2.05\,S_\tau^{1/2}\big) \le 0.04358 < 0.05.
\end{align}
Uniform asymptotic coverage is at least 95\% ($\limsup$ holds as $\lim$ in~\eqref{eq:thm4-cov}, Appendix~\ref{app:nested-ols-proof}), with certified worst-case asymptotic miscoverage at most 4.358\%.
\item \emph{Uniform adaptive expected width:} For every $N\ge 50$ ($25\mid N$) and every $\|\beta\|_2\le 1$,
\begin{equation}
\label{eq:thm4-len}
\E_\beta|I_N| \le 4.10\left(\frac{13\|\beta\|_2}{N^{1/2}} + \frac{17}{N}\right),
\end{equation}
matching $O(N^{-1} + N^{-1/2}\|\beta\|_2)$ without estimating $\beta$.
\item \emph{Fixed-multiple separation without refitting:} Any non-adaptive constant-multiple rule $\hat\Delta \pm c\,\naivese$ without refitting that attains 95\% asymptotic coverage at $\beta=0$ requires $c > 2.77$ (at $c=2.77$, null miscoverage exceeds 5.03\%). When $Q/\hat D \xrightarrow{\mathbb{P}} 0$ at fixed nonzero $\beta$, the in-probability limiting length ratio of $I_N$ to any such rule is below $205/277 < 0.7401$, making $I_N$ at least about 26\% shorter (or the constant-multiple rule at least 35\% longer).
\end{enumerate}
\end{theorem}

Appendix~\ref{app:nested-ols-proof} gives the proof and a 64-bit integer certificate. The 26\% shortening in Theorem~\ref{thm:nested-ols}(c) applies strictly to uniformly valid non-adaptive constant multiples $\hat\Delta \pm c\,\naivese$ without refitting, not data-dependent table-only rules or \citet{xu2026comparing}'s plug-ins. Unbiasedness, fixed-multiple, and signed-weight limits appear in Appendices~\ref{app:thm3-thm5}--\ref{app:thm4-chords}.
\section{Skipping Refits and Comparison with Stability Intervals}
\label{sec:stopping-peers}
\relpenalty=9999

\subsection{Skipping the Extra Fit at the Low End}
\label{sec:stopping}

The initial $K$-fold table supplies $\hat\Delta$ and $\naivese$. Before viewing the data, we prespecify $(I',(w_k),\omega')$ and any bounded-loss certificate or degenerate-input screen. On regular finite trials with $\hat D>0$, \emph{low-end stopping} applies
\begin{equation}
\label{eq:low-end-stop}
\begin{cases}
\text{abstain without refitting}, & \text{if } |\hat\Delta| \le \stopthresh,\\
\text{refit once and decide by } 2.05\,\ofse, & \text{if } |\hat\Delta| > \stopthresh.
\end{cases}
\end{equation}

Since $Q\ge 0$, refitting only widens the interval, so $|\hat\Delta|\le \stopthresh$ implies $|\hat\Delta|\le 2.05\,\ofse$ and low-end stopping matches full \OneFit{} on every regular trial. Using only $Q\ge 0$, $\{|\hat\Delta|\le \stopthresh\}$ is the maximal guaranteed-undecided region and lies below $c\SEmult\,\naivese$ ($2^{1/2}z_{0.975}\approx 2.77 > 2.05$). Stopped trials omit $Q$, so low-end stopping targets directional calls against zero when full intervals are unneeded, preserving trial-by-trial agreement rather than conditional variance control on refit trials (Proposition~\ref{prop:stopping}, Appendix~\ref{app:stopping-proof}). On the 96-setting tabular benchmark (equal five- and ten-fold halves, 28,800 trials, 489,600 total model fits across both models under full \OneFit{}), it skips 18,091/28,800 (62.8\%) extra-fit pairs (36,182/489,600, or 7.39\% of total model fits) with zero disagreements.

Two shortcuts violate $\E[\hat V]\ge V$: \emph{two-sided stopping} (deciding immediately when $|\hat\Delta|>1.96\SEmult\,\naivese$) and the \emph{envelope minimum} $\min((1+\mu_{K,b})\hat D, \hat D+Q)$. Exact $2^N$ enumeration on the \mbox{$K=2$} degree-one extremal algorithm gives $\E[\min(2\hat D,\hat D+Q)]/V = 23/32 < 1$ at \mbox{$b=4$}, and the gray-zone estimator drops to \mbox{$\E[\hat V_{\mathrm{pw}}]/V = 0.9834 < 1$} at \mbox{$b=8$} (Proposition~\ref{prop:stopping}(c)). On the 28,800-trial benchmark, two-sided stopping cuts extra fits to 7.75\% but disagrees with \OneFit{} on 125 trials (103 correct, 22 wrong, Table~\ref{tab:transitions}).

\subsection{Comparison with Marginal Stability Intervals}
\label{sec:prop61}

\citet[Proposition~6.1]{bayle2026relative} combine two 97.5\% marginal intervals into $[L_A-U_B,U_A-L_B]$, achieving 95\% asymptotic coverage when each model is individually stable, without $A-B$ stability. Yet paired losses often covary, making their difference far less variable. With normal marginals ($z' = \Phi^{-1}(0.9875)\approx 2.2414$), the combined half-width is
\begin{equation}
\label{eq:h61-def}
h_{61} := \frac{z'\big(\hat D_A^{1/2} + \hat D_B^{1/2}\big)}{N^{1/2}},
\end{equation}
and relative loss stability is \mbox{$\rho_{\mathrm{stab}}(h) = L\gamma(h)/\sigma^2(h)$} with swap-one loss stability $\gamma(h)$ and \mbox{$\sigma^2(h) = D_0(h)\le D(h)$}.

\begin{proposition}[Cancellation ratios and exact width comparison]
\label{prop:prop61}
Assume \mbox{$D_{\mathrm{diff}}>0$} and \mbox{$\hat D_{\mathrm{diff}}>0$} (with \mbox{$\sigma_{\mathrm{diff}}^2>0$} where $\Lambda_0$ is used), and set
\begin{equation}
\label{eq:lambda-def}
\begin{aligned}
\Lambda &:= \frac{(D_A^{1/2}+D_B^{1/2})^2}{D_{\mathrm{diff}}} \ge 1,
\quad
\Lambda_0 := \frac{(\sigma_A+\sigma_B)^2}{\sigma_{\mathrm{diff}}^2} \ge 1, \\
\hat\Lambda &:= \frac{(\hat D_A^{1/2}+\hat D_B^{1/2})^2}{\hat D_{\mathrm{diff}}} \ge 1.
\end{aligned}
\end{equation}
\begin{enumerate}[label=(\alph*),leftmargin=1.5em,itemsep=0.5pt,topsep=1pt]
\item \emph{Validity:} $\limsup\mathbb{P}(\theta_A\notin[L_A,U_A])\le 0.025$ and $\limsup\mathbb{P}(\theta_B\notin[L_B,U_B])\le 0.025$ imply $\limsup\mathbb{P}(\theta\notin[L_A-U_B,U_A-L_B])\le 0.05$ without independence or $A-B$ stability.
\item \emph{Exact pointwise widths:} On $\hat D_{\mathrm{diff}}>0$ with $z_{0.975} = \Phi^{-1}(0.975)\allowbreak\approx 1.9600$, we have $h_{61}\ge (z'/z_{0.975})\,h_{\mathrm{naive}} \allowbreak\approx 1.1436\,h_{\mathrm{naive}}$ and $\hOFdef\ge (2.05/z_{0.975})\,h_{\mathrm{naive}} \allowbreak\approx 1.0459\,h_{\mathrm{naive}}$. Exact comparison yields $\hOFdef < h_{61}$ if and only if
\begin{equation}
\label{eq:prop61-window}
\frac{Q}{\hat D_{\mathrm{diff}}} < \left(\frac{z'}{2.05}\right)^2\hat\Lambda - 1,
\end{equation}
where $(z'/2.05)^2\approx 1.1955$ (replacing 2.05 by $z_{0.975}$ gives $(z'/z_{0.975})^2\hat\Lambda - 1 \approx 1.3078\,\hat\Lambda - 1$).
\item \emph{Scale mismatch and Jensen separation:} Setting \mbox{$D_A=4$} and \mbox{$D_B=1$} with $\rho\to 1$ gives $D_{\mathrm{diff}}\to 1$ and $\Lambda\to 9$ (analogously \mbox{$\sigma_A=2,\sigma_B=1$} with $\rho_0\to 1$ gives $\Lambda_0\to 9$ and $\rho_{\mathrm{stab},\mathrm{diff}}\le 9\max(\rho_{\mathrm{stab},A},\rho_{\mathrm{stab},B})$). For nonnegative $W$, $\E[W]>1$ implies neither $\E[W^{1/2}]<1$ nor $\E[W^{1/2}]>1$ (Appendix~\ref{app:prop61-proof}).
\end{enumerate}
\end{proposition}

Equation~\eqref{eq:prop61-window} characterizes when paired cancellation outweighs $Q$, as illustrated analytically on a closed-form Gaussian shrinkage family in Appendix~\ref{app:gauss-shrinkage}.
\section{Experiments}
\label{sec:experiments}

\begin{figure*}[t]
\centering
\includegraphics[width=0.88\textwidth]{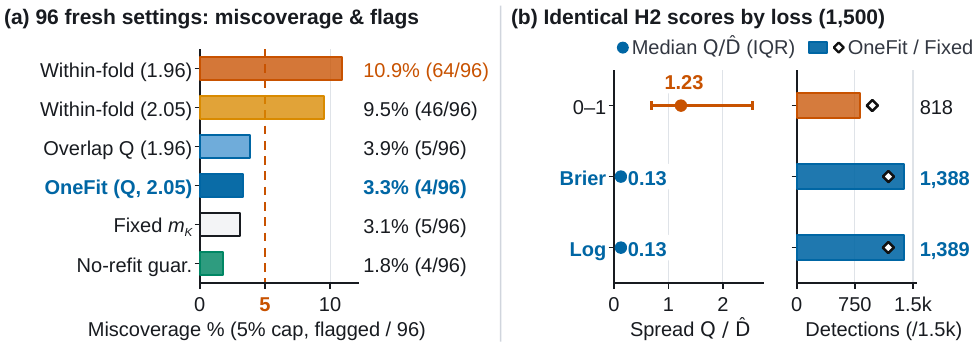}
\caption{\textbf{One extra fit repairs tabular undercoverage and tracks loss smoothness.} (a)~Across 96 fresh tabular settings (28,800 trials, nominal 5\% dashed line, flagged settings/96 at right), raising 1.96 to 2.05 without $Q$ leaves 46/96 settings flagged (9.51\% miscoverage), whereas adding $Q$ at 1.96 drops flags to 5/96 (3.88\%) and \OneFit{} reaches 4/96 (3.31\%, matching guaranteed $\SEmult$ at 4/96, vs.\ 5/96 for fixed $\mK$). (b)~On identical H2 probabilities (1,500 trials), replacing 0--1 loss with Brier or log loss cuts median $Q/\hat D$ from 1.231 to 0.129 and lifts \OneFit{} detections from 818 to 1,388 and 1,389 (Table~\ref{tab:h2-loss-swap}).}
\label{fig:overview}
\end{figure*}

\begin{table*}[t]
\centering
\caption{\textbf{Directional decisions and miscoverage across primary, tabular, and synthetic suites.} Blocks~A--B report Correct (Corr.) and Wrong (Wrg.) counts without the 0--1 certificate (Appendix~\ref{app:transitions-cert}), Block~C reports per-100 rates over 200,000 ten-fold trials each, and Miscoverage~\% has a nominal 5\% target. Bold marks the higher guaranteed ($\E[\hat V]\ge V$, $^\dagger$, where No-refit$^\dagger$ uses $\SEmult$) count.}
\label{tab:main-results}
\scriptsize
\setlength{\tabcolsep}{1.9pt}
\renewcommand{\arraystretch}{0.90}
\begin{tabular*}{\textwidth}{@{\extracolsep{\fill}}lrrrrrrrrrrrr@{}}
\toprule
 & \multicolumn{4}{c}{Guaranteed ($\E[\hat V]\ge V$)} & \multicolumn{4}{c}{Heuristic (no global guarantee)} & \multicolumn{4}{c}{Miscoverage \% (nom.\ 5\%)} \\
\cmidrule(lr){2-5}\cmidrule(lr){6-9}\cmidrule(lr){10-13}
 & \multicolumn{2}{c}{\OneFit{}$^\dagger$} & \multicolumn{2}{c}{No-refit$^\dagger$} & \multicolumn{2}{c}{Fixed $\mK$} & \multicolumn{2}{c}{Naive $\pm$} & & & & \\
\cmidrule(lr){2-3}\cmidrule(lr){4-5}\cmidrule(lr){6-7}\cmidrule(lr){8-9}
Benchmark suite & Corr. & Wrg. & Corr. & Wrg. & Corr. & Wrg. & Corr. & Wrg. & \OneFit{}$^\dagger$ & No-refit$^\dagger$ & Fixed & Naive \\
\midrule
\addlinespace[1.5pt]
\multicolumn{13}{@{}l}{\textit{A. Primary seven-pair benchmark}} \\
FlightDelays stable (3 pairs, sq., 4,500) & \textbf{2,100} & 1 & 1,036 & 0 & 1,730 & 0 & 2,690 & 5 & 2.56 & 0.04 & 1.02 & 6.93 \\
HIGGS 0--1 (3 pairs, sim., 4,500) & \textbf{2,368} & 2 & 1,670 & 0 & 2,710 & 3 & 3,350 & 11 & 1.33 & 0.11 & 1.36 & 8.49 \\
FlightDelays unstable NN vs.\ RF (1,500) & \textbf{3} & 1 & 0 & 0 & 9 & 5 & 49 & 53 & 0.93 & 0.27 & 3.07 & 12.40 \\
All 7 pairs (10,500 trials) & \textbf{4,471} & 4 & 2,706 & 0 & 4,449 & 8 & 6,089 & 69 & 1.80 & 0.10 & 1.46 & 8.38 \\
\midrule
\multicolumn{13}{@{}l}{\textit{B. Fresh 96-setting tabular benchmark}} \\
All 96 settings (five and ten folds, 28,800) & \textbf{8,569} & 70 & 8,447 & 31 & 8,853 & 134 & 10,250 & 770 & 3.31 & 1.82 & 3.10 & 10.93 \\
\quad Five-fold half (14,400, fixed 1.500) & 4,333 & 31 & \textbf{4,353} & 26 & 4,444 & 53 & 5,232 & 374 & 3.44 & 2.31 & 3.06 & 10.81 \\
\quad Ten-fold half (14,400, fixed 1.453) & \textbf{4,236} & 39 & 4,094 & 5 & 4,409 & 81 & 5,018 & 396 & 3.19 & 1.33 & 3.15 & 11.05 \\
\midrule
\multicolumn{13}{@{}l}{\textit{C. Sparse separated synthetic benchmarks}} \\
Soft threshold (1,000 obs., ten folds) & \textbf{78.08} & 0.29 & 0.00 & 0.00 & 15.20 & 0.12 & 92.73 & 0.32 & 4.07 & 0.01 & 0.85 & 6.78 \\
Lasso (1,000 obs., ten folds) & \textbf{79.67} & 0.30 & 0.00 & 0.00 & 16.69 & 0.13 & 93.59 & 0.31 & 4.10 & 0.01 & 0.83 & 6.84 \\
\bottomrule
\end{tabular*}
\end{table*}

We evaluate \OneFit{} across primary paired, fresh tabular, matched nested-CV, sparse synthetic, and unknown-signal linear suites (Appendix~\ref{app:data-sources}) vs.\ finite-$b$ $\SEmult$, fixed $\mK$, naive $\pm z_{0.975}$~\citep{bayle2020cross}, 2,850-fit nested CV~\citep{bates2024cross}, Nadeau--Bengio ($S^2,t_{K-1}$), \citet{bayle2026relative} Prop.~6.1, and \citet{xu2026comparing} plug-ins. Primary 95\% near-tie scoring marks a call \emph{correct} if $|\theta_{\mathrm{ref}}|>2\,\SE_{\mathrm{ref}}$ with matching sign, else \emph{wrong} (sign-only: Appendix~\ref{app:sign-only}).

\paragraph{Coverage repair, same-guarantee gains, and loss smoothness.}
Naive $\pm$~\citep{bayle2020cross} exceeds the 5\% nominal miscoverage level on all nine rows of Table~\ref{tab:main-results} (6.78\%--12.40\%), whereas \OneFit{} stays at 0.93\%--4.10\%. On the ten-fold seven-pair suite (10,500 trials: FlightDelays~\citep{bifet2014airlines} squared F1--F3, unstable NN/RF F4, and HIGGS~\citep{baldi2014searching,whiteson2014higgs} 0--1 H1--H3 with logistic/NN H2, Table~\ref{tab:main-results}A), \OneFit{} shares $\SEmult[10,b]$'s guarantee while adding +1,765 detections (4,471 vs.\ 2,706, 4 vs.\ 0 errors). In ten-fold sparse separation (Table~\ref{tab:main-results}C), it detects 78.1\% and 79.7\% vs.\ 0.0\% for both $\SEmult[10,b]$ and Prop.~6.1 (seven-pair counts in Appendix~\ref{app:data-sources}) and 15.2\% and 16.7\% for fixed 1.453. Against fixed 1.453 across seven pairs, net gaps are +22 correct and $-4$ errors (97.5\% paired CIs $[-0.45,+0.88]$ and $[-0.10,+0.01]$ per 100 cross zero), splitting into +370 on smooth F1--F3, $-342$ on HIGGS 0--1, and $-6$ on two-sided F4 (one-sided $\alpha=0.05$ F4: Table~\ref{tab:f4-onesided}). Rescoring the 1,500 H2 probabilities from 0--1 to Brier or log loss (Figure~\ref{fig:overview}b, Table~\ref{tab:h2-loss-swap}) cuts median $Q/\hat D$ from 1.231 to 0.129 and lifts \OneFit{} detections from 818 to 1,388 and 1,389, flipping the gap vs.\ fixed 1.453 from $-158$ to +204 and +206 (miscoverage 4.13\% and 4.07\% under 5\%).

\begin{table}[t]
\centering
\caption{\textbf{Matched nested-CV benchmark (1,400 trials, 14 settings).} Correct (C) and Wrong (W) counts (All~14 includes 200 F4 trials) and miscoverage~\% (nom.~5\%). Bold: top count, $^\dagger$: $\E[\hat V]\ge V$.}
\label{tab:nested-cv}
\footnotesize
\setlength{\tabcolsep}{1.5pt}
\renewcommand{\arraystretch}{0.88}
\begin{tabular*}{\columnwidth}{@{\extracolsep{\fill}}lrrrrrr@{}}
\toprule
 & \multicolumn{2}{c}{All 14} & \multicolumn{2}{c}{FD 1--3} & \multicolumn{2}{c}{HIGGS} \\
\cmidrule(lr){2-3}\cmidrule(lr){4-5}\cmidrule(lr){6-7}
Method (fits) & C & W & C & W & C & W \\
\midrule
\OneFit{}$^\dagger$ (11) & 477 & 1 & 195 & 0 & 282 & 0 \\
Fixed 1.453 (10) & 481 & 1 & 128 & 0 & 352 & 0 \\
Nested CV (2,850) & \textbf{629} & 1 & \textbf{222} & 0 & \textbf{407} & 0 \\
\midrule
\OneFit{} miscov.~\% (nom.\ 5) & \multicolumn{2}{c}{2.07} & \multicolumn{2}{c}{3.33} & \multicolumn{2}{c}{1.17} \\
Fixed 1.453 miscov.~\% (nom.\ 5) & \multicolumn{2}{c}{1.50} & \multicolumn{2}{c}{1.17} & \multicolumn{2}{c}{1.50} \\
Nested CV miscov.~\% (nom.\ 5) & \multicolumn{2}{c}{4.64} & \multicolumn{2}{c}{5.50} & \multicolumn{2}{c}{4.17} \\
\bottomrule
\end{tabular*}
\end{table}

\paragraph{Fresh tabular coverage restoration and matched nested CV.}
On the fresh 96-setting tabular suite (8 pools, 2,000 obs., squared/Brier loss, 28,800 trials, Figure~\ref{fig:overview}a, Table~\ref{tab:main-results}B), naive $\pm$ miscovers 10.93\% (3,147/28,800) with significant undercoverage flags (\mbox{empirical} miscoverage minus two SEs $>5\%$) on 64/96 settings (33/48 ten-fold, 31/48 five-fold). \OneFit{} lowers miscoverage on all 64 settings (cutting their combined miscoverages from 2,541 to 762, down 70.0\%), clears 60 flags (58 reaching $\le 5\%$), and drops 96-setting miscoverage to 3.31\% (954/28,800), leaving only 4/96 MSLR linear settings flagged (matching guaranteed $\SEmult$ at 1.82\%, 524 miscoverages, 4/96 flags). Factoring $c$ and $Q$ (Figure~\ref{fig:overview}a) shows raising 1.96 to 2.05 without $Q$ leaves 46/96 flags (9.51\%, 2,739), while adding $Q$ at 1.96 cuts flags to 5/96 (3.88\%, 1,117), though fixed $\mK$ also lowers miscoverage under mild coupling (3.10\%, 5/96 flags). Against guaranteed $\SEmult$, \OneFit{} adds +122 detections and +39 errors overall (+142 correct, 95\% CI $[+2,+320]$, +34 errors on 14,400 ten-fold trials, vs.\ $-20$ correct, CI $[-50,+15]$, +5 errors on five-fold). Without global guarantees on mildly coupled tabular tasks, fixed $\mK$ yields +284 detections and +64 errors over \OneFit{} across all 8 pools (ten-fold +173 correct and +42 errors, five-fold +111 and +22, per-pool \OneFit{}$-\mK$ in Table~\ref{tab:fresh-pools}, sign-only Table~\ref{tab:sign-sensitivity} and Appendix~\ref{app:gap-f5}). Over 1,400 matched nested-CV trials (Table~\ref{tab:nested-cv}), \OneFit{} cuts fits/model from 2,850 to 11 (244.6--248.2$\times$ median runtime ratio on 5-algorithm FlightDelays), scoring 195 stable FlightDelays detections vs.\ 222 for nested CV (87.8\% total, 176 shared or 79.3\%, 19 \OneFit{}-only, 46 nested-only) and 128 for fixed 1.453.

\begin{table}[!t]
\centering
\caption{\textbf{Five-fold Gaussian nested OLS coverage (nominal 95\%).} Archived null ($N=1{,}000$, 3,000 trials, \citealt{xu2026comparing}) and extension ($N=5{,}000$, 10,000 trials per $h = N^{1/2}\|\beta\|_2$). Len./Wald: \OneFit{}/Wald mean length.}
\label{tab:nested-ols-exp}
\footnotesize
\setlength{\tabcolsep}{2.2pt}
\renewcommand{\arraystretch}{0.88}
\begin{tabular*}{\columnwidth}{@{\extracolsep{\fill}}lrrrr@{}}
\toprule
Setting & Wald & Xu plug-in & \OneFit{} & Len./Wald \\
\midrule
$h = 0$ (1,000, null) & 83.5\% & 95.3\% & 98.1\% & 1.540 \\
\midrule
$h = 0$ (5,000, ext.) & 83.4\% & --- & 98.4\% & 1.545 \\
$h = 2$ (5,000, ext.) & 87.3\% & --- & 97.7\% & 1.265 \\
$h = 4.5$ (5,000, ext.) & 92.6\% & --- & 96.1\% & 1.106 \\
$h = 8$ (5,000, ext.) & 94.2\% & --- & 95.7\% & 1.066 \\
$h = 50$ (5,000, ext.) & 94.7\% & --- & 95.7\% & 1.047 \\
\bottomrule
\end{tabular*}
\end{table}

\paragraph{Adaptation under unknown nested-regression signal.}
Table~\ref{tab:nested-ols-exp} separates archived null replication of \citet[Section~S6.2]{xu2026comparing} ($\beta=0, N=1{,}000$, 3,000 paired trials: Wald 83.5\%, null quadratic \mbox{plug-in} 95.3\%, \OneFit{} 98.1\%, length ratio 0.996 vs.\ \mbox{plug-in}) from our signal-strength extension ($N=5{,}000$, $h=N^{1/2}\|\beta\|_2\in\{0,2,4.5,8,50\}$, 10,000 trials each, not a null-plug-in test). Wald covers 83.4\%--94.7\% (83.4\%--92.6\% for $h\le 4.5$), whereas \OneFit{} holds 98.4\%--95.7\% as Len./Wald falls from 1.545 to 1.047 (fixed 1.500 stays at 1.500). At $h=0$, first-order cancellation leaves $Q$ on the same order as $\hat D$ to cover positive coupling, while $h\to\infty$ lifts $\hat D$ at rate $O(\|\beta\|_2^2)$ so $Q/\hat D\to 0$ without estimating $\beta$. Table~\ref{tab:xu-paired} adds mixed ridge vs.\ OLS (97.4\% vs.\ 95.9\%, ratio 0.924) and reimplemented ten-fold Lasso (96.3\% vs.\ 95.2\%, ratio 1.184).
\section{Discussion}
\label{sec:related}

\paragraph{Related work.}
First, \citet{dudoit2005asymptotics} and \citet{bayle2020cross} study asymptotics for $\theta$, while \citet{bayle2026relative} build marginal intervals (Prop.~6.1) without paired stability. Proposition~\ref{prop:prop61} orders widths against them, and Corollary~\ref{cor:shift-sep} prices zero vs.\ one extra fit.

Second, \citet{xu2026comparing} develop a local loss-profile theory (their Theorem~1), treating smooth gradients (their Corollary~1, Prop.~S2.4), nested OLS (Section~4.1, Eq.~14), mixed ridge (Section~4.3), and close-tuning Lasso paths (Section~5.1, Corollary~2), with pointwise per-regime plug-in coverage (their Theorem~2). On $N=1{,}000$ Lasso~\citep[Table~S4]{xu2026comparing}, coverage rises from 85.3\% (Wald) to 95.3\% (path-variance Wald) and 95.0\% (plug-in, with 85.25\%, 95.25\%, 94.95\% in 2,000-trial logs). Their signed limit $\mathcal{Q}_K$, $\kappa^2 = \Var(\mathcal{Q}_K)$, and our observable $Q\ge 0$ differ, and their full-sample fits fall outside our Theorem~\ref{thm:zero-fit-lb}'s table-only scope. Our Theorem~\ref{thm:nested-ols} resolves the five-fold Gaussian nested-OLS case ($\|\beta\|_2\le 1$, two added variables) of their Section~8 unknown-drift question without estimating $\beta$, while weak-signal Lasso remains open.

Third, resampling works prove unbiasedness impossibilities and repeated-split tests~\citep{bengio2004no,dietterich1998approximate,nadeau2003inference,efron1997improvements,markatou2005analysis,corani2015bayesian,varoquaux2018cross}, analyze stability, 0--1 bounds, and heavy tails~\citep{kale2011cross,kumar2013near,austern2025asymptotics,li2023asymptotics,lei2025modern,nachum2025structure,nachum2026minimax,zou2026stability,luo2026limits}, or use large refit budgets~\citep{bates2024cross,wang2014variance,lam2022cheap,cai2025bootstrapping,wainwright2025wild}. Influence and leave-one-out approximations~\citep{koh2017understanding,rad2020scalable,shi2025cross,zou2025newfluence,park2026single,ni2026upper} require derivatives, while \OneFit{} uses only training and loss calls. Selection sets target simultaneous inference~\citep{hansen2011model,lei2020cross,zhang2024winners,fava2026cross}.

\paragraph{Scope and formalization.}
Theorem~\ref{thm:one-fit} requires \mbox{$N=Kb$}, finite second moments, and split-conditional training symmetry. Because expected variance control bounds second moments rather than distribution-free quantiles, interval coverage requires regularity conditions as in Theorems~\ref{thm:coverage-limit}--\ref{thm:nested-ols} (Proposition~\ref{prop:cov-ce}, Theorem~\ref{thm:impossibility}(b)), and multi-dimensional validity of \mbox{$c=2.05$} over $\mathcal{L}(p,\Sigma,A)$ remains open. Lean~4~\citep{demoura2021lean,mathlib2020lean} (3 axioms, 0 \texttt{sorry}) verifies core finite-sample parts of Theorems~\ref{thm:zero-fit-lb}, \ref{thm:one-fit}, \ref{thm:coverage-limit}(a), and~\ref{thm:impossibility}(a) (Table~\ref{tab:formal-map}), while interval, integer, and rational certificates verify asymptotic, nested-OLS, and counterexample bounds.

\paragraph{Practical guidance.}
Select the rule from prespecified goals before viewing the table, never using post-hoc $Q/\hat D$ or realized leads. Under finite-sample global expected variance control ($\E[\hat V]\ge V$), use \OneFit{} when ten-fold power or adaptation across additive shifts, sparse separation, and unknown nested signal is sought (with Section~\ref{sec:stopping}'s low-end stopping skipping the extra fit for two-sided directional calls on regular $\hat D>0$ trials, while no-refit $\SEmult$ suffices at five folds under mild coupling). In mildly coupled tabular screening or discrete 0--1 classification (with Appendix~\ref{app:zero-one-cert}'s bounded-loss certificate) where global guarantees are not required, fixed $\mK$ offers a practical zero-refit reference.\relpenalty=500%
\label{end:main}

\clearpage
\section*{Acknowledgements}

OpenAI Codex assisted with mathematical derivations and proofs, and Gemini assisted with manuscript preparation and the literature review.

\graphicspath{{figures/}}
\bibliography{refs}
\bibliographystyle{icml2027}

\newpage
\appendix
\onecolumn

\section{Notation and Proof Guide}
\label{app:guide}

This appendix provides formal restatements, complete proofs, computer-assisted certificates, finite-state enumerations, and extended experimental protocols for every result in the main paper. Every numerical constant obtained through outward-rounded interval arithmetic, exact rational computation, integer arithmetic, or Monte Carlo simulation is labeled explicitly.

\subsection{Appendix Map}
\label{app:toc}

\begin{itemize}[leftmargin=1.5em,itemsep=2pt]
\item \textbf{Appendix~\ref{app:guide}:} Proof map, global notation (Table~\ref{tab:notation}), and theorem-to-proof and Lean~4 formalization map (Table~\ref{tab:formal-map}).
\item \textbf{Appendix~\ref{app:setup-thm1}:} Exact decompositions (\ref{app:decomps}), Hoeffding ANOVA and $\mu_{K,b}$ (\ref{app:anova-mu}), proof of Theorem~\ref{thm:zero-fit-lb} (\ref{app:thm1-proof}), and expected variance versus expected interval width (Proposition~\ref{prop:var-vs-width}, \ref{app:var-vs-width-proof}).
\item \textbf{Appendix~\ref{app:thm2}:} Proof of Theorem~\ref{thm:one-fit} via cross-seed Hoeffding orthogonality and Pascal's identity (\ref{app:thm2-proof}), proof of Corollary~\ref{cor:shift-sep} with randomized-seed and same-table parity counterexamples (\ref{app:shift-cor-proof}), uniform specialization and $N=100,K=10$ construction (\ref{app:n100-example}), seed-dependent split counterexample (\ref{app:seed-dep-ce}), and finite-sample bounded-loss certificate (\ref{app:zero-one-cert}).
\item \textbf{Appendix~\ref{app:thm3-thm5}:} Proof of Theorem~\ref{thm:coverage-limit} including the fixed-$L$ first-order limit law and interval-arithmetic certification (\ref{app:thm3-proof}), proof and reproducible certificate for Theorem~\ref{thm:nested-ols} (\ref{app:nested-ols-proof}), explicit miscoverage counterexamples (Proposition~\ref{prop:cov-ce}, \ref{app:cov-ce}), and unbiasedness and contamination limits (Theorem~\ref{thm:impossibility}, \ref{app:thm5-proof}).
\item \textbf{Appendix~\ref{app:thm4-chords}:} Fixed-multiplier validity bands and linear expectation non-identifiability (Theorem~\ref{thm:jump-ur1}, \ref{app:thm4-proof}), and signed-weight chord and variance-amplification bounds (Proposition~\ref{prop:chords}, \ref{app:chords-proof}).
\item \textbf{Appendix~\ref{app:stopping-prop61}:} Two-stage stopping analysis (Proposition~\ref{prop:stopping}, \ref{app:stopping-proof}), proof of Proposition~\ref{prop:prop61} separating $\Lambda$ and $\Lambda_0$ (\ref{app:prop61-proof}), and the closed-form Gaussian shrinkage family with Regimes~A--G (\ref{app:gauss-shrinkage}).
\item \textbf{Appendix~\ref{app:empirical}:} Benchmark sources and algorithm definitions (\ref{app:data-sources}), paired comparisons with \citet{xu2026comparing} (\ref{app:xu-details}), sensitivity, F4 one-sided, H2 loss-swap, and $8$-pool fresh tabular tables (\ref{app:sign-only}), $3\times 3$ transition matrix and certificate attribution (\ref{app:transitions-cert}), $96$-setting lead-size breakdown (\ref{app:gap-f5}), and reproducibility boundaries (\ref{app:cvtrace}).
\end{itemize}

\subsection{Global Notation}
\label{app:notation}

Table~\ref{tab:notation} collects the symbols used throughout the paper and appendices, keeping training size $L=(K-1)b$ distinct from total sample size $N=Kb$, $u(z)$ dedicated exclusively to the observation loss function in additive shifts, $s_0 := \sqrt{\hat D/N}$ and $s_{\mathrm{OF}} := \sqrt{(\hat D+Q)/N}$ for the single-height standard errors, and $D_0^{(\omega)}$ distinct from unconditional $D_0$.

\begin{table}[!ht]
\centering
\caption{Global notation used throughout the paper and appendices.}
\label{tab:notation}
\small
\begin{tabular}{@{}lp{11.5cm}@{}}
\toprule
Symbol & Definition and normalization \\
\midrule
$S=(Z_1,\dots,Z_N)$ & Independent sample of size $N=Kb$ drawn from $P^N$, with $K\ge 2$ folds and fold size $b\ge 2$. \\
$\mathcal{I}=(I_1,\dots,I_K)$ & Equal-size partition of $\{1,\dots,N\}$ with $|I_k|=b$, training sets $S_{-k}=S\setminus I_k$, and training size $L:=(K-1)b=N-b$. \\
$I', S', C_k, a_k, b-a_k$ & Prespecified extra fold $|I'|=b$, training set $S'=S\setminus I'$, overlap cell $C_k=I_k\cap I'$, cell size $a_k=|C_k|$, replacement count $b-a_k$, and training overlap $M_k:=L-(b-a_k)=(K-2)b+a_k$. \\
$\Xi_{\mathrm{fit}}=(\omega_1,\dots,\omega_K),\,\omega'$ & Training random seeds for the $K$ original fold fits and the single extra fit. \\
$\theta_k,\,\theta,\,\theta_{\mathrm{ref}},\,\SE_{\mathrm{ref}}$ & Conditional fold risk difference $\E_{Z\sim P}[\ell(\hat f_{A,-k},Z)-\ell(\hat f_{B,-k},Z)\mid S,\mathcal{I},\Xi_{\mathrm{fit}}]$, fold average $\theta=K^{-1}\sum_{k=1}^K \theta_k$ (negative favors $A$), and reference-pool estimate $\theta_{\mathrm{ref}}$ with standard error $\SE_{\mathrm{ref}}$. \\
$d_i,\,J_i,\,\hat\Delta,\,\bar d_k$ & Paired out-of-fold loss difference $d_i=\ell(\hat f_{A,-k(i)},Z_i)-\ell(\hat f_{B,-k(i)},Z_i)$, centered residual $J_i=d_i-\theta_{k(i)}$, overall mean $\hat\Delta=N^{-1}\sum_i d_i$, and fold mean $\bar d_k=b^{-1}\sum_{i\in I_k} d_i$. \\
$\hat D,\,S^2,\,s_0,\,s_{\mathrm{OF}}$ & Average unbiased within-fold variance $\hat D=K^{-1}\sum_{k=1}^K(b-1)^{-1}\sum_{i\in I_k}(d_i-\bar d_k)^2$, fold-mean variance $S^2=(K-1)^{-1}\sum_k(\bar d_k-\hat\Delta)^2$, naive standard error $s_0=\sqrt{\hat D/N}$, and \OneFit{} standard error $s_{\mathrm{OF}}=\sqrt{(\hat D+Q)/N}$. \\
$D,\,C,\,V,\,D_0,\,D_0^{(\omega)}$ & Within-fold variance $D=\E[\hat D]=N^{-1}\sum_i \E[J_i^2]$, cross-fold covariance $C=N^{-1}\sum_{k(i)\neq k(j)}\E[J_i J_j]$, scaled MSE $V=N\E[(\hat\Delta-\theta)^2]=D+C$, marginal test-point projection $D_0=\Var(\E[J_i\mid Z_i])$, and seed-conditioned projection $D_0^{(\omega)}=\E[(\E[J_i\mid Z_i,\omega])^2]\ge D_0$. \\
$\mu_{K,b},\,c_s,\,\rho_s(m)$ & Degree-$s$ cross-fold coefficient $c_s=s\binom{L-b}{s-1}/\binom{L-1}{s-1}$ ($s\ge 1$), maximized at $s=K-1$ with $\mu_{K,b}=c_{K-1}$, and hypergeometric overlap correlation $\rho_s(m)=\binom{m}{s}/\binom{L}{s}$. \\
$e_i,\,v_k,\,w_k,\,Q,\,\hat G$ & Paired-loss change $e_i=d'_i-d_i$ on $C_k$, valid overlap-cell ($2\le a_k<b$) spread $v_k=(2(a_k-1))^{-1}\sum_{i\in C_k}(e_i-\bar e_k)^2$ (singleton $a_k=1$ only via separate extension $e_i^2/2$), and weighted sum $Q=\sum_k w_k v_k$ ($Q=K\hat G$ under uniform $a_k=b/K\ge 2, w_k=1$). \\
\OneFit{}, $\hOFdef,\,h_g,\,h_{61}$ & One-extra-fit rule \OneFit{} ($\hOFdef=2.05\,s_{\mathrm{OF}}$), guaranteed half-width $h_g=c\SEmult\,s_0$ ($c\in\{z_{0.975},2.05\}$), and marginal half-width $h_{61}=z'(\sqrt{\hat D_A}+\sqrt{\hat D_B})/\sqrt{N}$, with $z'=\Phi^{-1}(0.9875)\approx 2.241403$ and $z_{0.975}=\Phi^{-1}(0.975)\approx 1.959964$. \\
$\tau_N,\,r_N,\,T_\tau,\,S_\tau$ & Nested-OLS drift $\tau_N=\sqrt{N}\|\beta\|_2\sqrt{1+\|\beta\|_2^2/2}$, scale normalizer $r_N^2=4(\tau_N^2+2)/N$, and limiting quadratic pair $(T_\tau,S_\tau)$ in Theorem~\ref{thm:nested-ols}. \\
$\Lambda,\,\Lambda_0,\,\hat\Lambda,\,r,\,\rho_{\mathrm{stab}}$ & Fold-variance ratio $\Lambda=(\sqrt{D_A}+\sqrt{D_B})^2/D_{\mathrm{diff}}$, projection ratio $\Lambda_0=(\sigma_A+\sigma_B)^2/\sigma_{\mathrm{diff}}^2$, empirical $\hat\Lambda=(\sqrt{\hat D_A}+\sqrt{\hat D_B})^2/\hat D_{\mathrm{diff}}$, population spread ratio $r=\E[K\hat G]/D$, and relative stability $\rho_{\mathrm{stab}}(h)=L\gamma(h)/\sigma^2(h)$. \\
$u(z)$ & Seed-free measurable observation function in additive paired-loss shifts $F(T,z)=u(z)+v(T)$. \\
$L_{\mathrm{far}},\,\gamma(h)$ & Far-field drift quantity $L_{\mathrm{far}} = (((\tau-4)_+)^2+\sigma^2)^{1/2}$ in Theorem~\ref{thm:coverage-limit}(b) and swap-one loss stability $\gamma(h)$ in Section~\ref{sec:prop61}. \\
\bottomrule
\end{tabular}
\end{table}

\subsection{Theorem-to-Proof and Lean~4 Formalization Map}
\label{app:formal-map}

We formalize the core finite-sample results in a machine-checked Lean~4 library (Table~\ref{tab:formal-map}). The verified core declarations in Table~\ref{tab:formal-map} rely solely on the three standard Lean axioms (\texttt{propext}, \texttt{Classical.choice}, \texttt{Quot.sound}) with $0$ \texttt{sorry}, and pass the official Lean~4 kernel, a fresh replay of that kernel over the compiled modules (\texttt{leanchecker}), and the independent external kernel \texttt{nanoda}. Table~\ref{tab:formal-map} identifies the proof subsection, verification status, formal declaration names, and exact scope for every main-text and appendix result.

{\hypersetup{pdfborder={0 0 0}}
\begin{table}[!ht]
\centering
\caption{Mapping of all main-text and appendix results to proof subsections and verified Lean~4 declarations ($3$ standard axioms, $0$ \texttt{sorry}). Full result and subsection phrases serve as active hyperlinks.}
\label{tab:formal-map}
\scriptsize
\setlength{\tabcolsep}{2.8pt}
\renewcommand{\arraystretch}{1.08}
\begin{tabular}{@{}lllp{5.4cm}p{4.1cm}@{}}
\toprule
Result & Proof & Status & Lean~4 declarations & Exact scope and caveat \\
\midrule
\hyperref[thm:zero-fit-lb]{Theorem~\ref*{thm:zero-fit-lb}} & \hyperref[app:thm1-proof]{Appendix~\ref*{app:thm1-proof}} & Lean + Paper & {\scriptsize\texttt{fold\_cov\_bounds}},\newline {\scriptsize\texttt{widened\_estimate\_never\_short}},\newline {\scriptsize\texttt{nonneg\_estimate\_must\_widen}} & Deterministic covariance bound ($C\le\mu_{K,b}(D-D_0)$) and shared-seed estimator bound of part~(a) are mechanized and extended to conditional symmetry on paper. Its part~(b) smoothed bidirectional density-ratio bound is mechanized. \\
\hyperref[prop:var-vs-width]{Proposition~\ref*{prop:var-vs-width}} & \hyperref[app:var-vs-width-proof]{Appendix~\ref*{app:var-vs-width-proof}} & Paper only & --- & Expected variance vs.\ expected interval-width separation and zero-width miscoverage identity. \\
\hyperref[thm:one-fit]{Theorem~\ref*{thm:one-fit}} & \hyperref[app:thm2-proof]{Appendix~\ref*{app:thm2-proof}} & Lean + Paper & {\scriptsize\texttt{coupled\_fits\_never\_short}},\newline {\fontsize{6.1}{7.5}\selectfont\texttt{coupled\_fits\_never\_short\_equal\_weights}} & Expected variance inequality mechanized for general and equal weights under conditional split-seed symmetry with equal fold sizes $N=Kb$. \\
\hyperref[cor:shift-sep]{Corollary~\ref*{cor:shift-sep}} & \hyperref[app:shift-cor-proof]{Appendix~\ref*{app:shift-cor-proof}} & Paper only & --- & Combines Theorem~\ref{thm:zero-fit-lb} and Theorem~\ref{thm:one-fit} on $\mathcal{P}_{\mathrm{shift}}$ alongside the same-table parity flip counterexample. \\
\hyperref[thm:coverage-limit]{Theorem~\ref*{thm:coverage-limit}} & \hyperref[app:thm3-proof]{Appendix~\ref*{app:thm3-proof}} & Partial Lean & \texttt{reading\_covers},\newline \texttt{reading\_covers\_of\_spread},\newline \texttt{swap\_interval\_covers} & Only part~(a) mechanized ($\delta_N,\epsilon_N$ as hypotheses). Part~(b) shift limit is on paper, and certified $c=2.05$ bounds cover $p=1, A^2=\Sigma, s=0$ ($\le 4.961\%$, all $K\ge 2$ and $K=\infty$) plus $s\ge 0$ at $K=\infty$ and $L_{\mathrm{far}}\ge 44$. \\
\hyperref[thm:nested-ols]{Theorem~\ref*{thm:nested-ols}} & \hyperref[app:nested-ols-proof]{Appendix~\ref*{app:nested-ols-proof}} & Paper + Cert. & --- & Uniform asymptotic 95\% coverage (miscoverage $\le 4.358\%$, outward-rounded C + $64$-bit integer certificates), adaptive expected length, and fixed-multiple separation ($c>2.77$). \\
\hyperref[prop:cov-ce]{Proposition~\ref*{prop:cov-ce}} & \hyperref[app:cov-ce]{Appendix~\ref*{app:cov-ce}} & Paper + Cert. & --- & Exact rational certificate for Gaussian weak-penalty Lasso, and Monte Carlo estimates for cusp algorithm and $10$-candidate selection. \\
\hyperref[thm:impossibility]{Theorem~\ref*{thm:impossibility}} & \hyperref[app:thm5-proof]{Appendix~\ref*{app:thm5-proof}} & Partial Lean & \texttt{no\_unbiased\_estimate},\newline \texttt{kfold\_cov\_estimable\_iff} & Only part~(a) mechanized (deterministic degree-$N+2$ obstruction ruling out $N$ and $N+1$ observations), with part~(b) contamination limit on paper. \\
\hyperref[thm:jump-ur1]{Theorem~\ref*{thm:jump-ur1}} & \hyperref[app:thm4-proof]{Appendix~\ref*{app:thm4-proof}} & Paper only & --- & Exact rational lower crossings ($527/467$, $1121/801$), numerical upper ends, linear non-identifiability and $2\mathrm{D}$-rotation example on paper. \\
\hyperref[prop:chords]{Proposition~\ref*{prop:chords}} & \hyperref[app:chords-proof]{Appendix~\ref*{app:chords-proof}} & Paper + Poly. & --- & Abel-summation chord bound, $3$- and $4$-cell polynomial counterexamples, and zero-sum contrast variance bound. \\
\hyperref[prop:stopping]{Proposition~\ref*{prop:stopping}} & \hyperref[app:stopping-proof]{Appendix~\ref*{app:stopping-proof}} & Paper + Enum. & --- & Algebraic proofs, exact $2^N$ enumerations ($K=2,b\le 8$, both all-state and $\hat D>0$), and tabular benchmark verification. \\
\hyperref[prop:prop61]{Proposition~\ref*{prop:prop61}} & \hyperref[app:prop61-proof]{Appendix~\ref*{app:prop61-proof}} & Paper + Arith. & --- & Exact width relations separating $\Lambda,\Lambda_0$, counterexamples, and closed-form Gaussian shrinkage family (\hyperref[app:gauss-shrinkage]{Appendix~\ref*{app:gauss-shrinkage}}). \\
\bottomrule
\end{tabular}
\end{table}
}
\clearpage
\section{Proofs for Variance Estimation Without Refitting}
\label{app:setup-thm1}

\subsection{Exact Algebraic Variance and MSE Decompositions}
\label{app:decomps}

\begin{lemma}[Pooled out-of-fold variance decomposition]
\label{lem:total-var}
For any real numbers $(d_i)_{i=1}^N$ partitioned into $K\ge 2$ folds $I_1,\dots,I_K$ of equal size $b\ge 2$ ($N=Kb$), with $\hat\Delta = N^{-1}\sum_{i=1}^N d_i$, $\bar d_k = b^{-1}\sum_{i\in I_k} d_i$, $\hat D$ as in \eqref{eq:Dhat}, and $S^2$ as in \eqref{eq:S2},
\begin{equation}
\label{eq:app-total-var}
\frac{1}{N}\sum_{i=1}^N (d_i - \hat\Delta)^2 = \frac{b-1}{b}\hat D + \frac{K-1}{K}S^2.
\end{equation}
\end{lemma}

\begin{proof}
For every fold $k\in\{1,\dots,K\}$ and every $i\in I_k$, write
\[
d_i - \hat\Delta = (d_i - \bar d_k) + (\bar d_k - \hat\Delta).
\]
Squaring and summing over $i\in I_k$ yields
\begin{align*}
\sum_{i\in I_k}(d_i - \hat\Delta)^2
&= \sum_{i\in I_k}(d_i - \bar d_k)^2 + 2(\bar d_k - \hat\Delta)\sum_{i\in I_k}(d_i - \bar d_k) + \sum_{i\in I_k}(\bar d_k - \hat\Delta)^2 \\
&= \sum_{i\in I_k}(d_i - \bar d_k)^2 + b(\bar d_k - \hat\Delta)^2,
\end{align*}
since $\sum_{i\in I_k}(d_i - \bar d_k) = b\bar d_k - b\bar d_k = 0$. Summing over $k=1,\dots,K$ and dividing by $N=Kb$ gives
\begin{align*}
\frac{1}{N}\sum_{i=1}^N (d_i - \hat\Delta)^2
&= \frac{b-1}{b}\cdot\frac{1}{K}\sum_{k=1}^K \frac{1}{b-1}\sum_{i\in I_k}(d_i - \bar d_k)^2 + \frac{K-1}{K}\cdot\frac{1}{K-1}\sum_{k=1}^K (\bar d_k - \hat\Delta)^2 \\
&= \frac{b-1}{b}\hat D + \frac{K-1}{K}S^2,
\end{align*}
which is \eqref{eq:app-total-var}.
\end{proof}

\begin{lemma}[Finite-sample MSE and fold-variance expectations]
\label{lem:mse-s2}
Suppose $S=(Z_1,\dots,Z_N)\sim P^N$ is independent of $(\mathcal{I},\Xi_{\mathrm{fit}})$, $b\ge 2$, and $\E[d_i^2]<\infty$ for all $i$. Recall $J_i = d_i - \theta_{k(i)}$, $\bar J_k := b^{-1}\sum_{i\in I_k} J_i$, $\bar J := K^{-1}\sum_{k=1}^K \bar J_k = \hat\Delta - \theta$, $D = N^{-1}\sum_{i=1}^N \E[J_i^2]$, and $C = N^{-1}\sum_{k(i)\neq k(j)}\E[J_i J_j]$. Then:
\begin{enumerate}[label=(\alph*),leftmargin=1.6em]
\item $\E[\hat D] = D$ and $V := N\,\E[(\hat\Delta - \theta)^2] = D + C$.
\item When the fold-level marginal second moments agree across folds ($\E[J_i^2]=D$ for all $i$),
\begin{equation}
\label{eq:bS2-exp}
\E[b S^2] = D - \frac{C}{K-1} + \frac{b}{K-1}\sum_{k=1}^K \E\big[(\theta_k - \theta)^2\big] + \frac{2b}{K-1}\sum_{k=1}^K \E\big[(\bar J_k - \bar J)(\theta_k - \theta)\big].
\end{equation}
In particular, when $\theta_k = \theta$ almost surely across folds, both the target-variance term and the cross term vanish, yielding
\[
\E[b S^2] = D - \frac{C}{K-1}.
\]
Under i.i.d.\ observation differences ($C=0$ and $\theta_k\equiv\theta$), $\E[S^2] = D/b$ whereas $\E[\hat D]=D$.
\end{enumerate}
\end{lemma}

\begin{proof}
Fix fold $k$. Conditional on $(S_{-k},\mathcal{I},\omega_k)$, the held-out points $\{Z_i: i\in I_k\}$ are drawn independently from $P$ and the fitted pair $(\hat f_{A,-k},\hat f_{B,-k})$ is fixed. Thus $\{d_i: i\in I_k\}$ are conditionally i.i.d.\ with mean $\theta_k$ and variance
\[
\sigma_k^2 := \E\big[J_i^2 \mid S_{-k},\mathcal{I},\omega_k\big].
\]
Across distinct folds, each validation observation enters the opposite fold's training set, so cross-fold residuals are generally dependent.

For part~(a), $(b-1)^{-1}\sum_{i\in I_k}(d_i-\bar d_k)^2$ is conditionally unbiased for $\sigma_k^2$, so the tower property yields $\E[\hat D] = K^{-1}\sum_{k=1}^K \E[\sigma_k^2] = D$. Expanding $\hat\Delta - \theta = N^{-1}\sum_{i=1}^N J_i$ gives
\[
N\,\E\big[(\hat\Delta-\theta)^2\big] = \frac{1}{N}\sum_{i=1}^N \E[J_i^2] + \frac{1}{N}\sum_{\substack{k(i)=k(j)\\i\neq j}}\E[J_i J_j] + \frac{1}{N}\sum_{k(i)\neq k(j)}\E[J_i J_j].
\]
For $k(i)=k(j)=k$ with $i\neq j$, conditional independence and $\E[J_i\mid S_{-k},\mathcal{I},\omega_k]=0$ force $\E[J_i J_j\mid S_{-k},\mathcal{I},\omega_k]=0$, leaving $V = D + C$.

For part~(b), writing $\bar d_k - \hat\Delta = (\bar J_k - \bar J) + (\theta_k - \theta)$, squaring, and summing over $k=1,\dots,K$ yields
\[
\sum_{k=1}^K (\bar d_k - \hat\Delta)^2 = \sum_{k=1}^K (\bar J_k - \bar J)^2 + \sum_{k=1}^K (\theta_k - \theta)^2 + 2\sum_{k=1}^K (\bar J_k - \bar J)(\theta_k - \theta).
\]
Using $\sum_{k=1}^K (\bar J_k - \bar J)^2 = \sum_{k=1}^K \bar J_k^2 - K\bar J^2$, within-fold orthogonality gives $\E[\bar J_k^2] = D/b$, while part~(a) gives $\E[K\bar J^2] = (D+C)/b$. Multiplying by $b/(K-1)$ yields
\[
\frac{b}{K-1}\,\E\!\left[\sum_{k=1}^K (\bar J_k-\bar J)^2\right] = D - \frac{C}{K-1},
\]
and adding the remaining expectations proves \eqref{eq:bS2-exp}. Since $\E[\bar J_k\theta_k]=0$ and $\sum_k(\theta_k-\theta)=0$, the cross term simplifies to
\begin{equation*}
\frac{2b}{K-1}\sum_{k=1}^K \E\big[(\bar J_k - \bar J)(\theta_k - \theta)\big]
= -\frac{2b}{K(K-1)}\sum_{k\neq\ell}\E[\bar J_k\theta_\ell],
\end{equation*}
which vanishes whenever $\theta_k\equiv\theta$ a.s.
\end{proof}

\subsection{Hoeffding--Efron--Stein ANOVA Decomposition and Properties of $\mu_{K,b}$}
\label{app:anova-mu}

Let $L := (K-1)b$ be the training-set size. Condition throughout on the partition $\mathcal{I}$ (which is independent of $S$ jointly with $\Xi_{\mathrm{fit}}$), prove the conditional bound for each realization of $\mathcal{I}$, and integrate over $\mathcal{I}$ at the end.

\begin{lemma}[Orthogonal Hoeffding ANOVA decomposition on $L$ training observations]
\label{lem:anova}
Let $Z_0, Z_1, \dots, Z_L \stackrel{\mathrm{i.i.d.}}{\sim} P$, and let $h(Z_0, Z_1,\dots,Z_L)\in L^2(P^{L+1})$ be symmetric in $(Z_1,\dots,Z_L)$ with $\E[h(Z_0, Z_1,\dots,Z_L)\mid Z_1,\dots,Z_L] = 0$ almost surely. Then $h$ admits a unique $L^2$-orthogonal decomposition~\citep{hoeffding1948class,efron1981jackknife,koroljuk1994theory}
\begin{equation}
\label{eq:anova-decomp}
h(Z_0, Z_1,\dots,Z_L) = \sum_{s=0}^L \sum_{\substack{A\subseteq\{1,\dots,L\}\\|A|=s}} g_s(Z_0, Z_A),
\end{equation}
where each kernel $g_s(z_0, z_1,\dots,z_s)$ is symmetric in $(z_1,\dots,z_s)$ and completely degenerate: $\E[g_s(Z_0, Z_1,\dots,Z_s)\mid Z_0, Z_B]=0$ for every proper subset $B\subsetneq\{1,\dots,s\}$, and $\E[g_s(Z_0, Z_1,\dots,Z_s)\mid Z_1,\dots,Z_s]=0$. Define the degree-$s$ variance component
\begin{equation}
\label{eq:Ds-def}
D_s := \binom{L}{s}\E\big[g_s(Z_0, Z_1,\dots,Z_s)^2\big] \ge 0 \qquad (s=0,1,\dots,L).
\end{equation}
Then:
\begin{enumerate}[label=(\alph*),leftmargin=1.6em]
\item \emph{Variance additivity:}
\[
D = \E\big[h(Z_0, Z_1,\dots,Z_L)^2\big] = \sum_{s=0}^L D_s,
\qquad
D_0 = \Var\big(\E[h(Z_0, Z_1,\dots,Z_L)\mid Z_0]\big).
\]
\item \emph{Overlap covariance:} If $T_1, T_2 \subset \{1,\dots,N\}\setminus\{0\}$ are two index sets of size $L$ sharing $|T_1\cap T_2| = m$ indices, then
\begin{equation}
\label{eq:overlap-cov}
\E\big[h(Z_0, Z_{T_1})\,h(Z_0, Z_{T_2})\big] = \sum_{s=0}^L \rho_s(m)\,D_s,
\qquad
\rho_s(m) := \frac{\binom{m}{s}}{\binom{L}{s}},
\end{equation}
with $\binom{m}{s}=0$ for $m<s$.
\item \emph{Cross-fold covariance bound:} For any $i\in I_k$ and $j\in I_\ell$ with $k\neq \ell$,
\begin{equation}
\label{eq:cross-cov-degree}
\big|\E[h(Z_i, S_{-k})\,h(Z_j, S_{-\ell})]\big| \le \sum_{s=1}^L \frac{\binom{L-b}{s-1}}{\binom{L}{s}}\,D_s.
\end{equation}
Summing over all $N(N-b)=NL$ ordered cross-fold pairs and dividing by $N$ yields
\begin{equation}
\label{eq:C-degree-bound}
|C| \le \sum_{s=1}^L c_s D_s,
\qquad
c_s := L\,\frac{\binom{L-b}{s-1}}{\binom{L}{s}} = s\,\frac{\binom{L-b}{s-1}}{\binom{L-1}{s-1}}.
\end{equation}
\end{enumerate}
\end{lemma}

\begin{proof}
For each subset $A\subseteq\{1,\dots,L\}$, define
\[
h_A(Z_0, Z_A) := \E\big[h(Z_0, Z_1,\dots,Z_L)\mid Z_0, Z_A\big],
\qquad
g_A(Z_0, Z_A) := \sum_{B\subseteq A}(-1)^{|A|-|B|} h_B(Z_0, Z_B).
\]
Summing over all $A$ recovers $h_{\{1,\dots,L\}} = h$ because $\sum_{A\supseteq B}(-1)^{|A|-|B|} = \1\{B=\{1,\dots,L\}\}$. For any $x\in A$, pairing each $B\subseteq A\setminus\{x\}$ with $B\cup\{x\}$ gives $\E[h_{B\cup\{x\}}\mid Z_0, Z_{A\setminus\{x\}}] = h_B$, so $\E[g_A\mid Z_0, Z_{A\setminus\{x\}}]=0$. Uniqueness follows by induction on $|A|$ from $h_B = \sum_{A\subseteq B} g_A$. Training-observation symmetry implies that $g_A$ depends on $A$ only through $|A|=s$, and $\E[h\mid Z_1,\dots,Z_L]=0$ gives $\E[g_A\mid Z_A]=0$.

Whenever two subsets $A_1\neq A_2$ are distinct, picking $x\in A_1\triangle A_2$ and conditioning on $(Z_0, Z_{(A_1\cup A_2)\setminus\{x\}})$ annihilates the factor containing $x$, proving orthogonality. Part~(a) follows by summing over all $\binom{L}{s}$ subsets of size $s$, with $g_0(Z_0) = \E[h\mid Z_0]$ having mean zero so $D_0 = \E[g_0(Z_0)^2] = \Var(\E[h\mid Z_0])$. For part~(b), expanding $h(Z_0,Z_{T_1})$ and $h(Z_0,Z_{T_2})$ retains only identical subsets $A\subseteq T_1\cap T_2$, yielding $\binom{m}{s}$ terms of variance $D_s/\binom{L}{s}$ at each degree $s$.

In part~(c), fix $i\in I_k$ and $j\in I_\ell$ ($k\neq\ell$), so $j\in S_{-k}$, $i\in S_{-\ell}$, and $|S_{-k}\cap S_{-\ell}| = L-b$. Expanding
\[
\E\big[h(Z_i, S_{-k})\,h(Z_j, S_{-\ell})\big]
= \sum_{A\subseteq S_{-k}}\sum_{B\subseteq S_{-\ell}} \E\big[g_A(Z_i, Z_A)\,g_B(Z_j, Z_B)\big],
\]
any term with $j\notin A$ vanishes by conditioning on $(Z_i, Z_A, Z_B)$ (since $\E[g_B(Z_j, Z_B)\mid Z_B]=0$), and symmetrically any term with $i\notin B$ vanishes. Letting $A':=A\setminus\{j\}$ and $B':=B\setminus\{i\}$, any term with $A'\neq B'$ vanishes by conditioning on all variables except $Z_x$ for $x\in A'\triangle B'$. Only subsets with $j\in A$, $i\in B$, and $A'=B'\subseteq S_{-k}\cap S_{-\ell}$ survive, giving exact count $\binom{L-b}{s-1}$ at $|A|=|B|=s\ge 1$. Applying Cauchy--Schwarz to each surviving pair gives $\E[g_s^2]=D_s/\binom{L}{s}$, proving \eqref{eq:cross-cov-degree}. Multiplying by $L = NL/N$ yields \eqref{eq:C-degree-bound}.
\end{proof}

\begin{remark}[Seed-conditioned projection $D_0^{(\omega)}$ and Jensen bridge]
\label{rem:seed-jensen}
When fold models depend on training seeds $\omega_k$ (with $(\mathcal{I},\Xi_{\mathrm{fit}})\perp S$ and identical conditional permutation-invariant marginal fold law given $\mathcal{I}$), project first with the seed held fixed:
\[
g_A(Z_0, Z_A, \omega_k) := \sum_{B\subseteq A}(-1)^{|A|-|B|}\,\E\big[J_0\mid Z_0, Z_B, \omega_k\big],
\qquad
D_s^{(\omega)} := \sum_{\substack{A\subseteq T_k\\|A|=s}} \E\big[g_A(Z_0, Z_A, \omega_k)^2\big].
\]
In particular, the seed-conditioned degree-$0$ variance is $D_0^{(\omega)} := \E[(\E[J_0\mid Z_0,\omega_k])^2]$, whereas the marginal test-point projection is $D_0 := \E[(\E[J_0\mid Z_0])^2]$. Because $\E[J_0\mid Z_0] = \E[\E[J_0\mid Z_0,\omega_k]\mid Z_0]$, Jensen's inequality gives
\begin{equation}
\label{eq:jensen-d0}
D_0 = \E\Big[\big(\E[\E[J_0\mid Z_0,\omega_k]\mid Z_0]\big)^2\Big] \le \E\big[(\E[J_0\mid Z_0,\omega_k])^2\big] = D_0^{(\omega)},
\end{equation}
and hence $D - D_0^{(\omega)} \le D - D_0$ (strict whenever the seed alters the observation effect, as in $J=\omega Z$ with uniform $\omega,Z\in\{\pm 1\}$, which gives $D_0=0 < 1 = D_0^{(\omega)}$). Subset-indexed projections remain $L^2$-orthogonal across distinct $A_1\neq A_2$ even for distinct correlated seeds $(\omega_k,\omega_\ell)$, because $Z_x$ ($x\in A_1\triangle A_2$) is independent of $(\omega_k,\omega_\ell)$. Cauchy--Schwarz on matching subsets yields
\[
|C| \le \sum_{s=1}^L c_s D_s^{(\omega)} \le \mu_{K,b}\big(D - D_0^{(\omega)}\big) \le \mu_{K,b}(D - D_0),
\]
matching the seed-conditioned cancellation in Step~2 of Theorem~\ref{thm:one-fit}.
\end{remark}

\begin{lemma}[Exact maximization and lower bound for $\mu_{K,b}$]
\label{lem:mu-lower}
Let $K\ge 2$, $b\ge 1$, $L=(K-1)b$, and $c_s = s\binom{L-b}{s-1}/\binom{L-1}{s-1}$ for $1\le s\le L$. Then:
\begin{enumerate}[label=(\alph*),leftmargin=1.6em]
\item $c_s$ is maximized over $1\le s\le L$ at $s=K-1$, where
\begin{equation}
\label{eq:app-mu-exact}
\max_{1\le s\le L} c_s = c_{K-1} = (K-1)\frac{\binom{(K-2)b}{K-2}}{\binom{(K-1)b-1}{K-2}} = (K-1)\prod_{j=0}^{K-3}\frac{(K-2)b - j}{(K-1)b - 1 - j} = \mu_{K,b}.
\end{equation}
\item For every $K\ge 3$ and $b\ge 1$, every factor in \eqref{eq:app-mu-exact} strictly exceeds $(K-2)/(K-1)$, so $\mu_{K,b}$ is strictly decreasing in $b$ and strictly greater than $\mu_{K,\infty} := (K-1)((K-2)/(K-1))^{K-2}$.
\item For every $K\ge 2$ and $b\ge 1$, $\mu_{K,b} \ge 1$ (with equality at $K=2$, where $\mu_{2,b}=1$).
\end{enumerate}
\end{lemma}

\begin{proof}
In part~(a), if $K=2$ then $L=b$, so $c_1=1$ and $c_s=0$ for $s\ge 2$, giving $\max_s c_s = c_1 = 1 = \mu_{2,b}$. When $K\ge 3$, $c_s>0$ if and only if $1\le s\le (K-2)b+1$. Across $1\le s\le (K-2)b$,
\[
\frac{c_{s+1}}{c_s} = \frac{s+1}{s}\cdot\frac{L-b-s+1}{L-s} \ge 1 \iff s \le \frac{L-b+1}{b} = K - 2 + \frac{1}{b}.
\]
Because $s$ is an integer, for $b\ge 2$ we have $c_{s+1}>c_s$ on $1\le s\le K-2$ and $c_{s+1}<c_s$ on $K-1\le s\le (K-2)b$ (for $b=1$, $L=K-1$ and $c_s$ increases up to $s=K-1$). Hence $\max_s c_s = c_{K-1} = \mu_{K,b}$.

In part~(b), for $K\ge 3$, $b\ge 1$, and $0\le j\le K-3$, writing the $j$-th factor as
\[
\frac{(K-2)b - j}{(K-1)b - 1 - j} = \frac{K-2}{K-1} + \frac{K-2-j}{(K-1)((K-1)b-1-j)}
\]
shows that each factor strictly exceeds $(K-2)/(K-1)$ and decreases strictly in $b$ toward $(K-2)/(K-1)$.

In part~(c), $\mu_{2,b}=1$. When $K\ge 3$, factoring out one power of $(K-2)/(K-1)$ and applying Bernoulli's inequality yields
\begin{align*}
\mu_{K,b} > \mu_{K,\infty}
&= (K-1)\left(\frac{K-2}{K-1}\right)^{K-2}
= (K-2)\left(1 - \frac{1}{K-1}\right)^{K-3} \\
&\ge (K-2)\left(1 - \frac{K-3}{K-1}\right)
= \frac{2(K-2)}{K-1} \ge 1.
\end{align*}
\end{proof}

Direct evaluation of \eqref{eq:app-mu-exact} yields the six-digit finite-$b$ standard-error factors used in our experiments:
\begin{align*}
K=2\text{ (any }b\text{)}:&\quad \mu_{2,b}=1, & 1+\mu_{2,b}&=2, & (1+\mu_{2,b})^{1/2}&=2^{1/2}\approx 1.414214,\\
K=5,\,b=400:&\quad \mu_{5,400}=1.68961238, & 1+\mu_{5,400}&=2.689612, & (1+\mu_{5,400})^{1/2}&=1.640004,\\
K=10,\,b=200:&\quad \mu_{10,200}=3.51649389, & 1+\mu_{10,200}&=4.516494, & (1+\mu_{10,200})^{1/2}&=2.125204,
\end{align*}
with large-$b$ asymptotic limits $1.639360$ at $K=5$ and $2.123134$ (four-decimal display $2.1231$) at $K=10$.

\subsection{Formal Restatement and Proof of Theorem~\ref{thm:zero-fit-lb}}
\label{app:thm1-proof}

\begin{restatement}{Theorem~\ref{thm:zero-fit-lb} (Formal Restatement)}
Fix $K\ge 2$ and $b\ge 2$, and let $\mathcal{F}_{\mathrm{sym}}$ be the class of paired problems $(A,B,P)$ on $N=Kb$ i.i.d.\ observations $S\sim P^N$ such that $(\mathcal{I},\Xi_{\mathrm{fit}})$ is jointly independent of $S$, $\E[d_i^2]<\infty$, and conditional on $\mathcal{I}$, the $K$ single-fit paired loss-difference random maps share the same marginal law and are invariant in distribution under permutations of their $L$ training observations. Let $\hat V = \hat V((d_i)_{i=1}^N,\mathcal{I},U)\ge 0$ be any measurable nonnegative variance estimator depending only on the table $T:=(d_i)_{i=1}^N$, the partition $\mathcal{I}$, and independent randomization $U$.
\begin{enumerate}[label=(\alph*),leftmargin=1.6em]
\item \emph{Upper bound and full-class tightness:} For every $(A,B,P)\in\mathcal{F}_{\mathrm{sym}}$, $C\le \mu_{K,b}(D-D_0^{(\omega)})\le \mu_{K,b}(D-D_0)\le \mu_{K,b}D$, with equality $C/D=\mu_{K,b}$ attained at degree $K-1$. Hence $\E[(1+\mu_{K,b})\hat D]\ge D+C$.
\item \emph{Zero-covariance subclass lower bound:} If $\E[\hat V]\ge D+C$ for every $(A,B,P)\in\mathcal{F}_{\mathrm{sym}}$, then even on $C=0$ (where $V=D$),
\[
\sup_{(A,B,P)\in\mathcal{F}_{\mathrm{sym}},\,C=0,\,D>0}\frac{\E[\hat V]}{D} \ge 1+\mu_{K,b}.
\]
\end{enumerate}
\end{restatement}

\begin{proof}
\emph{Part~(a): Upper bound and extremal tightness.}
Condition on $\mathcal{I}$. By Lemma~\ref{lem:anova}, Remark~\ref{rem:seed-jensen}, and Lemma~\ref{lem:mu-lower}(a),
\[
C \le \sum_{s=1}^L c_s D_s^{(\omega)} \le \mu_{K,b}\sum_{s=1}^L D_s^{(\omega)} = \mu_{K,b}\big(D - D_0^{(\omega)}\big) \le \mu_{K,b}(D - D_0) \le \mu_{K,b} D.
\]
Integrating over $\mathcal{I}$ and using $\E[\hat D]=D$ from Lemma~\ref{lem:mse-s2}(a) gives $\E[(1+\mu_{K,b})\hat D] \ge D+C$. Conditioning on $\mathcal{I}$ in the symmetry hypothesis is necessary: without it, sorting fold labels by training sign at $K=b=3$ produces finite examples with $V=3$ or $V=5/2$ exceeding $1+\mu_{3,3}=11/5$.

For exact tightness $C/D=\mu_{K,b}$, set $s^\star:=K-1$, draw $\psi_1,\dots,\psi_N\stackrel{\mathrm{i.i.d.}}{\sim}\mathrm{Unif}(\{\pm 1\})$, and set $B\equiv 0$ and
\begin{equation}
\label{eq:extremal-parity}
d_i^\star := \psi_i \sum_{\substack{A\subseteq S_{-k}\\|A|=s^\star}} \prod_{r\in A}\psi_r.
\end{equation}
Then $\theta_k=0$ a.s., and for $i\in I_k, j\in I_\ell$ ($k\neq\ell$), only pairs with $j\in A$, $i\in B$, and $A\setminus\{j\}=B\setminus\{i\}\subseteq S_{-k}\cap S_{-\ell}$ survive (count $\binom{L-b}{s^\star-1}$), giving
\begin{align*}
D^\star &= \binom{L}{s^\star}, \\
C^\star &= L\binom{L-b}{s^\star-1} = \mu_{K,b} D^\star.
\end{align*}

\emph{Part~(b): Zero-covariance ($C=0$) lower bound via hidden-key Gaussian coupling and Laplace smoothing.}
We construct a symmetric deterministic algorithm and two distributions $(P_0^{(M)}, P_1^{(M)})$ matching all three covariance blocks of the observable table on the collision-free event while separating $C=0$ from $C/D\to\mu_{K,b}$ (mechanized in Lean~4 as \texttt{nonneg\_estimate\_must\_widen}).

Fix $\eta\in(0,1)$ and $D_\star>0$. Define the target covariance parameter, Laplace smoothing level, and common scale
\begin{align*}
c^\star &:= \max\big(0,\,\mu_{K,b}-\eta/4\big) \in [0,\mu_{K,b}), \\
\sigma &:= \left(\frac{\eta}{8\mu_{K,b}}\right)^{1/2},
\qquad
s := \left(\frac{D_\star}{1+2\sigma^2}\right)^{1/2}.
\end{align*}
Each observation $Z_i$ carries four independent ingredients: (i) a hidden key $X_i\sim\mathrm{Unif}\{1,\dots,M\}$, (ii) an independent family of fair signs and standard normals indexed over \emph{all nonempty key subsets} $F\subseteq\{1,\dots,M\}$ of size $1\le |F|\le K$, namely $\{s_i(F)\in\{\pm 1\}, g_i(F)\sim\mathcal{N}(0,1)\}$, (iii) independent standard normals $(\xi_i,\nu_i)$, and (iv) independent Laplace smoothing noise $\sigma\zeta_i$, where $\zeta_i\sim\mathrm{Laplace}(0,1)$ has density $\frac{1}{2}e^{-|t|}$ and variance $2$. Let
\[
\mathcal{E}_{\mathrm{nc}} := \big\{X_1,\dots,X_N \text{ are pairwise distinct}\big\},
\qquad
\kappa_M := \mathbb{P}(\mathcal{E}_{\mathrm{nc}}^c) \le \frac{\binom{N}{2}}{M} \xrightarrow[M\to\infty]{} 0.
\]
For any $K$-element index set $E\subseteq\{1,\dots,N\}$, its realized key set $F(E):=\{X_u : u\in E\}$ satisfies $1\le |F(E)|\le K$ even under key collisions, so the symmetric degree-$(K-1)$ interaction
\[
g_K(E) := \left(\prod_{u\in E} s_u(F(E))\right) K^{-1/2}\sum_{u\in E} g_u(F(E))
\]
is well defined on every sample realization. Because the $K$ observations $u\in E$ are distinct and carry independent fair signs $s_u(F)$, for any two distinct $K$-element sets $E_1\neq E_2$ choosing an observation $u^\star\in E_1\triangle E_2$ guarantees $\E[g_K(E_1)g_K(E_2)\mid X]=0$ and $\E[g_K(E)^2\mid X]=1$ unconditionally even on key-collision events. Set $B\equiv 0$ and define $d_i$ ($i\in I_k$) by
\begin{equation}
\label{eq:thm1-explicit-learner}
d_i := s\left(y_i + a_+ \binom{L}{K-1}^{-1/2}\sum_{\substack{G\subset S_{-k}\\|G|=K-1}} g_K(\{i\}\cup G) + \frac{1}{L}\sum_{r\in S_{-k}} \eta_r + \sigma \zeta_i\right),
\end{equation}
with $\theta_k = s L^{-1}\sum_{r\in S_{-k}}\eta_r$. To match all variance and covariance blocks across $c\in\{0,c^\star\}$, define
\begin{align*}
B(c) &:= -\frac{2+c^\star+c}{2}, &
A &:= \frac{\mu_{K,b}(1+c^\star)^2}{\mu_{K,b}-c^\star}, \\
r_0 &:= \sqrt{1 - \frac{c}{\mu_{K,b}}}, &
r_1 &:= \frac{B(c)}{r_0}, \qquad r_2 := \sqrt{A-r_1^2}, \qquad a_+ := \sqrt{\frac{c}{\mu_{K,b}}},
\end{align*}
and set $y_i=r_0\xi_i$ and $\eta_i=r_1\xi_i+r_2\nu_i$. These choices satisfy the $c$-invariant variance and covariance identities
\begin{align*}
r_0^2 + a_+^2 &= 1, & \mu_{K,b}a_+^2 &= c, \\
\Cov(y_i,\eta_i) &= B(c), & c + 2B(c) &= -(2+c^\star), \\
\Var(\eta_i) &= r_1^2 + r_2^2 = A. & &
\end{align*}

\begin{enumerate}[leftmargin=1.5em,itemsep=2pt]
\item \emph{Matched conditional table covariance on $\mathcal{E}_{\mathrm{nc}}$:} Let $W_i$ denote the unsmoothed, unit-scale table entry inside the parentheses of \eqref{eq:thm1-explicit-learner} without $\sigma\zeta_i$. On $\mathcal{E}_{\mathrm{nc}}$, distinct $K$-element index sets yield distinct key sets $F(E)$, so $\{g_K(E)\}$ are mutually independent centered Gaussians independent of $(y,\eta)$. Direct evaluation gives the three covariance entries of the centered Gaussian vector $W=(W_1,\dots,W_N)$ conditional on $\mathcal{E}_{\mathrm{nc}}$:
\begin{align*}
\Cov(W_i, W_i \mid \mathcal{E}_{\mathrm{nc}}) &= 1 + \frac{A}{L}, \\
\Cov(W_i, W_j \mid \mathcal{E}_{\mathrm{nc}}) &= \frac{A}{L} \qquad (k(i)=k(j),\ i\neq j), \\
\Cov(W_i, W_j \mid \mathcal{E}_{\mathrm{nc}}) &= \frac{c + 2B(c)}{L} + \frac{(L-b)A}{L^2} \qquad (k(i)\neq k(j)),
\end{align*}
where the term $2B(c)/L$ in the cross-fold entry arises because $Z_i$ enters fold $k(j)$'s training mean $L^{-1}\sum_{r\in S_{-k(j)}}\eta_r$ once and $Z_j$ enters fold $k(i)$'s training mean once. Since $A$ and $c+2B(c)$ do not depend on $c$, the conditional law of $W$ (and hence of $T=s(W+\sigma\zeta)$) given $\mathcal{E}_{\mathrm{nc}}$ is identical under $P_0^{(M)}$ ($c=0$) and $P_1^{(M)}$ ($c=c^\star$).
\item \emph{Separated residual cross-fold covariance:} Subtracting $\theta_k = s L^{-1}\sum_{r\in S_{-k}}\eta_r$ yields
\begin{align*}
D(P_0^{(M)}) &= D(P_1^{(M)}) = s^2(1+2\sigma^2) = D_\star, \\
C(P_0^{(M)}) &= 0, \qquad C(P_1^{(M)}) = s^2 c^\star = \frac{D_\star c^\star}{1+2\sigma^2}.
\end{align*}
At $c=0$ ($P_0^{(M)}$), $a_+=0$ identically, so $d_i=s(y_i+\sigma\zeta_i)+sL^{-1}\sum_{r\in S_{-k}}\eta_r$ belongs to $\mathcal{P}_{\mathrm{shift}}$.
\item \emph{Uniform all-events density ratio via Laplace smoothing:} Let $f_\sigma(t) := \prod_{i=1}^N (2s\sigma)^{-1}\exp(-|t_i|/(s\sigma))$ be the product density of $s\sigma\zeta$, and let $X := sW$ be the unsmoothed table vector. By the triangle inequality, every $t,x\in\R^N$ satisfies
\[
\exp\!\left(-\frac{\|x\|_1}{s\sigma}\right) \le \frac{f_\sigma(t-x)}{f_\sigma(t)} \le \exp\!\left(\frac{\|x\|_1}{s\sigma}\right).
\]
Conditional on any key-collision partition $\pi$ of $\{1,\dots,N\}$ and any sign assignment $\mathbf{s}$ on subsets of blocks of $\pi$, the unsmoothed vector $X=sW$ is a centered Gaussian vector whose covariance depends only on $(\pi,\mathbf{s},c)$ and not on $M$. Because fixed $N$ admits only finitely many pairs $(\pi,\mathbf{s})$, there exist finite positive constants $0 < m \le M_0 < \infty$ independent of $M$ such that $\E[\exp(-\|X\|_1/(s\sigma))\mid \pi,\mathbf{s}] \ge m$ and $\E[\exp(\|X\|_1/(s\sigma))\mid \pi,\mathbf{s}] \le M_0$ for all $(\pi,\mathbf{s})$ and $c\in\{0,c^\star\}$. Denoting the common conditional density on $\mathcal{E}_{\mathrm{nc}}$ by $p_{\mathrm{nc}}(t)$ and the collision conditional densities by $p_{0,\mathrm{col}}(t), p_{1,\mathrm{col}}(t)$, we have $p_{\mathrm{nc}}(t) \ge m\,f_\sigma(t)$ and $p_{1,\mathrm{col}}(t) \le M_0\,f_\sigma(t)$, whence for every $t\in\R^N$,
\[
\frac{p_{P_1^{(M)}}(t)}{p_{P_0^{(M)}}(t)}
= \frac{(1-\kappa_M)p_{\mathrm{nc}}(t) + \kappa_M p_{1,\mathrm{col}}(t)}{(1-\kappa_M)p_{\mathrm{nc}}(t) + \kappa_M p_{0,\mathrm{col}}(t)}
\le 1 + \frac{\kappa_M M_0}{(1-\kappa_M)m}.
\]
Choosing $M$ large enough makes this ratio at most $1+\epsilon$ with $\epsilon := \min(\eta, \eta/(2(1+\mu_{K,b})))$, giving $\mathbb{P}_{P_1^{(M)}}(T\in A) \le (1+\epsilon)\,\mathbb{P}_{P_0^{(M)}}(T\in A)$ for every measurable event $A\subseteq\R^N$ (and symmetrically with $P_0^{(M)}, P_1^{(M)}$ swapped).
\item \emph{Tonelli transfer for nonnegative $\hat V\ge 0$:} Conditioning on independent $U$ and applying Tonelli's theorem to $\hat V\ge 0$ yields
\begin{align*}
\E_{P_0^{(M)}}[\hat V]
&= \E_U\!\left[\int_0^\infty \mathbb{P}_{P_0^{(M)}}\big(\hat V(T,\mathcal{I},U) > v \mid U\big)\,dv\right] \\
&\ge \frac{1}{1+\epsilon}\,\E_{P_1^{(M)}}[\hat V]
\ge \frac{1 + c^\star/(1+2\sigma^2)}{1 + \epsilon}\,D_\star \ge (1 + \mu_{K,b} - \eta)\,D_\star.
\end{align*}
\end{enumerate}
Letting $\eta\downarrow 0$ proves \eqref{eq:thm1-lb}.
\end{proof}

\begin{remark}[Mechanization and role of nonnegativity]
Part~(a) is mechanized under a shared seed (\texttt{widened\_estimate\_never\_short}) and extended to conditional symmetry above, while the complete smoothed bidirectional density-ratio proof of part~(b) is mechanized in Lean~4 (\texttt{nonneg\_estimate\_must\_widen}, Table~\ref{tab:formal-map}). In Step~4 above, nonnegativity $\hat V\ge 0$ allows transferring the expectation bound directly from $P_1^{(M)}$ to $P_0^{(M)}$ through the all-events density-ratio inequality via Tonelli's theorem.
\end{remark}

\subsection{Expected Variance Versus Expected Interval Width}
\label{app:var-vs-width-proof}

\begin{appproposition}[Non-implication between expected variance and expected interval width]
\label{prop:var-vs-width}
Let $\hat V = \hat V((d_i)_{i=1}^N,\mathcal{I},U)\ge 0$ be any nonnegative table-only variance estimator satisfying $\E[\hat V]\ge D+C$ uniformly over $\mathcal{F}_{\mathrm{sym}}$ with $\E[\sqrt{\hat V}]<\infty$. For any $q\in(0,1]$, let $B_q\sim\mathrm{Bernoulli}(q)$ be independent of $(S,\mathcal{I},\Xi_{\mathrm{fit}},U)$ and set $\tilde V_q := q^{-1}\hat V\,B_q$. Then:
\begin{enumerate}[label=(\alph*),leftmargin=1.6em]
\item $\tilde V_q\ge 0$ depends only on the out-of-fold table, $\mathcal{I}$, and external independent randomization $(U,B_q)$, and satisfies $\E[\tilde V_q] = \E[\hat V] \ge D+C$ uniformly over $\mathcal{F}_{\mathrm{sym}}$.
\item Its expected half-width satisfies $\E[\sqrt{\tilde V_q/N}] = \sqrt{q}\,\E[\sqrt{\hat V/N}]$, which vanishes as $q\to 0$.
\item Under a coverage constraint $\mathbb{P}(|\hat\Delta-\theta|\le c\sqrt{\tilde V_q/N})\ge 1-\alpha$, the zero-width branch $\{B_q=0\}$ contributes exactly $(1-q)\mathbb{P}(\hat\Delta\neq\theta)$ to miscoverage, violating level $\alpha$ whenever $(1-q)\mathbb{P}(\hat\Delta\neq\theta)>\alpha$.
\end{enumerate}
\end{appproposition}

\begin{proof}
By independence of $B_q$, $\E[\tilde V_q] = q^{-1}\E[\hat V]\,\E[B_q] = \E[\hat V] \ge D+C$, and since $\sqrt{B_q}=B_q$,
\[
\E\!\left[\sqrt{\frac{\tilde V_q}{N}}\right] = \frac{1}{\sqrt{q}}\E\!\left[\sqrt{\frac{\hat V}{N}}\right]\cdot q = \sqrt{q}\,\E\!\left[\sqrt{\frac{\hat V}{N}}\right] \xrightarrow[q\to 0]{} 0.
\]
For part~(c), on $\{B_q=0\}$ the interval collapses to $\{\hat\Delta\}$, which misses $\theta$ if and only if $\hat\Delta\neq\theta$. Hence
\[
\mathbb{P}\big(|\hat\Delta-\theta|>c\sqrt{\tilde V_q/N}\big) \ge \mathbb{P}(B_q=0,\hat\Delta\neq\theta) = (1-q)\mathbb{P}(\hat\Delta\neq\theta).
\]
\end{proof}
\clearpage
\section{Proofs for the Overlap Estimator}
\label{app:thm2}

\subsection{Formal Restatement and Proof of Theorem~\ref{thm:one-fit}}
\label{app:thm2-proof}

\begin{restatement}{Theorem~\ref{thm:one-fit} (Formal Restatement)}
Let $S=(Z_1,\dots,Z_N)\sim P^N$ with equal fold sizes $N=Kb$, $K\ge 2$, $b\ge 2$, and common training size $L=(K-1)b=N-b$. Assume:
\begin{enumerate}[label=\textnormal{(R\arabic*)},leftmargin=2.2em]
\item $(\mathcal{I},I',(w_k)_{k=1}^K,\omega_1,\dots,\omega_K,\omega')$ is jointly independent of $S$,
\item conditional on $(\mathcal{I},I',(w_k))$, the \emph{paired loss-difference random map} $(z,T)\mapsto \ell(\hat f_{A,T}(\omega),z)-\ell(\hat f_{B,T}(\omega),z)$ induced by $(A,B)$ is invariant in distribution under arbitrary permutations of its $L$ training observations (including the joint within-fit seed coupling of $A$ and $B$), and
\item $A$ and $B$ may differ, and conditional on $(\mathcal{I},I',(w_k))$, this paired loss-difference random map has the \emph{identical marginal law} across all $K+1$ fits (on $S_{-1},\dots,S_{-K},S'$ with seeds $\omega_1,\dots,\omega_K,\omega'$, which may be shared, independent, or arbitrarily correlated across fits).
\end{enumerate}
Suppose $\E[d_i^2]<\infty$, $|I'|=b$, $a_k=|I_k\cap I'|$, $w_k\ge 0$ with positive weights restricted to valid overlap cells $2\le a_k < b$ ($w_k=0$ whenever $a_k\in\{0,1,b\}$),
\[
v_k := \begin{cases}
\dfrac{1}{2(a_k-1)}\sum_{i\in C_k}(e_i-\bar e_k)^2, & 2\le a_k < b,\\[6pt]
0, & a_k\in\{0,1,b\},
\end{cases}
\qquad Q := \sum_{k=1}^K w_k v_k,
\]
and $\sum_{k=1}^K w_k(b-a_k)\ge N-b=L$. Then
\begin{equation}
\label{eq:app-thm2-main}
\E[\hat D + Q] \ge D + C = N\,\E\big[(\hat\Delta-\theta)^2\big].
\end{equation}
\end{restatement}

\begin{proof}
Because $(\mathcal{I},I',(w_k))$ is independent of $S$ by \textnormal{(R1)} and $\sum_k w_k(b-a_k) \ge L$ holds on every realization, it suffices by the tower property to condition throughout on a fixed realization of $(\mathcal{I},I',(w_k))$, prove the conditional inequality, and integrate over the design. Write $r_k := b - a_k$ for the replacement count of cell $k$.

\textbf{Step 1: Conditional expectation of each overlap-cell spread $v_k$.}
Fix an active fold $k$ with $2\le a_k < b$, so $r_k \in \{1,\dots,b-2\}$ and the training overlap between $S_{-k}$ and $S'$ has size $M_k := |S_{-k}\cap S'| = N - (2b - a_k) = L - r_k$. For every $i\in C_k = I_k\cap I'$, write $d_i = \theta_k + J_i$ and $d'_i = \theta' + J'_i$, where $\theta' := \E_{Z\sim P}[\ell(\hat f'_A,Z)-\ell(\hat f'_B,Z)\mid S,\mathcal{I},I',\omega']$ and $J'_i := d'_i - \theta'$. Then
\begin{align*}
e_i &= d'_i - d_i = (\theta' - \theta_k) + (J'_i - J_i), \\
e_i - \bar e_k &= (J'_i - J_i) - \frac{1}{a_k}\sum_{j\in C_k}(J'_j - J_j).
\end{align*}
Because $Z_i$ ($i\in C_k$) lies outside $S_{-k}\cup S' = S\setminus C_k$, conditional on $(S\setminus C_k,\omega_k,\omega')$ the $a_k\ge 2$ variables $\{J'_i - J_i : i\in C_k\}$ are i.i.d.\ with mean zero and variance $\tau_k^2 := \E[(J'_i - J_i)^2\mid S\setminus C_k,\omega_k,\omega']$, while $\theta'-\theta_k$ is constant across $i\in C_k$. Subtracting $\bar e_k$ cancels $\theta'-\theta_k$, so the unbiased sample variance estimates $\tau_k^2$:
\begin{equation}
\label{eq:Evk-ge2}
\E[v_k] = \frac{1}{2}\E\big[(J'_i - J_i)^2\big] \qquad (2\le a_k < b).
\end{equation}

\textbf{Step 2: Cross-seed Hoeffding orthogonality and Cauchy--Schwarz.}
By \textnormal{(R2)--(R3)}, both $J_i = h(Z_i, S_{-k},\omega_k)$ and $J'_i = h(Z_i, S',\omega')$ share the same permutation-invariant marginal distribution, so $\E[J_i^2] = \E[(J'_i)^2] = D$ and $\frac{1}{2}\E[(J'_i - J_i)^2] = D - \E[J_i J'_i]$. For each fit $t\in\{1,\dots,K,'\}$ with training set $T_t$ of size $L$ and seed $\omega_t$, define the seed-conditioned subset projections
\[
g_A(Z_0, Z_A, \omega_t) := \sum_{B\subseteq A}(-1)^{|A|-|B|}\,\E\big[h(Z_0, Z_{T_t},\omega_t)\mid Z_0, Z_B, \omega_t\big] \qquad (A\subseteq T_t).
\]
Integrating over $\omega_t$, \textnormal{(R2)--(R3)} imply that $\E[g_A(Z_0, Z_A,\omega_t)^2]$ depends only on $s=|A|$ and agrees across all $K+1$ fits, defining $D_s^{(\omega)} := \binom{L}{s}\E[g_A(Z_0, Z_A,\omega_t)^2]\ge 0$ with $D = \sum_{s=0}^L D_s^{(\omega)}$ and $D_0^{(\omega)} \ge D_0$ (Remark~\ref{rem:seed-jensen}). Whenever two subsets $A_1\subseteq S_{-k}$ and $A_2\subseteq S'$ are distinct ($A_1\neq A_2$), picking $x\in A_1\triangle A_2$ and conditioning on $(Z_i, Z_{(A_1\cup A_2)\setminus\{x\}}, \omega_k, \omega')$ annihilates the factor containing $x$. Applying Cauchy--Schwarz to each surviving subset $A\subseteq S_{-k}\cap S'$ of size $s$ gives
\begin{align}
\E[J_i J'_i]
&= \sum_{s=0}^L \sum_{\substack{A\subseteq S_{-k}\cap S'\\|A|=s}} \E\big[g_A(Z_i, Z_A,\omega_k)\,g_A(Z_i, Z_A,\omega')\big] \nonumber\\
&\le \sum_{s=0}^L \sum_{\substack{A\subseteq S_{-k}\cap S'\\|A|=s}} \sqrt{\E\big[g_A(Z_i, Z_A,\omega_k)^2\big]\,\E\big[g_A(Z_i, Z_A,\omega')^2\big]}
= \sum_{s=0}^L \rho_s(M_k)\,D_s^{(\omega)}. \label{eq:cross-seed-cs}
\end{align}
Because $\rho_0(M_k)=1$, subtracting \eqref{eq:cross-seed-cs} from $D=\sum_{s=0}^L D_s^{(\omega)}$ cancels the seed-conditioned degree-$0$ contribution $D_0^{(\omega)}$ identically:
\begin{equation}
\label{eq:Evk-anova}
\E[v_k] = D - \E[J_i J'_i] \ge \sum_{s=1}^L \big(1 - \rho_s(L - r_k)\big)\,D_s^{(\omega)}.
\end{equation}
By the identical cross-seed orthogonality and Cauchy--Schwarz step on cross-fold pairs,
\begin{equation*}
C \le \sum_{s=1}^L c_s D_s^{(\omega)}
\end{equation*}
with the same nonnegative spectral weights $D_s^{(\omega)}\ge 0$. When $(\omega_k,\omega')$ are conditionally independent, extra fit variance adds nonnegative slack.

\textbf{Step 3: Pascal telescoping inequality.}
For every $s\in\{1,\dots,L\}$ and every $r\in\{1,\dots,b-1\}$, telescoping $\binom{L}{s}-\binom{L-r}{s}$ via Pascal's identity gives
\begin{equation}
\label{eq:pascal-telescope}
1 - \rho_s(L - r)
= \frac{1}{\binom{L}{s}}\sum_{t=0}^{r-1}\binom{L-t-1}{s-1}
= \frac{s}{L}\sum_{t=0}^{r-1}\frac{\binom{L-t-1}{s-1}}{\binom{L-1}{s-1}}.
\end{equation}
Since $r\le b-1$, every index $t\in\{0,\dots,r-1\}$ satisfies $L-t-1 \ge L-b+1 > L-b$, so $\binom{L-t-1}{s-1}\ge \binom{L-b}{s-1}$ and hence
\begin{equation}
\label{eq:pascal-dom}
1 - \rho_s(L - r) \ge \frac{s}{L}\cdot r\,\frac{\binom{L-b}{s-1}}{\binom{L-1}{s-1}} = \frac{r}{L}\,c_s.
\end{equation}
At degree $s=1$, equality holds in \eqref{eq:pascal-dom} for every $r$, though the covariance Cauchy--Schwarz step in \eqref{eq:cross-seed-cs} may still be strict unless the kernel is symmetric and shares a seed. When $s\ge 2$ and $L-b+1\ge s-1$, \eqref{eq:pascal-dom} is strict.

\textbf{Step 4: Weighted aggregation.}
Multiplying \eqref{eq:Evk-anova} by $w_k\ge 0$, summing over $k=1,\dots,K$, and applying \eqref{eq:pascal-dom} yields
\[
\E[Q] = \sum_{k=1}^K w_k \E[v_k]
\ge \sum_{s=1}^L \left(\frac{1}{L}\sum_{k=1}^K w_k r_k\right) c_s D_s^{(\omega)}
\ge \sum_{s=1}^L c_s D_s^{(\omega)} \ge C,
\]
using $\sum_{k=1}^K w_k(b-a_k) \ge L$. Adding $\E[\hat D]=D$ gives \eqref{eq:app-thm2-main}. Note that equal fold sizes $N=Kb$ are essential so that all $K+1$ training sets share the common size $L=(K-1)b$. When $K\nmid N$, fold sizes differ by~$1$ and training sizes vary across fits, breaking the common-size symmetry premise of \textnormal{(R3)}. In practice, samples with $K\nmid N$ should be trimmed to a multiple of $K$ (at most $K-1$ observations removed), or else additional cross-size stability assumptions are required.
\end{proof}

\begin{remark}[Extension to singleton cells $a_k=1$]
\label{rem:singleton-cell}
On a singleton cell $a_k=1$ ($C_k=\{i\}$), the sample variance \eqref{eq:vk-def} is undefined. Setting $v_k := e_i^2/2$ yields
\[
\E[v_k] = \frac{1}{2}\E\big[(J'_i-J_i)^2\big] + \frac{1}{2}\E\big[(\theta'-\theta_k)^2\big] \ge \frac{1}{2}\E\big[(J'_i-J_i)^2\big],
\]
so Steps~2--4 still give $\E[\hat D+Q]\ge D+C$ at the cost of the non-centered risk-shift surplus $\frac{1}{2}\E[(\theta'-\theta_k)^2]$. Standard valid overlap cells require $2\le a_k<b$.
\end{remark}

\begin{remark}[Zero overestimation under additive shifts vs.\ $C=0$]
\label{rem:c0-vs-q0}
On $\mathcal{P}_{\mathrm{shift}}$, training perturbations shift every observation in $C_k$ by the same constant, so $e_i-\bar e_k=0$ and $Q=0$ a.s. Outside $\mathcal{P}_{\mathrm{shift}}$, $Q$ measures within-cell observation-varying perturbation spread rather than $C$ directly, so $C=0$ does not imply $\E[\hat D+Q]=D$ (parity counterexample below).
\end{remark}

\subsection{Proof of Corollary~\ref{cor:shift-sep}, Randomized-Seed Boundary, and Same-Table Parity Counterexample}
\label{app:shift-cor-proof}

\begin{proof}[Proof of Corollary~\ref{cor:shift-sep}]
Let $(\ell,P)\in\mathcal{P}_{\mathrm{shift}}\subset\mathcal{P}_{\mathrm{sym}}$ with measurable observation function $u:\mathcal{Z}\to\R$ ($0<\Var_P(u)<\infty$) and $L=N-b$. Condition on the design $(\mathcal{I},I',(w_k))$. By \textnormal{(R1)} and \textnormal{(R3)}, every fit $t\in\{1,\dots,K,'\}$ shares the identical conditional single-fit paired loss-difference random-map law $F(T,\cdot)$ under which $(F(T,Z)-u(Z))-(F(T,\tilde Z)-u(\tilde Z))=0$ a.s.\ for independent $(T,Z,\tilde Z)\sim P^{\otimes L}\otimes P\otimes P$.
\begin{itemize}[leftmargin=1.4em,itemsep=2pt]
\item \emph{Step A ($C=0$ and $V=D=\E[\hat D]$):} Almost sure invariance of $F(T,Z)-u(Z)$ to $Z$ gives $F(T,Z)-u(Z)=v(T)$ a.s., with $u\in L^2(P)$. For each original fold $k$, observation $i\in I_k$, and fresh draw $Z\sim P$, taking conditional expectation over $Z$ via Fubini's theorem yields
\begin{align*}
d_i - u(Z_i) &= \theta_k - \E_P[u(Z)] \quad \text{a.s.}, \\
J_i &= d_i - \theta_{k(i)} = u(Z_i) - \E_P[u(Z)] \quad \text{a.s.}
\end{align*}
Across the finite union of null sets, $J_1,\dots,J_N$ are i.i.d.\ with $C=0$, $D=\Var_P(u)>0$, $V=D$, and $\E[\hat D]=D$.
\item \emph{Step B ($Q=0$ a.s.):} On every valid overlap cell $C_k$ ($2\le a_k<b$) and pair $i,j\in C_k$, applying the common conditional random-map law to both fit $k$ and fit $'$ yields
\begin{align*}
d_i - u(Z_i) &= d_j - u(Z_j), \qquad d'_i - u(Z_i) = d'_j - u(Z_j) \quad \text{a.s.}, \\
e_i &= d'_i - d_i = d'_j - d_j = e_j \quad \text{a.s.},
\end{align*}
forcing $v_k=0$ and $Q=0$ a.s.
\item \emph{Step C (Table-only lower bound on $\mathcal{P}_{\mathrm{shift}}$):} In Theorem~\ref{thm:zero-fit-lb}(b) (Appendix~\ref{app:thm1-proof}), for every $\eta\in(0,1)$ and $D_\star>0$, the deterministic rule \eqref{eq:thm1-explicit-learner} satisfies $(\ell,P_1^{(M)})\in\mathcal{P}_{\mathrm{sym}}$ and $(\ell,P_0^{(M)})\in\mathcal{P}_{\mathrm{shift}}$ (at $c=0$, $a_+=0$, so $d_i=s(y_i+\sigma\zeta_i)+sL^{-1}\sum_{r\in S_{-k}}\eta_r$). Every $\hat V\ge 0$ obeying $\E[\hat V]\ge V$ on $\mathcal{P}_{\mathrm{sym}}$ satisfies $\E_{P_0^{(M)}}[\hat V]\ge (1+\mu_{K,b}-\eta)D_\star$, giving $\sup_{\mathcal{P}_{\mathrm{shift}}}\E[\hat V]/V\ge 1+\mu_{K,b}$ as $\eta\downarrow 0$.
\item \emph{Step D (Upper bounds and optimality):} Theorem~\ref{thm:zero-fit-lb}(a) attains ratio $1+\mu_{K,b}$ on $\mathcal{P}_{\mathrm{shift}}$, while Theorem~\ref{thm:one-fit} plus Steps~A--B attain $\E[\hat D+Q]/V=1$, and no globally conservative estimator can achieve a ratio below~$1$.
\end{itemize}
\end{proof}

\paragraph{Training randomness in $u$ and shared-seed sufficiency.}
If fit randomness enters the observation term, as in $\ell(S,z,\omega)=\omega z$ with $\omega,z\stackrel{\mathrm{i.i.d.}}{\sim}\mathrm{Unif}(\{\pm 1\})$, exact enumeration at $K=2,b=4$ ($D=1,C=0,V=1$) yields $\E[Q]=0$ (ratio~$1$) under a shared seed, $\E[Q]=K=2$ (ratio~$3$) under independent seeds, and $\E[Q]=2K=4$ (ratio~$5$) under opposite signs. A common seed suffices for the extension $\ell(S,z,\omega)=u(z,\omega)+v(S,\omega)$, and the same cancellation holds whenever the fits share the centered observation function $u(z,\omega_0)$ while using independent random offsets $\xi_t$.

\paragraph{Same-table $0\text{--}1$ parity counterexample on $\mathcal{P}_{C=0}\setminus\mathcal{P}_{\mathrm{shift}}$.}
Let $Z_i=(X_i,Y_i)\in\{\pm 1\}^2$ be i.i.d.\ uniform, and define deterministic training-row-symmetric algorithms where $A$ predicts the training parity $s(T):=\prod_{j\in T}X_j$ and $B$ predicts $-s(T)$. Under $0\text{--}1$ loss, $d_i=-s(T)Y_i$ and $\theta_k=0$ identically. Conditional on $(X_1,\dots,X_N)$ and the split, $(d_1,\dots,d_N)$ are i.i.d.\ uniform $\pm 1$, matching fixed predictors $+1$ versus $-1$ ($d_i=-Y_i$) with $D=1, C=0, V=1$, and $\E[\hat D]=1$. On valid overlap cells ($2\le a_k<b$), however, $S'\triangle S_{-k}=I_k\triangle I'\neq\emptyset$ contains at least one independent sign, so $s(S')$ and $s(S_{-k})$ disagree with probability $1/2$. If they agree, $e_i=0$ and $v_k=0$. Conversely, if they disagree, $e_i=\pm 2Y_i$ has conditional cell variance $4$, giving
\begin{align*}
\E\big[v_k \mid s(S')\neq s(S_{-k})\big] &= \frac{4}{2} = 2, \\
\E[v_k] = \frac{1}{2}\cdot 0 + \frac{1}{2}\cdot 2 &= 1, \qquad \E[Q] = \sum_{k=1}^K w_k.
\end{align*}
On ten uniform unit-weight overlap cells ($K=10,b=200,a_k=20,w_k=1$), the expected variance ratio is
\[
\frac{\E[\hat D+Q]}{V} = K + 1 = 11,
\]
verified by $K=2,b=4$ exact $65{,}536$-state enumeration giving ratio~$3$ and $K=10,b=200$ simulation ($100{,}000$ trials) giving $\overline{\hat D}=1.0000$ and $\overline Q=9.989\pm 0.010$. Moreover, $\mathbb{P}(Q=0)=(1/2+2^{-a_k})^K>0$ ($9.766\times 10^{-4}$ at $K=10,a_k=20$), so observing $Q=0$ on one trial never certifies $\mathcal{P}_{\mathrm{shift}}$. Note that $11$ is the expected ratio of $\hat D+Q$, not the minimax optimum over all one-fit rules on $C=0$ (ignoring $Q$ via $(1+\mu_{K,b})\hat D$ caps the ratio at $4.51649$).

\begin{figure}[!ht]
\centering
\includegraphics[width=0.58\textwidth]{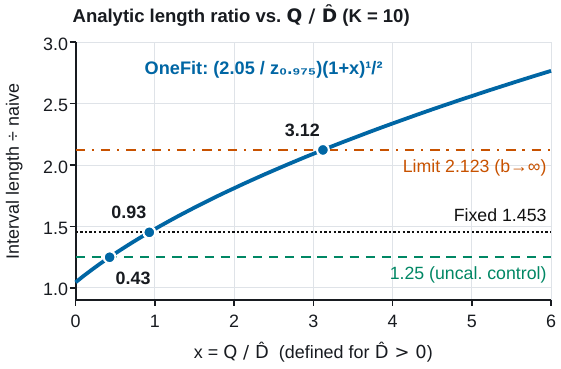}
\caption{\textbf{Analytic half-width ratio versus overlap spread ratio $Q/\hat D$.} For \OneFit{} ($\hat D>0$, uniform unit-weight cells, $K=10$, no data), the curve $(2.05/z_{0.975})\sqrt{1+x}$ crosses reference multiples $m$ at $(z_{0.975}m/2.05)^2-1$: $0.428$ ($1.25$ uncalibrated control), $0.930$ (fixed $1.453$, exact $0.929833$), and $3.120$ (large-$b$ limit $2.1231$, while Table~\ref{tab:main-results} uses the finite-$b$ factor $2.1252$ at $b=200$, crossing at $3.128$).}
\label{fig:schematic}
\end{figure}

\subsection{Uniform-Cell Specialization and the $N=100, K=10$ Construction}
\label{app:n100-example}

\begin{appcorollary}[Uniform geometry specialization]
\label{cor:uniform-cell}
Suppose $K^2\mid N$ and $N\ge 2K^2$, so that $a_k = b/K = N/K^2 \ge 2$ is an integer for every $k=1,\dots,K$. Setting unit weights $w_k=1$ gives $\sum_{k=1}^K w_k(b-a_k) = K(b - b/K) = (K-1)b = N-b$, so Theorem~\ref{thm:one-fit} applies with $Q = \sum_{k=1}^K v_k = K\hat G$, where $\hat G = K^{-1}\sum_{k=1}^K v_k$.
\end{appcorollary}

\begin{proof}
Since $K\ge 2$, $2\le a_k = b/K \le b/2 < b$, so every cell is valid ($2\le a_k<b$) and $\sum_{k=1}^K (b - b/K) = Kb - b = N - b$.
\end{proof}

\begin{example}[Non-uniform valid placement at $N=100, K=10$]
\label{ex:n100}
When $N=100$ and $K=10$, $b=10$ and $N-b=90$. Uniform placement would give $a_k = 1$, outside the standard valid-cell domain $a_k\ge 2$ (which requires $N\ge 2K^2 = 200$). Instead, build $I'$ of size $b=10$ by selecting five folds ($I_1,\dots,I_5$) with $a_k=2$ observations each and $a_k=0$ on $I_6,\dots,I_{10}$, setting $w_k=9/4$ on $k\le 5$ and $w_k=0$ on $k\ge 6$. Then
\begin{align*}
\sum_{k=1}^{10} w_k(b-a_k) &= 5 \cdot \frac{9}{4} \cdot 8 = 90 = N - b, \\
\sum_{k=1}^{10} w_k &= \frac{45}{4}, \\
Q &= \frac{9}{4}\sum_{k=1}^5 v_k,
\end{align*}
satisfying Theorem~\ref{thm:one-fit}. Averaging over the five active folds and multiplying by $10$ yields only $8/9$ of the valid spread.
\end{example}

\subsection{Necessity of Conditioning on the Split}
\label{app:seed-dep-ce}

\begin{example}[Failure of Theorem~\ref{thm:one-fit} when $I'$ depends on the training seed]
\label{ex:seed-dep-split}
Let $K=2, b=4, N=8, L=4$, with fixed partition $I_1=\{1,2,3,4\}$ and $I_2=\{5,6,7,8\}$. Draw $Z_1,\dots,Z_8\stackrel{\mathrm{i.i.d.}}{\sim}\mathrm{Unif}(\{\pm 1\})$ and a shared seed $U\sim\mathrm{Unif}(\{1,2,3,4\})$ independent of $S$. Set $B\equiv 0$ and $d(z, T, U) := z\cdot z_{(U)}$, where $z_{(1)},\dots,z_{(4)}$ orders $T$ by original observation index. Unconditionally over $U$, picking a uniform training observation is permutation-invariant with $\theta_k\equiv 0$. Now couple $I'$ and $(w_1,w_2)$ to $U$ (keeping $(\mathcal{I},I',(w_k),U)\perp S$ while breaking conditional \textnormal{(R2)}): set $j=1$ if $U\in\{1,2\}$ and $j=2$ if $U\in\{3,4\}$, let $S'$ take the $j$-th half of each fold ($S'=\{1,2,5,6\}$ if $j=1$, $\{3,4,7,8\}$ if $j=2$), set $I':=S\setminus S'$, and set $w_j=0, w_{3-j}=2$.
\begin{itemize}[leftmargin=1.4em]
\item \emph{Valid geometry:} Every realization has $a_1=a_2=2\in[2,b-1]$ and $\sum_k w_k(b-a_k)=2\cdot 2 = 4 = L$.
\item \emph{Exact spread $\E[\hat D+Q]=1$:} On the positively weighted fold $3-j$, $S'$ places the $j$-th half of $I_j$ into the exact index positions selected by $U$, so $d'_i=d_i$, $e_i=0$, $v_{3-j}=0$, and $Q\equiv 0$, while $\E[\hat D]=D=1$.
\item \emph{Exact true variance $V=5/4$:} Across all $4\times 2^8 = 1{,}024$ states, for fixed $U$ the cross-fold product $d_i d_{i'}$ ($i\in I_1, i'\in I_2$) has expectation $+1$ on the two ordered pairs connecting the $U$-th observations of $I_1$ and $I_2$, giving $C=2/8=1/4$ and $\E[\hat D+Q] = 1 < 5/4 = V$.
\end{itemize}
\end{example}

\subsection{Finite-Sample Bounded-Loss Certificate Without Refitting}
\label{app:zero-one-cert}

When paired loss differences lie in $[\mathrm{lo},\mathrm{hi}]=[-1,1]$ (span $B:=\mathrm{hi}-\mathrm{lo}=2$, as for $0\text{--}1$ losses), near ties can drive $\hat D$ to $0$ or a tiny positive value even when $\theta\neq 0$, collapsing studentized intervals. Our prespecified bounded-loss certificate operates solely on the initial table $(d_i)_{i=1}^N$ ahead of any variance branching, relying only on conditional independence of the $b$ held-out observations inside each fold $k$ given $S_{-k}$ without assuming cross-fold independence.

For $R$ repeats, set
\begin{align*}
a_N &:= \big(\ln\ln(e^e + N)\big)^2, &
a_0 &:= \frac{\alpha}{R\max(a_N,1)}, \\
\bar r &:= \frac{\hat\Delta - \mathrm{lo}}{B} \in [0,1], &
v_{\mathrm{rel}} &:= \frac{\hat D}{B^2}.
\end{align*}
The certificate triggers when $\bar r \in \{0,1\}$ or $N v_{\mathrm{rel}} \le a_N$ (executing $0$ extra fits) and intersects three finite-sample bounds whose error budgets sum to $a_0/4 + 2(a_0/8) + 2(a_0/4) = a_0$:
\begin{enumerate}[leftmargin=1.5em,itemsep=2pt]
\item \emph{Within-fold Maurer--Pontil empirical Bernstein union bound (budget $a_0/4$):} With $\ell := \ln(16K/a_0)$, conditional independence inside each fold plus a union bound across $k=1,\dots,K$ yields loss-scale half-width
\[
h_{\mathrm{EB}} := \sqrt{\frac{2\hat D\,\ell}{b}} + \frac{7B\ell}{3(b-1)}
\]
for $v_{\mathrm{rel}}\le 1$ (and $B$ for $v_{\mathrm{rel}}>1$).
\item \emph{Forward and mirrored $8$-grid exponential-tilting bounds (budget $a_0/8$ per direction):} Let $r_i := (d_i-\mathrm{lo})/B \in [0,1]$ and $\mu_k := \E[r_i\mid S_{-k},\mathcal{I},\omega_k]$, so $\bar r = K^{-1}\sum_{k=1}^K \bar r_k$ and the rescaled target is $\bar\mu = K^{-1}\sum_{k=1}^K \mu_k$. Within each fold $k$, conditional independence of the $b$ bounded draws $r_i\in[0,1]$ gives the exponential-tilting moment generating function bound $\E[\exp(s\sum_{i\in I_k} r_i)\mid S_{-k},\mathcal{I},\omega_k] \le \exp(b(e^s-1)\mu_k)$ for every $s>0$ (and analogously for $-s$). Applying Jensen's inequality to the convex exponential $\exp(K^{-1}\sum_{k=1}^K \cdot)$ across the $K$ folds yields
\[
\E\!\left[\exp\!\Big(b s\bar r - b(e^s-1)\bar\mu\Big)\right]
\le \frac{1}{K}\sum_{k=1}^K \E\!\left[\exp\!\big(bs\bar r_k - b(e^s-1)\mu_k\big)\right] \le 1,
\]
without assuming cross-fold independence. Evaluating Markov's inequality on the fixed grid $s\in\{2^{-3},2^{-2},\dots,2^4\}$ ($8$ values, $16$ two-sided terms per direction) with $\mathrm{cost}:=\ln(128/a_0)/b$ to both $\mathrm{val}=\bar r$ and mirrored $\mathrm{val}=1-\bar r$ produces the valid intersection
\[
\left[\max_s \frac{s\cdot\mathrm{val} - \mathrm{cost}}{e^s - 1},\: \min_s \frac{s\cdot\mathrm{val} + \mathrm{cost}}{1 - e^{-s}}\right],
\]
which is mapped back to $[\mathrm{lo},\mathrm{hi}]$ before intersecting (its center need not equal $\hat\Delta$).
\item \emph{Exact boundary endpoint bounds ($\bar r=0$ and $1-\bar r=0$, budget $a_0/4$ each):} When all $d_i=-1$ or all $d_i=+1$, the relative upper bound tightens to $\ln(4/a_0)/b$ (loss-scale width $B\ln(4/a_0)/b$).
\end{enumerate}

\paragraph{Numerical illustration, switching bound, and attribution.}
At $R=1, 1-\alpha=0.95, K=10, b=200$ ($N=2{,}000$) and all-zero paired differences ($\hat\Delta=0,\hat D=0$), $a_{2000}\approx 4.117895$, $a_0\approx 0.0121421$, and the certified half-width equals $0.222458$. Letting $T$ be the trigger event, $I_c$ the standalone certificate ($\mathbb{P}(\theta\notin I_c)\le a_0$), and $I_s$ the studentized interval, the combined rule $I_{\mathrm{mix}} := I_c\1_T + I_s\1_{T^c}$ satisfies
\[
\mathbb{P}(\theta\notin I_{\mathrm{mix}})
= \mathbb{P}(T,\theta\notin I_c) + \mathbb{P}(T^c,\theta\notin I_s)
\le a_0 + \mathbb{P}(\theta\notin I_s).
\]
Whenever $a_0\to 0$ and $I_s$ itself obeys an asymptotic coverage guarantee, $I_{\mathrm{mix}}$ inherits that bound without assuming $T$ is independent of the error. Without a coverage premise on $I_s$, only the standalone finite-sample guarantee $\mathbb{P}(\theta\notin I_c)\le a_0$ applies. Because the same certificate executes ahead of both fixed $1.453$ and \OneFit{}, reducing flagged undercoverage settings on the $60$-setting $0\text{--}1$ diagnostic from $18/60$ to $0/60$ (Appendix~\ref{app:transitions-cert}) is strictly an effect of the bounded-loss certificate.
\clearpage
\section{Coverage Proofs, Uniform Nested Least Squares, Counterexamples, and Impossibility Results}
\label{app:thm3-thm5}

\subsection{Formal Restatement and Proof of Theorem~\ref{thm:coverage-limit}}
\label{app:thm3-proof}

We establish the finite-sample three-term bound of Theorem~\ref{thm:coverage-limit}(a) alongside the two asymptotic regimes of Theorem~\ref{thm:coverage-limit}(b): the pointwise additive-shift regime (requiring neither a shared seed nor uniform cells when $u$ is seed-free) and the conditional first-order quadratic-chaos regime (under a shared seed $\omega$ across all $K+1$ fits and uniform valid overlap cells $a_k=b/K\ge 2$ with unit weights $w_k=1$, so $Q=K\hat G$). For the first-order training expansion at fixed training size $L=(K-1)b$, write $J(z,T,\omega) := d(z,T,\omega) - \E_{Z\sim P}[d(Z,T,\omega)\mid T,\omega]$ and define the fixed-$L$, seed-conditioned first-order projection kernel for training position $r\in\{1,\dots,L\}$:
\begin{equation}
\label{eq:del1}
\tilde\phi_{1,r}(z, z_r, \omega) := \sqrt{L}\Big(\E\big[J(z, T, \omega) \mid Z_r = z_r, \omega\big] - \E\big[J(z, T, \omega) \mid \omega\big]\Big).
\end{equation}
Under fixed-seed training-row permutation symmetry, $\tilde\phi_{1,r}=\tilde\phi_1$ does not depend on $r$ and satisfies $\E[\tilde\phi_1(Z, Z_r, \omega)^2] = D_1^{(\omega)}$ identically at fixed $L$. Under distributional permutation symmetry without fixed-seed symmetry, averaging across training positions and seeds yields $L^{-1}\sum_{r=1}^L \E[\tilde\phi_{1,r}(Z,Z_r,\omega)^2] = D_1^{(\omega)}$. Defining the kernel via conditional projection at fixed $L$ rather than via a leave-one-out deletion difference ($L\to L-1$) avoids confounding sample-size dependence with single-observation sensitivity: on $J_n = z((-1)^n + n^{-1/2}\sum_{r=1}^n Z_r)$ with uniform signs, the fixed-$L$ first-order variance is $1$, whereas the scaled deletion difference between $L$ and $L-1$ has squared norm
\[
4L + 2L\Big(1 - \sqrt{1 - 1/L}\Big) = 4L + 1 + O(L^{-1}).
\]

\begin{restatement}{Theorem~\ref{thm:coverage-limit} (Formal Restatement)}
Assume $V>0$, and let $\hOF := c\,\ofse$, $W_N := \sqrt{N}(\hat\Delta-\theta)/\sqrt{V}$, and $R_N := (\hat D+Q)/V$.
\begin{enumerate}[label=(\alph*),leftmargin=1.6em]
\item \emph{Finite-sample three-term bound.} Under Theorem~\ref{thm:one-fit} with $V>0$, for every $\eta\in(0,1)$ and $c>0$,
\begin{equation}
\label{eq:app-three-term}
\mathbb{P}\big(|\hat\Delta-\theta|>\hOF\big) \le \mathbb{P}\big(|W_N|>c\sqrt{1-\eta}\big) + \mathbb{P}\big(R_N < 1-\eta\big).
\end{equation}
If $\sup_{t\in\R}|\mathbb{P}(W_N\le t)-\Phi(t)|\le \delta_N$ and $\mathbb{P}(R_N<1-\eta)\le \epsilon_N$, then
\begin{equation}
\label{eq:app-three-term-be}
\mathbb{P}\big(|\hat\Delta-\theta|>\hOF\big) \le 2\Phi\big(-c\sqrt{1-\eta}\big) + 2\delta_N + \epsilon_N.
\end{equation}
\item \emph{Asymptotic regimes.}
\begin{itemize}[leftmargin=1.4em]
\item \emph{Pointwise additive-shift regime:} Fix \textnormal{(H1)} $K\ge 2$ with $N=Kb\to\infty$, \textnormal{(H2)} valid overlap designs obeying \textnormal{(R1)} and \textnormal{(R3)}, \textnormal{(H3)} a fixed distribution $P$ and a fixed measurable function $u:\mathcal{Z}\to\R$ independent of $N$ with $0<\Var_P(u)<\infty$, \textnormal{(H4)} $(F_N(T,Z)-u(Z))-(F_N(T,\tilde Z)-u(\tilde Z))=0$ a.s.\ for independent $Z,\tilde Z\sim P$ independent of $T$ under the common conditional random-map law $F_N(T,\cdot)$, and \textnormal{(H5)} fixed $c>0$. Then $Q=0$ a.s., $\hat D\xrightarrow{\mathbb{P}}\Var_P(u)$, and $\mathbb{P}(|\hat\Delta-\theta|>\hOF)\to 2\Phi(-c)$ ($4.0364\%$ at $c=2.05$, $5\%$ at $c=z_{0.975}$).
\item \emph{First-order quadratic-chaos conditional regime:} Under shared seed $\omega$, uniform cells $a_k=b/K\ge 2$, and bounded local drift, conditional on joint weak convergence of the rescaled triple $(N(\hat\Delta-\theta), N\hat D, NQ)$ to the finite-dimensional limit law $\mathcal{L}(p,\Sigma,A)$ defined below, directed-rounding interval arithmetic on the single-direction symmetric-kernel subclass ($p=1, A^2=\Sigma$, zero orthogonal remainder $s=0$) certifies miscoverage at most $4.961\%$ at $c=2.05$ across all $K\ge 2$ and $K=\infty$, whereas at $c=1.96$ the maximum over drift is $5.834\%$ at $K=10$, $5.951\%$ at $K=20$, and $6.076\%$ as $K\to\infty$. Adding an independent orthogonal Gaussian remainder $s=\sigma^2\ge 0$ retains a certified $5\%$ bound at $c=2.05$ for $K=\infty$ (all $\tau,s\ge 0$) and for all $K\ge 2$ in the far field $L_{\mathrm{far}}\ge 44$ ($\le 4.956\%$). Under diverging drift $\sigma_N\to\infty$, scaling by $r_N^2 := (\sigma_N^2+\operatorname{tr}\Sigma)/N$ gives $(\sqrt{N}(\hat\Delta-\theta)/r_N, \hat D/r_N^2, Q/r_N^2)\Rightarrow(\mathcal{N}(0,1),1,0)$ and limiting miscoverage $2\Phi(-c)$.
\end{itemize}
\end{enumerate}
\end{restatement}

\begin{proof}
\emph{Part~(a).} Since $V>0$, $|\hat\Delta-\theta| > \hOF$ is equivalent to $|W_N| > c\sqrt{R_N}$. Splitting on $\{R_N\ge 1-\eta\}$ versus $\{R_N<1-\eta\}$ gives \eqref{eq:app-three-term}, and applying the Kolmogorov bound $\mathbb{P}(|W_N|>t)\le 2\Phi(-t)+2\delta_N$ at $t=c\sqrt{1-\eta}$ yields \eqref{eq:app-three-term-be}.

\emph{Part~(b): Pointwise additive-shift regime.}
Condition on the design $(\mathcal{I},I',(w_k))$. By \textnormal{(H2)}--\textnormal{(H4)}, Fubini's theorem transfers $F_{N,k}(S_{-k},Z_i)-u(Z_i)=F_{N,k}(S_{-k},Z)-u(Z)$ a.s.\ into $d_i-\theta_{k(i)}=u(Z_i)-\E_P[u(Z)]$ simultaneously across all $N$ observations a.s., so
\[
\hat\Delta - \theta = \frac{1}{N}\sum_{i=1}^N \big(u(Z_i)-\E_P[u(Z)]\big).
\]
Likewise, across every valid overlap cell $C_k$, subtracting $d_i-u(Z_i)=d_j-u(Z_j)$ from $d'_i-u(Z_i)=d'_j-u(Z_j)$ gives $e_i=e_j$ a.s., hence $v_k=0$ and $Q=0$ a.s. Within each fold, the fold constant cancels from $d_i-\bar d_k$, leaving $\hat D$ equal to the average of $K$ within-fold sample variances of the i.i.d.\ transformed observations $u(Z_1),\dots,u(Z_N)$, which have variance $\Var_P(u)\in(0,\infty)$. Applying the weak law of large numbers (requiring no fourth moment), $\hat D\xrightarrow{\mathbb{P}}\Var_P(u)>0$. Combining the classical central limit theorem with Slutsky's theorem yields $\sqrt{N}(\hat\Delta-\theta)/\sqrt{\hat D+Q}\xrightarrow{d}\mathcal{N}(0,1)$, so $\mathbb{P}(|\hat\Delta-\theta|>\hOF)\to 2\Phi(-c)$.

\emph{Shared-seed extension and pointwise scope.}
Under a shared seed $\omega\sim\rho$ with fixed $u(z,\omega)$ satisfying $0<\Var_P(u(\cdot,\omega))<\infty$ for $\rho$-a.e.\ $\omega$, conditioning on $\omega$ gives limiting miscoverage $2\Phi(-c)$ a.s., and bounded convergence integrates over $\omega$. Fixing $(u,P)$ is essential: the $N$-dependent rare-spike sequence $d_N=\sqrt{N}\1\{U\le 1/N\}+0.01 W$ ($U\sim\mathrm{Unif}[0,1], W\sim\mathrm{Unif}[-1,1]$ independent) lies in $\mathcal{P}_{\mathrm{shift}}$ for every $N$ yet has limiting miscoverage at least $e^{-1}(1-4\times 10^{-4}/3)\approx 0.3678$ at $c=2.05$.

\emph{Part~(b): First-order quadratic-chaos limit law $\mathcal{L}(p,\Sigma,A)$ and self-contained certification.}
Consider the finite-dimensional first-order class $\mathcal{L}(p,\Sigma,A)$ under shared seed $\omega$ and uniform cells $a_k=b/K\ge 2$: for each of the $K+1$ training sets $T\in\{S_{-1},\dots,S_{-K},S'\}$ of size $L=(K-1)b$, the paired loss difference expands as
\[
d_T(z) = G(z)^\top\hat\theta_T + \mathrm{rem}_T(z),
\qquad
\hat\theta_T = \frac{h_N}{\sqrt{N}} + \frac{1}{L}\sum_{i\in T} H(Z_i),
\]
where $G,H:\mathcal{Z}\to\R^p$ satisfy $PG=PH=0$, $P\,HH^\top=I_p$, $P\,GG^\top=\Sigma\neq 0$, $P\,GH^\top=A$, $\sup_N P(\|G\|^{2+\delta}+\|H\|^{2+\delta})<\infty$ for some $\delta>0$, and the remainders satisfy
\begin{align*}
\frac{N\max_k |(P_k^{\mathrm{va}}-P)\mathrm{rem}_{S_{-k}}|}{1+\sigma_N} &\xrightarrow{\mathbb{P}} 0, \\
\frac{N\max_k s_{I_k}^2(\mathrm{rem}_{S_{-k}})}{1+\sigma_N^2} &\xrightarrow{\mathbb{P}} 0, \\
\frac{N\max_k s_{C_k}^2(\mathrm{rem}_{S_{-k}}-\mathrm{rem}_{S'})}{1+\sigma_N^2} &\xrightarrow{\mathbb{P}} 0,
\end{align*}
with effective drift $\sigma_N:=(h_N^\top\Sigma h_N)^{1/2}$.

Write $\mathrm{rem}^\circ_T:=\mathrm{rem}_T-P\,\mathrm{rem}_T$. The fixed-$L$ projection kernel \eqref{eq:del1} equals the bilinear leading term plus the projected remainder,
\begin{align*}
\tilde\phi_1(z,z_r) &= L^{-1/2}G(z)^\top H(z_r)+\rho_L(z,z_r), \\
\rho_L(z,z_r) &:= \sqrt{L}\Big(\E\big[\mathrm{rem}^\circ_T(z)\mid Z_r=z_r\big]-\E\big[\mathrm{rem}^\circ_T(z)\big]\Big),
\end{align*}
and orthogonality of the single-observation projections gives $\|\rho_L\|_{L^2(P\otimes P)}^2\le\E_T P(\mathrm{rem}^\circ_T)^2$. Hence $\tilde\phi_1$ is exactly bilinear when $\mathrm{rem}^\circ_T\equiv 0$, and bilinear to leading order when $N\,\E_T P(\mathrm{rem}^\circ_T)^2\to 0$. Those in-probability remainder conditions do not imply the latter, and the limit law below uses only the bilinear leading term, not $\tilde\phi_1$.

Next, the fold-normalized sums $U_k:=b^{-1/2}\sum_{i\in I_k} H(Z_i)$, $V_k:=b^{-1/2}\sum_{i\in I_k} G(Z_i)$, and $U':=b^{-1/2}\sum_{i\in I'} H(Z_i)$ converge jointly in distribution to correlated centered Gaussian vectors $(\mathcal{U}_1,\dots,\mathcal{U}_K,\mathcal{V}_1,\dots,\mathcal{V}_K,\mathcal{U}')$ with $\Cov(\mathcal{V}_k,\mathcal{U}_k)=A$, $\Cov(\mathcal{V}_k)=\Sigma$, $\Cov(\mathcal{U}_k)=I_p$, and $\Cov(\mathcal{U}_k,\mathcal{U}')=K^{-1}I_p$~\citep{hoeffding1948class,nualart2005central,peccati2005gaussian,chatterjee2009fluctuations}. Letting $h_N\to h$ and defining $\bar{\mathcal{U}}:=K^{-1}\sum_{k=1}^K \mathcal{U}_k$, the centered training errors are
\begin{align*}
\hat\theta_{-k,\infty} &= h + \frac{\sqrt{K}}{K-1}(K\bar{\mathcal{U}}-\mathcal{U}_k), \\
\hat\theta'_\infty &= h + \frac{\sqrt{K}}{K-1}(K\bar{\mathcal{U}}-\mathcal{U}').
\end{align*}
Consequently, the rescaled triple $(N(\hat\Delta-\theta), N\hat D, NQ)$ converges jointly in distribution to $(\Delta_\infty, \hat D_\infty, Q_\infty)$ given explicitly by
\begin{align}
\Delta_\infty &= \frac{1}{\sqrt{K}}\sum_{k=1}^K \mathcal{V}_k^\top \hat\theta_{-k,\infty}, \nonumber\\
\hat D_\infty &= \frac{1}{K}\sum_{k=1}^K \hat\theta_{-k,\infty}^\top \Sigma\, \hat\theta_{-k,\infty}, \nonumber\\
Q_\infty &= \frac{1}{2}\sum_{k=1}^K (\hat\theta'_\infty - \hat\theta_{-k,\infty})^\top \Sigma\, (\hat\theta'_\infty - \hat\theta_{-k,\infty}). \label{eq:chaos-limit}
\end{align}
Set $\Xi:=\sqrt{K/(K-1)}\,(\mathcal{U}'-\bar{\mathcal{U}})$. Since $\Cov(\mathcal{U}'-\bar{\mathcal{U}},\mathcal{U}_k)=0$ and $\Cov(\mathcal{V}_k,\mathcal{U}'-\bar{\mathcal{U}})=0$, $\Xi\sim\mathcal{N}(0,I_p)$ is independent of $(\mathcal{U}_k,\mathcal{V}_k)_{k\le K}$, and
\[
Q_\infty = \frac{K}{2(K-1)^2}\sum_{k=1}^K\big\|\Sigma^{1/2}(\mathcal{U}_k-\bar{\mathcal{U}})\big\|^2 + \frac{K}{2(K-1)}\big\|\Sigma^{1/2}\Xi\big\|^2.
\]
As $\Sigma\neq 0$, $Q_\infty>0$ a.s. Conditional on $(\mathcal{U}_k,\mathcal{V}_k)_k$, $\Delta_\infty^2-c^2(\hat D_\infty+Q_\infty)$ is a nonconstant quadratic polynomial in $\Xi$, so its zero set has measure zero and $\mathbb{P}(|\Delta_\infty|=c\sqrt{\hat D_\infty+Q_\infty})=0$. Thus miscoverage converges to $\mathbb{P}(|\Delta_\infty|>c\sqrt{\hat D_\infty + Q_\infty})$. If instead $\sigma_N\to\infty$, dividing by $r_N^2:=(\sigma_N^2+\operatorname{tr}\Sigma)/N$ gives
\begin{equation*}
\left(\frac{N^{1/2}(\hat\Delta-\theta)}{r_N},\ \frac{\hat D}{r_N^2},\ \frac{Q}{r_N^2}\right) \Rightarrow \big(\mathcal{N}(0,1),\,1,\,0\big)
\end{equation*}
and limiting miscoverage $2\Phi(-c)$.

\emph{Explicit one-direction symmetric reduction and orthogonal Gaussian remainder.}
Specialize to the single-direction, symmetric-kernel subclass ($p=1, A^2=\Sigma$, possibly augmented by an independent orthogonal Gaussian remainder of variance $s=\sigma^2\ge 0$, arising either from misaligned drift perpendicular to the rank-$1$ kernel or from the Lyapunov limit of many small directions). Define the fold-count coefficients (with $b_\infty=0, a_\infty=h_\infty=1/2, \bar X\equiv 1$ at $K=\infty$)
\begin{align*}
\nu &:= K-1, &
b_K &:= \frac{1}{\nu}, &
a_K &:= \frac{K+2}{2\nu}, &
h_K &:= \frac{K}{2\nu}.
\end{align*}
Rotating the fold Gaussians into the mean direction $U:=\sqrt{K}\bar{\mathcal{U}}\sim\mathcal{N}(0,1)$, the orthogonal contrast sum $\nu\bar X:=\sum_{k=1}^K (\mathcal{U}_k-\bar{\mathcal{U}})^2\sim\chi^2_\nu$, the independent extra-fold projection $\xi\sim\mathcal{N}(0,1)$, and the orthogonal remainder $N_0\sim\mathcal{N}(0,1)$ (all mutually independent), with drift ratio $\tau\ge 0$ (by $(\tau,U)\mapsto(-\tau,-U)$ symmetry) and $T:=\tau+U$, direct algebra on \eqref{eq:chaos-limit} yields
\begin{equation}
\label{eq:ct2-canonical}
\mathbb{F}_K = T U - \bar X + \sigma N_0,
\qquad
\mathbb{V}_K = T^2 + \sigma^2 + a_K\bar X + h_K\xi^2,
\qquad
g_K(\tau,s,z) := \mathbb{P}\big(|\mathbb{F}_K| > z\sqrt{\mathbb{V}_K}\big).
\end{equation}
Conditioning on $(U,N_0,\bar X)=(x,n,X)$ and introducing
\begin{align*}
y &:= x+\tau, &
s' &:= X-\sigma n, &
c_K &:= h_K^{-1} = \frac{2\nu}{K}, &
d_K &:= \frac{a_K}{h_K} = \frac{K+2}{K}, \\
A(x,y,s') &:= \frac{(xy-s')^2}{z^2} - y^2, &
R_K &:= c_K\big(A(x,y,s')-\sigma^2\big) - d_K X, & &
\end{align*}
the miscoverage event is equivalent to $\xi^2 < R_K$. Integrating out the independent standard normal $\xi$ yields the exact integral representation
\begin{equation}
\label{eq:erf-rep}
g_K(\tau,s,z) = \E_{U,N_0,\bar X}\!\left[\operatorname{erf}\!\sqrt{\frac{(R_K)_+}{2}}\right],
\qquad
\text{at } K=\infty:\ R_\infty = 2\big(A(x,y,1-\sigma n) - \sigma^2\big) - 1.
\end{equation}
Two analytical bounds reduce certification over unbounded $(\tau,\sigma)\in[0,\infty)^2$ to a finite collection of parameter boxes:
\begin{enumerate}[leftmargin=1.5em,itemsep=2pt]
\item \emph{Rectangular-vertex concave quadratic bound:} On any box $(x,y,s')\in[a,b]\times[y_l,y_h]\times[s'_{\mathrm{lo}},s'_{\mathrm{hi}}]$, for fixed $y$ the map $(x,s')\mapsto (xy-s')^2$ is jointly convex, so its maximum occurs at one of the four corners $(x,s')\in\{a,b\}\times\{s'_{\mathrm{lo}},s'_{\mathrm{hi}}\}$. For each fixed corner $(x,s')$, $A(x,y,s')=(x^2/z^2-1)y^2-(2xs'/z^2)y+(s')^2/z^2$ is quadratic in $y$: if $|x|\ge z$ it is convex so its maximum lies in $\{y_l,y_h\}$, whereas if $|x|<z$ it is strictly concave with global maximum $(s')^2/(z^2-x^2)$ at $y^*=-xs'/(z^2-x^2)$ (attained if $y^*\in[y_l,y_h]$, otherwise at an endpoint). Since $r\mapsto\operatorname{erf}\sqrt{r_+/2}$ is nondecreasing, summing this box upper bound over a finite $(x,n,X)$ grid plus tail probabilities yields a rigorous upper bound on $\sup_{\text{box}} g_K(\tau,s,z)$.
\item \emph{Analytical far-field bound for all $K\ge 2$ and $K=\infty$:} Define $L_{\mathrm{far}}:=\sqrt{((\tau-4)_+)^2+\sigma^2}>0$ and $\kappa_L(w):=(z-(1+w^2)/L)/(1+w/L)$. On $E:=\{U\ge -4\}$, $\ell(t):=\sqrt{t^2+s}\ge L_{\mathrm{far}}$ for every $t$ between $\tau$ and $T$. Rotating $(U,N_0)$ into independent standard normals $(Z_1,Z_2)$ aligned with $(\tau,\sigma)$ and bounding the angle change $|\alpha(T)-\alpha(\tau)|\le |U|/L_{\mathrm{far}}$ implies that miscoverage on $E$ forces $|Z_1| > \kappa_{L_{\mathrm{far}}}(|Z_2|) - (\bar X-1)/(L_{\mathrm{far}}+|Z_2|)$. Expanding $2\bar\Phi(\cdot)$ to second order in $\bar X-1$ using $\E[\bar X-1]=0$, $\E[(\bar X-1)^2]=2b_K$, and $\sup|\phi'|<1/4$ yields, for every $K\ge 2$ and $K=\infty$,
\[
g_K(\tau,s,z) \le \bar\Phi(4) + \E\min\!\big\{1,\,2\bar\Phi(\kappa_{L_{\mathrm{far}}}(|Z|))\big\} + \frac{b_K}{2L_{\mathrm{far}}^2} + \mathbb{P}\big(Z^2 > z L_{\mathrm{far}} - 1\big).
\]
At $z=2.05$ and $L_{\mathrm{far}}\ge 44$, rigorous upper Riemann integration gives $g_\infty(\tau,s,2.05)\le 0.049302$ and $g_K(\tau,s,2.05)\le 0.049561$ uniformly over all $K\ge 2$.
\end{enumerate}

\emph{Exact scope of the two computer-assisted certificates.}
\begin{itemize}[leftmargin=1.4em,itemsep=2pt]
\item \emph{Rank-one symmetric, aligned-drift subclass ($s=0$, all $K\ge 2$ and $K=\infty$):} Setting $\sigma=0$ in \eqref{eq:erf-rep}, independent directed-rounding interval arithmetic (outward-rounded C and \texttt{mpmath.iv} tables covering $\tau\in[0,16]$ via $512$ blocks for each $K=2,\dots,100$, $448$ blocks with convex $\bar X$ envelope for $K\ge 101$, and $4{,}096$ blocks for $K=\infty$, paired with the analytical $\tau\ge 16$ bound $\le 4.7066\%$) certifies $\sup_\tau g_K(\tau,0,2.05)\le 4.961\%$ across all $K\ge 2$ and $K=\infty$ (certified ceilings: $4.9275\%$ for $K=2,\dots,100$, $4.9607\%$ for $K\ge 101$, $4.9181\%$ for $K=\infty$, with quadrature peaks $4.7165\%$ at $K=10$ and $4.9146\%$ at $K=\infty$). At $c=1.96$, the fixed-$K$ maximum over $\tau$ is $5.834\%$ at $K=10$, increasing to $5.951\%$ at $K=20$ and $6.076\%$ ($\approx 6.08\%$) as $K\to\infty$.
\item \emph{Two-parameter orthogonal-remainder family ($s\ge 0$):} Combining the rectangular-vertex bound over $[0,48]\times[0,44]$ ($8{,}507$ adaptive boxes with outward margins, maximum box bound $0.049998$) and the $L_{\mathrm{far}}\ge 44$ tail bound certifies $\sup_{\tau,s\ge 0} g_\infty(\tau,s,2.05)\le 5\%$ (and even at $z=2.045$). For finite $K$ with $s>0$, certification holds for all $K\ge 2$ in $\{L_{\mathrm{far}}\ge 44\}$ and $\{s\ge 4\}$ and on tested finite fold counts, while small-$s$ regions for arbitrary untested $K$ are not folded into the $4.961\%$ all-$K$ bound above.
\end{itemize}
\end{proof}

\clearpage
\subsection{Proof and Reproducible Certificate for Theorem~\ref{thm:nested-ols}}
\label{app:nested-ols-proof}

We first prove the exact uniform limit equality and adaptive expected length bound for any critical constant $c>0$ on the five-fold Gaussian nested least-squares design of \citet[Section~S6.2]{xu2026comparing} extended to unknown $\|\beta\|_2\le 1$, and then present the minimum reproducible certificate establishing $\sup_{\tau\ge 0}\pi_{2.05}(\tau)\le 0.04358 < 0.05$ and the fixed-multiple separation $c>2.77$.

\begin{appproposition}[Uniform limit and adaptive expected length for nested least squares]
\label{prop:nested-ols}
Let $K=5$, $N=25a$ with $a\ge 2$, $L=4N/5$, and uniform prespecified overlap cells with unit weights $w_k=1$. Let $x=(w,v)\sim\mathcal{N}(0,I_5)$ with $w\in\R^3$, $v\in\R^2$, and $y=w^\top\gamma_0+v^\top\beta+\varepsilon$ with $\varepsilon\sim\mathcal{N}(0,1)$ independent of $x$, fixed $\gamma_0\in\R^3$, and unknown $\beta\in\R^2$ with $\|\beta\|_2\le 1$. Under squared loss without intercept, $A$ is ordinary least squares on $(w,v)$ and $B$ is ordinary least squares on $w$, with paired loss difference $\ell_A-\ell_B$. Put $t:=\|\beta\|_2^2$, $\tau_N:=\sqrt{N}\,\|\beta\|_2\sqrt{1+t/2}$, and scale normalizer $r_N^2:=t(4+2t)+8/N=4(\tau_N^2+2)/N$. For independent $X,Y\sim\mathcal{N}(0,1)$, $A_8\sim\chi^2_8$, and $H_2\sim\chi^2_2$, define
\[
T_\tau:=X(X+\tau)+Y^2-\frac{1}{4}A_8,
\qquad
S_\tau:=(X+\tau)^2+Y^2+\frac{7}{32}A_8+\frac{5}{8}H_2,
\qquad
\pi_c(\tau):=\mathbb{P}\big(|T_\tau|>c\sqrt{S_\tau}\big).
\]
Then $\E[T_\tau]=0$, $\E[T_\tau^2]=\E[S_\tau]=\tau^2+5$, and for every $c>0$:
\begin{enumerate}[label=(\alph*),leftmargin=1.6em]
\item $\displaystyle\lim_{\substack{N\to\infty\\25\mid N}}\:\sup_{\|\beta\|_2\le 1}\:\mathbb{P}_\beta\big(|\hat\Delta-\theta|>\hOF\big)=\sup_{\tau\ge 0}\pi_c(\tau)$.
\item For all $N\ge 50$ ($25\mid N$) and all $\|\beta\|_2\le 1$, the full two-sided interval $I_N=\hat\Delta\pm\hOF$ satisfies
\[
\E_\beta|I_N|\le 2c\left(\frac{13\|\beta\|_2}{\sqrt{N}}+\frac{17}{N}\right).
\]
\end{enumerate}
\end{appproposition}

\begin{proof}
\emph{Step 1 (squared-loss expansion).} Let $f_T:=\ell_A-\ell_B$ be the full-minus-reduced paired loss difference on training set $T$ of size $L$. Write $\delta_v:=\hat\beta_{A,T}-\beta$, $\delta_w:=\hat\gamma_{A,T}-\gamma_0$, $\delta:=(\delta_w,\delta_v)$, $\delta^B:=\hat\gamma_{B,T}-\gamma_0$, and $\overline{\varepsilon v}_T:=L^{-1}\sum_{i\in T}\varepsilon_i v_i$. Expanding the squared losses yields
\[
f_T - P f_T = -2\varepsilon v^\top\beta - \big((v^\top\beta)^2 - t\big) - 2\varepsilon v^\top\overline{\varepsilon v}_T - \sum_{j=1}^5 R_j,
\]
where the five remainder terms are
\begin{align*}
R_1 &:= 2\varepsilon v^\top(\delta_v - \overline{\varepsilon v}_T), &
R_2 &:= 2\varepsilon w^\top(\delta_w - \delta^B), &
R_3 &:= -2(v^\top\beta)\,w^\top\delta^B, \\
R_4 &:= (w^\top\delta^B)^2 - \|\delta^B\|_2^2, &
R_5 &:= -\big((x^\top\delta)^2 - \|\delta\|_2^2\big).
\end{align*}

\emph{Step 2 (exact moments and $W$-shift accounting).} Let $\hat\Gamma:=(W_T^\top W_T)^{-1}W_T^\top V_T$ and $g:=(W_T^\top W_T)^{-1}W_T^\top\varepsilon_T$. The normal equations give
\[
\delta_w = g - \hat\Gamma\delta_v,
\qquad
\delta^B = g + \hat\Gamma\beta,
\qquad
\hat\gamma_{A,T} - \hat\gamma_{B,T} = -\hat\Gamma\hat\beta_{A,T} = -\hat\Gamma\beta - \hat\Gamma\delta_v.
\]
Hence the nuisance parameter $\gamma_0$ cancels algebraically from $\hat\gamma_{A,T}-\hat\gamma_{B,T}$, whereas the omitted-variable $W$-shift $-\hat\Gamma\beta$ is nonzero whenever $\beta\neq 0$. Because population $\Cov(W,V)=0$, conditional on $W_T$ the pair $(\hat\Gamma,g)$ is independent of $\delta_v$, which depends only on the residuals of $V_T$ and $\varepsilon_T$ after projection off $W_T$. Moreover, $u^\top\mathcal{S}^{-1}u \overset{d}{=} \|u\|_2^2/\chi^2_{L-p+1}$ for $u\sim\mathcal{N}(0,I_p)$ independent of $\mathcal{S}\sim\mathrm{Wishart}_p(I_p,L)$. Direct Gaussian and inverse-Wishart integration yields the exact conditional second moments $\E_T P R_1^2,\dots,\E_T P R_5^2$:
\begin{align*}
\E_T P R_1^2 &= \frac{48}{L(L-6)}, \\
\E_T P R_2^2 &= \frac{12t}{L-4} + \frac{24}{(L-4)(L-6)}, \\
\E_T P R_3^2 &= \frac{12t(1+t)}{L-4}, \\
\E_T P R_4^2 &= \frac{30(1+t)^2}{(L-4)(L-6)}, \\
\E_T P R_5^2 &= \frac{70}{(L-6)(L-8)}.
\end{align*}
In particular, after taking expectations over $T$, the $t$-dependent leading terms of $\E_T P R_2^2$ and $\E_T P R_3^2$ arising from the nonzero $W$-shift combine as
\begin{equation*}
\frac{12t}{L-4} + \frac{12t(1+t)}{L-4} = \frac{12t(2+t)}{L-4},
\end{equation*}
while $\E_T P R_2^2$ also contributes $24/[(L-4)(L-6)]$, making the entire $W$-shift remainder $O(1/N)$ relative to $r_N^2 \ge 4t + 8/N$. The only nonzero cross terms among $R_1,\dots,R_5$ are
\[
2\E_T P[R_3 R_5] = -\frac{24t}{(L-4)(L-6)} \le 0,
\qquad
2\E_T P[R_4 R_5] = -4\E\big[(\delta^{B\top}\delta_w)^2\big] \le 0,
\]
both nonpositive. For $t\le 1$ and $N\ge 50$ ($L\ge 40$), using $30(1+t)^2 \le 30+90t$ and $(a_0+a_1 t)/(b_0+b_1 t)\le\max(a_0/b_0,a_1/b_1)$ gives
\[
\E_T P\left(\sum_{j=1}^5 R_j\right)^2
\le \frac{172+90t}{(L-8)^2} + \frac{36t}{L-4}
\le \frac{52.5}{N}\,r_N^2.
\]

\emph{Step 3 (rotated orthonormal score without $0/0$).} Choose an orthonormal frame $(u_1,u_2)$ of $\R^2$ by setting $u_1 := \beta/\|\beta\|_2$ with $u_2\perp u_1$ when $\beta\neq 0$, and fixing $(u_1,u_2) := ((1,0)^\top, (0,1)^\top)$ when $\beta=0$. Put $v_1 := v^\top u_1$, $v_2 := v^\top u_2$, $c_\beta := \sqrt{4+2t}$, and
\[
\psi := \left(\frac{\|\beta\|_2(v_1^2-1)+2\varepsilon v_1}{c_\beta},\ \varepsilon v_2\right)^\top,
\qquad
\bar\psi_T := \frac{1}{L}\sum_{i\in T}\psi(Z_i).
\]
Then $P\psi=0$, $P\psi\psi^\top=I_2$, and $P\|\psi\|_2^4 \le 26$ for all $t\le 1$. Since the first two terms of the expansion equal $-\|\beta\|_2 c_\beta \psi_1 = -2N^{-1/2}\tau_N\psi_1$, we can write
\[
f_T - P f_T = -2\psi^\top\big(N^{-1/2}\tau_N e_1 + \bar\psi_T\big) - r_N e_T.
\]
Replacing $-2\varepsilon v^\top\overline{\varepsilon v}_T$ by $-2\psi^\top\bar\psi_T$ incurs $L^2$ error at most $4\kappa/L^{1/2}$, where
\begin{equation*}
\kappa^2 := P(\varepsilon v_1 - \psi_1)^2 = 2 - \frac{4}{c_\beta} \le \frac{t}{2}.
\end{equation*}
Combining with Step~2 yields the uniform $L^2$ remainder bound
\begin{equation}
\label{eq:ols-rem}
\sup_{\|\beta\|_2\le 1}\big(\E_T P e_T^2\big)^{1/2} \le \epsilon_N := \frac{9}{\sqrt{N}} \qquad (N\ge 50).
\end{equation}

\emph{Step 4 (upper and lower limits across local and far-field sequences).}
For the upper bound, pick $\beta_N$ with $\|\beta_N\|_2\le 1$ whose miscoverage is within $1/N$ of $\sup_{\|\beta\|_2\le 1}\mathbb{P}_\beta(|\hat\Delta-\theta|>\hOF)$, and pass to a subsequence along which $\tau_N\to\tau\in[0,\infty]$. The normalized coefficients $(\tau_N e_1, I_2)/\sqrt{\tau_N^2+2}$ converge, with limit $(e_1,0)$ when $\tau=\infty$. Because $P\|\psi\|_2^4\le 26$ uniformly, the Lyapunov central limit theorem yields joint asymptotic normality of the cell sums of $\psi$ and convergence of within-cell sample covariances to $I_2$, even though $\psi$ varies with $\beta_N$. Disjointness of each evaluation cell from its training sets allows conditional Chebyshev's inequality and \eqref{eq:ols-rem} to eliminate $r_N e_T$ from both the error and the two variance terms.
\begin{itemize}[leftmargin=1.4em,itemsep=2pt]
\item \emph{Local sequences ($\tau<\infty$, so $\|\beta_N\|_2\to 0$):} Applying \eqref{eq:chaos-limit} with $G=-2\psi$, $H=\psi$, $\Sigma=4I_2$, $A=-2I_2$, and $h=\tau e_1$ (with $K=5, \nu=4$, coefficients $1/16 + (5/8)(1/4) = 7/32$ and $K/(2\nu)=5/8$) gives
\[
\big(N(\hat\Delta-\theta),\, N(\hat D+Q)\big) \Rightarrow (-2T_\tau,\, 4S_\tau).
\]
At $\tau=0$, the centered numerator limit $-2T_0 = \frac{1}{2}A_8 - 2(X^2+Y^2) \overset{d}{=} \frac{1}{2}\chi^2_8 - 2\chi^2_2$ matches \citet[Section~4.1, Eq.~(14) and Section~S6.2]{xu2026comparing} with identical loss direction $\ell_A-\ell_B$. Since $H_2\sim\chi^2_2$ is independent of $(X,Y,A_8)$, the boundary $\{|-2T_\tau|=c\sqrt{4S_\tau}\}$ has probability zero, so miscoverage converges to $\pi_c(\tau)$.
\item \emph{Diverging sequences ($\tau=\infty$, including any fixed nonzero $\beta$):} Here $Q/r_N^2\xrightarrow{\mathbb{P}} 0$, and normalizing by the scale normalizer $r_N$ gives
\[
\left(\frac{\sqrt{N}(\hat\Delta-\theta)}{r_N},\: \frac{\hat D+Q}{r_N^2}\right) \Rightarrow \big(\mathcal{N}(0,1),\, 1\big),
\]
so miscoverage converges to $2\Phi(-c) = \lim_{\tau\to\infty}\pi_c(\tau)$. Note that the local limit $NQ\Rightarrow \frac{5}{8}A_8 + \frac{5}{2}H_2$ applies only along local sequences $\tau_N\to\tau<\infty$, never at fixed nonzero $\beta$.
\end{itemize}
This establishes $\limsup_{N\to\infty,\,25\mid N}\sup_{\|\beta\|_2\le 1}\mathbb{P}_\beta(|\hat\Delta-\theta|>\hOF) \le \sup_{\tau\ge 0}\pi_c(\tau)$. Conversely, for any fixed $\tau\ge 0$, as soon as $N\ge 2\tau^2/3$ the continuous map $u\mapsto \sqrt{N}\,u\sqrt{1+u^2/2}$ maps $[0,1]$ onto $[0,\sqrt{3N/2}]\ni\tau$, so there exists $\beta_N$ with $\|\beta_N\|_2\le 1$ and $\tau_N=\tau$. Passing to the limit along this sequence gives $\liminf_{N\to\infty,\,25\mid N}\sup_{\|\beta\|_2\le 1}\mathbb{P}_\beta(|\hat\Delta-\theta|>\hOF) \ge \pi_c(\tau)$ for every $\tau\ge 0$, hence $\ge \sup_{\tau\ge 0}\pi_c(\tau)$. Combining the upper and lower bounds proves part~(a).

\emph{Step 5 (moments and uniform expected length).} The variances of $X(X+\tau)$, $Y^2$, and $A_8/4$ combine directly into
\begin{align*}
\E[T_\tau^2] &= (\tau^2 + 2) + 2 + 1 = \tau^2 + 5, \\
\E[S_\tau] &= (\tau^2 + 1) + 1 + \frac{7}{4} + \frac{5}{4} = \tau^2 + 5.
\end{align*}
For expected length, within-cell sample variances are conditionally unbiased. Applying the $L^2$ triangle inequality bounds $(\E[\hat D])^{1/2}$ and $(\E[Q])^{1/2}$ by their leading parts plus $r_N\epsilon_N$ and $10^{1/2}r_N\epsilon_N$, whose leading parts have squared sum $4(\tau_N^2+5)/N$. By Jensen's inequality, for all $N\ge 50$ ($25\mid N$) and all $\|\beta\|_2\le 1$,
\begin{align*}
\E_\beta|I_N|
&\le \frac{2c}{N^{1/2}}\big(\E[\hat D+Q]\big)^{1/2}
\le \frac{2c}{N^{1/2}}\left(2\left(\frac{\tau_N^2+5}{N}\right)^{1/2} + 11^{1/2}r_N\epsilon_N\right) \\
&\le 2c\left(\frac{13\|\beta\|_2}{N^{1/2}} + \frac{17}{N}\right),
\end{align*}
using $4\tau_N^2/N\le 6\|\beta\|_2^2$, $r_N\le 6^{1/2}\|\beta\|_2+(8/N)^{1/2}$, and $11^{1/2}\epsilon_N\le 4.23$ for $N\ge 50$. This proves part~(b).
\end{proof}

\paragraph{Minimum reproducible certificate for Theorem~\ref{thm:nested-ols}(a) and (c).}
The remaining numerical bounds in Theorem~\ref{thm:nested-ols} are established by a six-part deterministic computer-assisted verification, independently confirmed in $64$-bit integer arithmetic:
\begin{enumerate}[leftmargin=1.5em,itemsep=2pt]
\item \emph{Probability object:} Conditioning on the independent variable $H_2\sim\chi^2_2$ (which has CDF $F_2(r) = 1 - \exp(-r_+/2)$) converts the limiting miscoverage probability at $z=41/20=2.05$ into the exact three-dimensional expectation
\[
\pi_{2.05}(\tau) = \E_{X,Y^2,A_8}\!\left[1 - \exp\!\left(-\frac{R_+}{2}\right)\right],
\qquad
R := \frac{8}{5}\left(\frac{T_\tau^2}{2.05^2} - (X+\tau)^2 - Y^2\right) - \frac{7}{5}\cdot\frac{A_8}{4}.
\]
\item \emph{Continuous-interval enclosure and analytic tail bound:} For fixed $(X,\tau)$, $R$ is jointly convex in $(Y^2, A_8/4)$, so its maximum over any rectangle occurs at one of the four corners. With $(X, Y^2, A_8)$ fixed, $R$ is quadratic in $t:=X+\tau$ with exact interior vertex
\begin{equation*}
t^* = \frac{X(Y^2 - A_8/4)}{z^2 - X^2} \qquad (|X|<z).
\end{equation*}
Finally, at fixed $(\tau,Y^2,A_8)$, the curvature bound on $\partial^2 R/\partial X^2$ adds an explicit margin over continuous $\tau$-blocks, and all probability mass outside the finite integration box is counted as miscoverage. For $\tau\ge 64$, setting $r:=Y^2-A_8/4$ ($\E[r]=-1, \E[r^2]=4$) and restricting to $X\ge -4$ ($X+\tau\ge 60$) yields the analytic tail bound
\[
\pi_{2.05}(\tau) \le 2\bar\Phi(2.05) + \bar\Phi(4) + \frac{2\phi(2.05)}{60} + \frac{1}{7200} < 0.04216140 \qquad (\tau\ge 64).
\]
\item \emph{Concrete grids and verified tables:} Integration uses three dyadic grids ($X\in[-5.5,5.5]$ with $3{,}168$ cells, $\sqrt{Y^2}$ with $635$ cells at step $1/128$, and $\sqrt{A_8/4}$ with $435$ cells at step $1/128$) and four binary probability tables (\texttt{x\_g.bin}, \texttt{y1\_128.bin}, \texttt{w2\_5\_128.bin}, \texttt{F\_2.bin}, totaling $17{,}042$ entries). Every entry was independently verified against $240$-bit fixed-point upper bounds with $0$ violations.
\item \emph{Execution environment and directed rounding:} The primary C verifier (\texttt{certv2.c}) runs under \texttt{FE\_UPWARD} directed rounding with a runtime rounding-mode self-check (compiled with GCC~15.2.0, \texttt{-O2 -mavx2 -frounding-math -ffp-contract=off}).
\item \emph{Contiguous block coverage and independent integer verification:} Four contiguous segments ($[0,5.5]$ in $24$ blocks, $[5.5,7]$ in $11$ blocks, $[7,11]$ in $9$ blocks, and $[11,64]$ in $30$ blocks) cover $[0,64]$ in $74$ accepted blocks with maximum upper bound $0.0435706368$ on $[6.75,7]$. An independent $64$-bit integer implementation (coordinate scale $B=2^{18}$, probability scale $P=2^{30}$, no floating-point rounding dependence) certifies
\begin{equation*}
\sup_{0\le\tau\le 64}\pi_{2.05}(\tau) \le \frac{46{,}784{,}656}{2^{30}} = 0.0435716063 < 0.04358.
\end{equation*}
Together with the analytic tail bound, $\sup_{\tau\ge 0}\pi_{2.05}(\tau)\le 0.04358 < 0.05$.
\item \emph{Cross-checks and fixed-multiple lower bound:} An alternative conditioning scheme (\texttt{cert2.py}, $576$ blocks, numerical cross-check) gives upper bound $4.750\%$, and Gauss--Legendre quadrature estimates the true peak at $4.2871\%$ near $\tau\approx 6.181$. For Theorem~\ref{thm:nested-ols}(c), at $\beta=0$ any non-adaptive constant-multiple rule $\hat\Delta \pm c\,s_0$ has limiting miscoverage event
\begin{equation*}
\left(s - \frac{q}{4}\right)^2 > c^2\left(s + \frac{q}{16}\right),
\qquad s = X^2+Y^2\sim\chi^2_2,\quad q = A_8\sim\chi^2_8 \text{ independent}.
\end{equation*}
Outward-bounded $1\mathrm{D}$ integration over $4{,}000$ equal intervals on $q\in[0,60]$ (discarding nonnegative $q>60$ mass, verified in exact integer arithmetic) certifies null miscoverage $\ge 0.05038696 > 0.05$ at $c=2.77$, forcing $c>2.77$ for uniform asymptotic $95\%$ coverage. When $Q/\hat D\xrightarrow{\mathbb{P}} 0$, the limiting length ratio is $2.05/c < 205/277 < 0.7401$ (at least about $26\%$ shorter for \OneFit{}, or at least $35\%$ longer for the constant-multiple rule).
\end{enumerate}

\clearpage
\subsection{Failure of Nominal Coverage Under Expected Variance Control}
\label{app:cov-ce}

\begin{appproposition}[Failure of $95\%$ coverage under expected variance control]
\label{prop:cov-ce}
There exist algorithms obeying Theorem~\ref{thm:one-fit} (hence $\E[\hat D+Q]\ge D+C$) for which $\hat\Delta \pm 2.05\,\ofse$ fails $95\%$ coverage, as well as post-selection comparisons that violate the fixed-pair premise:
\begin{enumerate}[label=(\alph*),leftmargin=1.6em]
\item \emph{Bounded symmetric cusp algorithm (fixed pair, Monte Carlo simulation):} For $Z_i\stackrel{\mathrm{i.i.d.}}{\sim}\mathrm{Unif}(\{\pm 1\})$, $B\equiv 0$, and $d_i := Z_i\exp(-|\sum_{r\in S_{-k}} Z_r|/(2\sqrt{L}))\in[-1,1]$, Monte Carlo simulation at $c=2.05$ yields miscoverage $7.38\%$ at $K=10, N=2{,}000$ (SE $\approx 0.2\%$) and $7.25\%$ at large $N$.
\item \emph{Weak-penalty Lasso corner (fixed pair, exact rational certificate):} For $K\in\{5,10\}$, let $x\sim\mathcal{N}(0,I_3)$ and $\varepsilon\sim\mathcal{N}(0,\sigma^2)$ ($\sigma>0$) be independent, with $y = x^\top\beta^* + \varepsilon$ and $\beta^*=0$. Fit minimum-Euclidean-norm unintercepted Lasso
\[
\hat b_T(\lambda) \in \arg\min_{b\in\R^3}\left\{\frac{1}{2}\sum_{j\in T}(y_j - x_j^\top b)^2 + \lambda\|b\|_1\right\}
\]
on training sets of size $L=N(1-1/K)$ with $\lambda_A=0.02\sigma\sqrt{L}$ versus $\lambda_B=\lambda_A+c_N$ ($c_N>0, c_N/\sqrt{L}\to 0$) or $\lambda_B=0.03\sigma\sqrt{L}$ under uniform cells ($K^2\mid N, N\ge 2K^2$). Then $\E[d_i^2]<\infty$ at every finite $N$, and exact rational arithmetic certifies
\begin{equation}
\label{eq:lasso-cert}
\lim_{N\to\infty}\mathbb{P}\!\left\{N(\hat\Delta-\theta)^2 > z^2(\hat D + K\hat G)\right\} > L_{K,z},
\qquad
\big(L_{K,z}\big)_{\substack{K=5,10\\z=1.96,2.05}} = \frac{1}{10^{10}}
\begin{pmatrix}
597148681 & 536510905 \\
790406824 & 694924081
\end{pmatrix},
\end{equation}
so limiting miscoverage at $c=2.05$ strictly exceeds $5.365\%$ ($K=5$) and $6.949\%$ ($K=10$).
\item \emph{Post-selection multi-candidate comparison (violating the fixed-pair premise, Monte Carlo simulation):} Selecting the empirical winner among $10$ nearly tied candidates on the same CV table at $K=10, N=2{,}000$ ($200{,}000$ synthetic trials) yields simulated miscoverage $14.31\%$ for the realized risk difference of the selected winner.
\end{enumerate}
\end{appproposition}

\begin{proof}
\emph{Part~(a).} Here $|d_i|\le 1$, $\theta_k=0$ a.s., and all premises of Theorem~\ref{thm:one-fit} hold, yet nonlinear training-sum attenuation breaks the first-order class $\mathcal{L}(p,\Sigma,A)$ and yields simulated miscoverage $7.38\%$ at $K=10, N=2{,}000$ and $7.25\%$ at large $N$ ($7.27\%$ at $N=20{,}000$), compared with $1.11\%\text{--}1.15\%$ for the smooth bilinear kernel $Z_i\sum_{r\in S_{-k}}Z_r/\sqrt{L}$.

\emph{Part~(b).} Because $b=0$ is feasible for the Lasso objective with $\lambda_A>0$, optimality gives $\lambda_A\|\hat b_T(\lambda_A)\|_1 \le \frac{1}{2}\sum_{j\in T} y_j^2$ (and similarly for $\lambda_B$). Since $x$ and $\varepsilon$ are independent Gaussians, all finite eighth moments exist, guaranteeing $\E[d_i^2]<\infty$ at every finite $N$. For each training set $T\in\{S_{-1},\dots,S_{-K},S'\}$ of size $L=N(1-1/K)$, write $d_N = \lambda_B-\lambda_A$ and define the unified scale, scaled direction, empirical Gram matrix, training score, and full-sample score
\begin{align*}
a_N &:= \frac{2\sigma d_N}{L}, &
\hat g_T &:= \frac{L(\hat b_{B,T}-\hat b_{A,T})}{d_N}, &
\hat\Sigma_T &:= \frac{1}{L}\sum_{j\in T} x_j x_j^\top, \\
\hat\omega_T &:= \frac{1}{\sigma\sqrt{L}}\sum_{j\in T} x_j\varepsilon_j, &
Z_N &:= \frac{1}{\sigma\sqrt{N}}\sum_{i=1}^N x_i\varepsilon_i.
\end{align*}
Under $\beta^*=0$, the summands $x_i\varepsilon_i/\sigma$ are i.i.d.\ zero-mean product vectors with covariance $I_3$. By the multivariate central limit theorem on the $2K$ disjoint sub-cells $C_k = I_k\cap I'$ (size $N/K^2$) and $I_k\setminus I'$ (size $N(K-1)/K^2$), their standardized score sums converge jointly to independent $A_k, B_k \sim \mathcal{N}(0,I_3)$ ($k=1,\dots,K$). Setting
\begin{align*}
W_k &:= \frac{A_k + \sqrt{K-1}\,B_k}{\sqrt{K}}, &
W' &:= \frac{1}{\sqrt{K}}\sum_{k=1}^K A_k, &
Z &:= \frac{1}{\sqrt{K}}\sum_{k=1}^K W_k \sim \mathcal{N}(0,I_3),
\end{align*}
the finite-sample tuple $(Z_N, (\hat\omega_{S_{-k}})_{k=1}^K, \hat\omega_{S'})$ converges jointly in distribution to $(Z, (\omega_k)_{k=1}^K, \omega')$ with
\begin{align*}
\omega_k &= \frac{\sqrt{K}\,Z - W_k}{\sqrt{K-1}} = \sqrt{\frac{K-1}{K}}\,Z - \frac{R_k}{\sqrt{K-1}}, &
\omega' &= \frac{\sqrt{K}\,Z - W'}{\sqrt{K-1}} = \frac{1}{\sqrt{K}}\sum_{k=1}^K B_k = \sqrt{\frac{K-1}{K}}\,Z - \frac{\zeta}{\sqrt{K}},
\end{align*}
where $R_k = W_k - Z/\sqrt{K}$ and $\zeta = \sqrt{K/(K-1)}(W' - Z/\sqrt{K})\sim\mathcal{N}(0,I_3)$ are jointly Gaussian with $(R_1,\dots,R_K)$, $Z$, and $\zeta$ mutually independent and $\mathrm{Cov}(R_k,R_\ell) = (\1\{k=\ell\}-1/K)I_3$. Because $\hat\Sigma_T\xrightarrow{\mathbb{P}} I_3$, $\hat v_{A,T} = \sqrt{L}\,\hat b_{A,T}/\sigma = O_p(1)$. For the adjacent-penalty pair $\lambda_B = \lambda_A + c_N$ ($c_N>0, c_N/\sqrt{L}\to 0$), the limiting score coordinates have continuous densities avoiding $\pm 0.02$ almost surely, so strict optimality inequalities persist and with probability tending to one $\hat b_{A,T}$ and $\hat b_{B,T}$ share the same active set $J$ and sign vector $s_J$. Subtracting the two active-set optimality equations yields the exact identity $\hat g_{T,J} = -(\hat\Sigma_{T,JJ})^{-1}s_J$ with zero off $J$ (avoiding division of estimation error by small $d_N$), while for the fixed-gap pair $\lambda_B = 0.03\,\sigma\sqrt{L}$, continuity at the positive-definite limit yields the difference of soft-thresholding limits $(S_{0.03}(\omega_T)-S_{0.02}(\omega_T))/0.01$. Hence in both cases $\hat g_T$ converges coordinatewise to $g(\omega_T)$, where
\begin{align*}
\lambda_B = \lambda_A + c_N\ (c_N/\sqrt{L}\to 0): &\qquad g(w) = -\mathrm{sgn}(w)\,\1\{|w|>0.02\}, \\
\lambda_B = 0.03\,\sigma\sqrt{L}: &\qquad g(w) = -\mathrm{sgn}(w)\min\!\left\{1,\,\frac{(|w|-0.02)_+}{0.01}\right\}.
\end{align*}
In the rowwise identity $d_i/a_N = (\varepsilon_i/\sigma)x_i^\top\hat g_T - (x_i^\top\hat g_T)x_i^\top(\hat v_{A,T}/\sqrt{L} + d_N\hat g_T/(2L\sigma))$, subtracting the conditional risk mean and bounding $\max_{i\le N}\|x_i\|_2^2 = o_p(N)$ ensures that the quadratic terms contribute $o_p(1)$ to both the normalized numerator and within-cell sample variances. Writing $g_k = g(\omega_k)$ and $g' = g(\omega')$, $(N^{1/2}(\hat\Delta-\theta)/a_N, \hat D/a_N^2, K\hat G/a_N^2)$ converges jointly in distribution to $(\mathbb{F}, \mathbb{D}, K\mathbb{G})$ with $\mathbb{V} := \mathbb{D}+K\mathbb{G}$ and
\begin{align*}
\mathbb{F} &= \frac{1}{\sqrt{K}}\sum_{k=1}^K g_k^\top W_k, &
\mathbb{D} &= \frac{1}{K}\sum_{k=1}^K \|g_k\|_2^2, &
K\mathbb{G} &= \frac{1}{2}\sum_{k=1}^K \|g_k - g'\|_2^2.
\end{align*}

To verify that $\lim_{N\to\infty}\mathbb{P}\{N(\hat\Delta-\theta)^2 > z^2(\hat D+K\hat G)\}$ exists and equals $\mathbb{P}\{\mathbb{F}^2 > z^2\mathbb{V}, \mathbb{V}>0\}$, set $U_N = \max_{t\in\{1,\dots,K,'\}, 1\le j\le 3}|\hat\omega_{t,j}|$, which converges in distribution to $U = \max_{t,j}|\omega_{t,j}|$ with $\mathbb{P}(U=0.02)=0$. On the all-zero-fit event $\{U_N < 0.02\}$, whose limit $\{U<0.02\}$ has strictly positive probability because an open neighborhood of the origin maps to $\mathbb{V}=0$, finite-sample optimality sets $\hat b_{A,T}=\hat b_{B,T}=0$ for all $K+1$ fits, so the closed interval covers $\theta=0$ identically and miscoverage occurs only on $\{U_N \ge 0.02\}$. Outside the Lebesgue-null kink set where some $|\omega_{t,j}|\in\{0.02,0.03\}$, partitioning the Gaussian space $(W_1,\dots,W_K,\zeta)$ into cells makes every $g_t$ affine on each cell. Extending any cell's polynomial $\mathbb{F}^2 - z^2\mathbb{V}$ to the full space, if it vanished identically then evaluation at the origin would force $\mathbb{V}(0)=0$ (zeroing all constant terms of $g_t$), after which the degree-$4$ homogeneous polynomial $\mathbb{F}^2$ and degree-$2$ homogeneous polynomial $z^2\mathbb{V}$ could agree only if both vanished identically. Hence on $\{U>0.02\}$ (where $\mathbb{V}>0$), $\{\mathbb{F}^2 = z^2\mathbb{V}\}$ lies in a finite union of zero sets of nonzero polynomials and has probability zero, giving the stated limit by joint convergence of $(U_N, N^{1/2}(\hat\Delta-\theta)/a_N, (\hat D+K\hat G)/a_N^2)$.

For the rational lower bound, set $X_j = |Z_j|$ and let $E_j$ be the event that $\mathrm{sgn}(Z_j)\omega_{t,j} > 0.03$ for all $t\in\{1,\dots,K,'\}$. On $\bigcap_{j=1}^3 E_j$, both penalty pairs yield $g_k = g' = -\mathrm{sgn}(Z)$, so $\sum_{k=1}^K W_k = \sqrt{K}\,Z$ gives $\mathbb{F} = -\sum_{j=1}^3 X_j$, $\mathbb{D}=3$, $K\mathbb{G}=0$, and $\mathbb{V}=3$, reducing $\mathbb{F}^2 > z^2\mathbb{V}$ to $\sum_{j=1}^3 X_j > z\sqrt{3}$. Given $X_j=x$ and $\mathrm{sgn}(Z_j)$, each $\mathrm{sgn}(Z_j)\omega_{t,j}$ has marginal law $\mathcal{N}(\sqrt{(K-1)/K}\,x, 1/K)$. With $d=\sqrt{K-1}$, $Q=1-\Phi$, $b_5 = 0.070 \ge 0.03\sqrt{5}$, and $b_{10} = 0.095 \ge 0.03\sqrt{10}$, the conditional union bound over the $K+1$ fits gives, on $[0.525,3.625]$, the unnormalized independent coordinate density lower bound
\[
\mathbb{P}(E_j,\ X_j\in dx) \ge g_K(x)\,dx, \qquad
g_K(x) := 2\phi(x)\big(1 - (K+1)Q(dx - b_K)\big) > 0.
\]
On the $32$-node grid $x_i = 21/40 + i/10$ ($i=0,\dots,31$), let $\ell_K(x)$ be piecewise linear with $\ell_K(x_i) = a_i/1000$ ($a_0=a_{31}=0$, zero outside $[x_0,x_{31}]=[0.525,3.625]$), where $(a_1,\dots,a_{30})$ equals $(186,304,372,402,403,385,356,321,283,246,211,179,150,124,102,82,66,52,41,32,24,18,14,10,7,5,3,2,1,1)$ for $K=5$ and replaces the first eight entries by $(376,474,502,492,453,415,371,326)$ for $K=10$. Using $4\arctan(1/5)-\arctan(1/239)=\pi/4$ to bound $q = 39894/10^5 < \phi(0) < 0.4$ together with the alternating Taylor lower bound $P(x) = \sum_{j=0}^{41}(-x^2/2)^j/j! \le e^{-x^2/2}$ and its termwise integral $\int_0^{\min(4,dx_i-b_K)} P(s)\,ds$, rational arithmetic certifies node slack $g_K(x_i)-a_i/1000 > 0.000598$ across all $32$ nodes $i=0,\dots,31$. Since $g_K''(x) \le 2\phi(x)(x^2-1)_+ \le 4\phi(\sqrt{3}) < 0.36$ on $[0.525,3.625]$ (from $\phi(0)<0.4$ and $e^{3/2} > \sum_{m=0}^5 (3/2)^m/m! = 5711/1280 > 40/9$), $g_K(x)-0.18x^2$ is concave and $g_K$ falls below its chord on each $[x_i,x_{i+1}]$ by at most $0.18(x-x_i)(x_{i+1}-x) \le 9/20000 = 0.00045 < 0.000598$, proving $g_K(x)\ge \ell_K(x)$ on $[0.525,3.625]$. Because $\ell_K(x)=0$ outside $[0.525,3.625]$ while the joint probability density of $(E_j,X_j)$ is nonnegative everywhere, $\mathbb{P}(E_j,\,X_j\in dx)\ge \ell_K(x)\,dx$ holds for all $x\ge 0$.

Writing $\ell_K$ as a sum of hat functions of base $0.2$, height $a_i/1000$, mass $a_i/10^4$, and law $x_i + 0.1(U_1+U_2)$ for i.i.d.\ $\mathrm{Unif}[-1/2,1/2]$ variables, the triple-product integral over $\{x_1+x_2+x_3 > 63/40 + r/10\}$ equals the exact rational convolution
\[
p_K(r) = 10^{-12}\!\left(A(1)^3 - \sum_{m=0}^{93} B_m H(r-m)\right), \qquad
A(v) := \sum_{i=0}^{31} a_i v^i,\quad B_m := [v^m]A(v)^3,
\]
with $H(t) := \frac{1}{720}\sum_{l=0}^6(-1)^l\binom{6}{l}(t+3-l)_+^6$, $A(1)=4382$ ($K=5$), and $A(1)=5062$ ($K=10$). Evaluating $p_K(r^+)$ at $r^+ = 10(z u_+ - 63/40)$ for the certified rational upper bound $u_+ = 1.732050807568877294 > \sqrt{3}$ ($u_+^2 > 3$) and rounding strictly downward to $10^{-10}$ certifies the four integers in \eqref{eq:lasso-cert}. This counterexample delineates a nonsmooth weak-penalty regime requiring calibration beyond $c=2.05$.

\emph{Part~(c).} Selecting $\hat m=\arg\min_{m\in\{1,\dots,10\}}\hat R_m$ on the same CV table violates the fixed-pair assumption of Theorems~\ref{thm:one-fit}--\ref{thm:coverage-limit}: the overlap spread $Q$ measures fold perturbation around a single pair and does not capture selection variability across the $10$ candidates, yielding $14.31\%$ simulated miscoverage across $200{,}000$ trials.
\end{proof}

\clearpage
\subsection{Statement and Proof of Theorem~\ref{thm:impossibility}}
\label{app:thm5-proof}

\begin{apptheorem}[Unbiasedness and contamination limits]
\label{thm:impossibility}
\begin{enumerate}[label=(\alph*),leftmargin=1.6em]
\item \emph{No universal unbiased estimator of $C$ on $N$ or $N+1$ observations.} Fix $K\ge 2$ and $b\ge 2$, and keep the target $C(A,B,P)$ defined on the original $N=Kb$ observations. Over bounded-loss symmetric algorithms $\mathcal{F}_{\mathrm{sym}}^{\mathrm{bdd}}$ (permitting arbitrary refitting on any subset of the observed data), no measurable statistic $T$ on $N$ or $N+1$ i.i.d.\ observations satisfies $\E_{P}[T] = C(A,B,P)$ uniformly. Conversely, given $N+2$ i.i.d.\ observations (two independent fresh observations beyond $S$), an unbiased estimator of $C$ exists.
\item \emph{Rare-perturbation failure without tail control (formalizing \citealt{luo2026limits}).} Fix an algorithm pair $(A,B)$, a baseline distribution $P_0$, confidence level $1-\alpha\in(0,1)$, and any interval procedure $\mathcal{C}(S)=[L(S),U(S)]$ targeting $\theta$. Assume:
\begin{enumerate}[label=(\roman*),leftmargin=1.8em]
\item $\mathcal{C}(S)$ is almost surely bounded under $P_0^N$, i.e., $\mathbb{P}_{P_0^N}(-\infty < L(S)\le U(S) < \infty)=1$, and
\item for every $M>0$ and $\varepsilon\in(0,1)$, there exists a contamination distribution $Q_M$ (possibly depending on $M,\varepsilon$) such that for $P_\varepsilon := (1-\varepsilon)P_0 + \varepsilon Q_M$, on the event $E_0$ that all $N$ observations in $S$ come from $P_0$, the realized target satisfies $|\theta(P_\varepsilon)| > M$.
\end{enumerate}
Then choosing $M>0$ and $\varepsilon\in(0,1)$ via (i) so that $(1-\varepsilon)^N \pi(M) > \alpha$ (where $\pi(M):=\mathbb{P}_{P_0^N}(\mathcal{C}(S)\subset[-M,M])$) and applying (ii) yields $\mathbb{P}_{P_\varepsilon^N}(\theta(P_\varepsilon)\notin \mathcal{C}(S)) > \alpha$.
\end{enumerate}
\end{apptheorem}

\begin{proof}
\emph{Part~(a).} Let $\mathcal{Z}=\{0,1\}$ with $P=\mathrm{Bernoulli}(p)$, $p\in(0,1)$. For any measurable statistic $T:\{0,1\}^m\to\R$ on $m\in\{N,N+1\}$ i.i.d.\ observations, $\E_p[T]$ is a polynomial in $p$ of degree at most $m\le N+1$. Set $B\equiv 0$ and define the bounded symmetric algorithm $A$ on any training set $T$ of size $L=(K-1)b$ by
\begin{equation}
\label{eq:unbiased-obstruction}
\ell(\hat f_{A,T}, z) := z \cdot \1\!\left\{\sum_{r\in T} Z_r = L\right\} \in \{0,1\}.
\end{equation}
With $E_k:=\{\sum_{r\in S_{-k}}Z_r=L\}$, we have
\begin{align*}
J_i &= (Z_i-p)\1_{E_k}, &
E_k\cap E_\ell &= \{Z_1=\dots=Z_N=1\} \quad (k\neq\ell), \\
\E_p[J_i J_j] &= (1-p)^2 p^N & &(i\in I_k,\ j\in I_\ell,\ k\neq\ell).
\end{align*}
Summing over $NL$ ordered cross-fold pairs and dividing by $N$ gives
\begin{equation}
\label{eq:poly-deg-N2}
C(p) = L\,(1-p)^2 p^N = L\big(p^N - 2p^{N+1} + p^{N+2}\big),
\end{equation}
a polynomial of exact degree $N+2$ with leading coefficient $L\ge 2>0$. No polynomial of degree at most $N+1$ agrees with $C(p)$ across $(0,1)$, ruling out every unbiased estimator on at most $N+1$ observations. Conversely, given two extra i.i.d.\ observations $Z_{N+1}, Z_{N+2}$ independent of $S$, evaluating the original fold models on $Z_{N+1}, Z_{N+2}$ gives
\[
\hat c_{i,j} := \big(d(Z_i,S_{-k},\omega_k)-d(Z_{N+1},S_{-k},\omega_k)\big)\big(d(Z_j,S_{-\ell},\omega_\ell)-d(Z_{N+2},S_{-\ell},\omega_\ell)\big)
\]
with $\E[\hat c_{i,j}\mid S,\mathcal{I},\Xi_{\mathrm{fit}}]=J_i J_j$, so $\hat C := N^{-1}\sum_{k(i)\neq k(j)}\hat c_{i,j}$ is unbiased for $C$.

\emph{Part~(b).} By (i), $\pi(M)\to 1$ as $M\to\infty$, so we select $M>0$ and $\varepsilon\in(0,1)$ with $(1-\varepsilon)^N\pi(M)>\alpha$ and obtain $Q_M$ from (ii)~\citep{bahadur1956nonexistence,romano2010hypothesis,bertanha2020impossible}. Coupling $S\sim P_\varepsilon^N$ via i.i.d.\ indicators $B_i\sim\mathrm{Bernoulli}(\varepsilon)$ sets $E_0:=\{B_1=\dots=B_N=0\}$ with probability $(1-\varepsilon)^N$. Conditional on $E_0$, $S\sim P_0^N$, and on $E_0\cap\{\mathcal{C}(S)\subset[-M,M]\}$ premise~(ii) gives $|\theta(P_\varepsilon)|>M$, so $\theta(P_\varepsilon)\notin\mathcal{C}(S)$. Hence $\mathbb{P}_{P_\varepsilon^N}(\theta(P_\varepsilon)\notin\mathcal{C}(S))\ge (1-\varepsilon)^N\pi(M)>\alpha$. Premise~(ii) cannot be omitted because taking $A=B$ ($\theta\equiv 0$) with $\mathcal{C}(S)=[0,0]$ satisfies (i) yet achieves $100\%$ coverage.
\end{proof}
\clearpage
\section{Fixed Multipliers and Weighted Designs}
\label{app:thm4-chords}

\subsection{Validity Band of Fixed Multipliers and Linear Expectation Non-Identifiability}
\label{app:thm4-proof}

The results in this section explain two practical design choices in the main text: why the fixed heuristic multiplier $\mK$ remains adequate at low overlap spread yet fails across an intermediate band of higher-degree interactions, and why we use nonnegative uniform cell weights rather than signed contrasts across unequal cell sizes.

Let the extra fold $I'$ have uniform valid overlap cells $a_k = b/K \ge 2$ ($k=1,\dots,K$), replacement count $r_{\mathrm{unif}} := b - b/K = b(K-1)/K$, unit weights $w_k=1$, and $Q = K\hat G$. Define the population spread ratio
\begin{equation}
\label{eq:r-pop-def}
r := \frac{\E[K\hat G]}{D} \qquad (D > 0),
\end{equation}
which is a ratio of population expectations and distinct from the single-trial ratio $Q/\hat D$ used in empirical width comparisons.

\begin{apptheorem}[Fixed-multiplier validity band and linear expectation non-identifiability]
\label{thm:jump-ur1}
\begin{enumerate}[label=(\alph*),leftmargin=1.6em]
\item \emph{Bounded failure band of fixed $\mK$.} Assume \textnormal{(R1)--(R3)} with a shared seed $\omega$, fixed-seed training-row symmetry (so $r=\sum_{s=1}^L q_s(D_s/D)$), uniform overlap cells $a_k = b/K \ge 2$, and fixed multiple $\mK^2 := 1 + K/(K-1)$ (so $\mK^2 - 1 = K/(K-1)$: $10/9$ for $K=10$, $5/4$ for $K=5$), with $\mu_{K,b} > K/(K-1)$. Let $q_s := K(1 - \rho_s(L - r_{\mathrm{unif}}))$ be the degree-$s$ expected spread coefficient of $K\hat G$. Then:
\begin{itemize}[leftmargin=1.4em]
\item Whenever $r \le r_{\mathrm{lo}}$, $\mK$ is conservative in expectation: $C/D \le \sum_{s=1}^L c_s(D_s/D) \le \mK^2 - 1$. Exact rational lower crossings (from degrees $s=1,2$) are $r_{\mathrm{lo}} = 527/467 \approx 1.128480$ at $K=10, b=200$ and $r_{\mathrm{lo}} = 1121/801 \approx 1.399501$ at $K=5, b=400$.
\item Inside the open band $(r_{\mathrm{lo}}, r_{\mathrm{hi}})$ (upper crossings $r_{\mathrm{hi}} \approx 9.512366$ at $K=10,b=200$ from degrees $28,29$, and $r_{\mathrm{hi}} \approx 3.949914$ at $K=5,b=400$ from degrees $6,7$), there exist symmetric algorithms with spread ratio $r$ for which $C/D > \mK^2 - 1$, breaking $\mK$ in expectation.
\item For $r \ge r_{\mathrm{hi}}$, the concave upper envelope satisfies $\Phi(r)\le \mK^2 - 1$, restoring expectation validity of $\mK$.
\end{itemize}
\item \emph{Linear expectation non-identifiability.} Allowing observation-distribution changes and reciprocal coupling $\beta\in[0,1]$, there exist paired algorithm-distribution instances with identical expectations of $\hat D$ and every $v_k$ ($k=1,\dots,K$) on valid overlap cells yet strictly different cross-fold covariances $C=\beta D$. An explicit $2\mathrm{D}$-rotation construction preserves each individual fold's entire original-loss vector marginal law across all $\beta\in[0,1]$.
\end{enumerate}
\end{apptheorem}

\begin{proof}
\emph{Part~(a).} Under shared seed, fixed-seed row symmetry, and uniform cells $a_k=b/K\ge 2$, Lemma~\ref{lem:anova} and Step~2 of Theorem~\ref{thm:one-fit} express $r$ and the worst-case covariance ratio as linear functionals on the probability simplex $p_s := D_s/D \ge 0$, $\sum_{s=0}^L p_s = 1$:
\begin{equation}
\label{eq:lp-r-c}
r(p) = \sum_{s=1}^L q_s p_s,
\qquad
c(p) := \sum_{s=1}^L c_s p_s,
\end{equation}
with $q_0=c_0=0$, $q_1=c_1=1$, $c_{K-1}=\mu_{K,b}>\mK^2-1$, and for $s>L-r_{\mathrm{unif}}$, $q_s=K$ while $c_s=0$. The worst-case covariance ratio at spread ratio $r\in[0,K]$ is the concave piecewise-linear upper envelope
\begin{equation}
\label{eq:upper-env}
\Phi(r) := \max\left\{\sum_{s=0}^L c_s p_s \::\: p_s \ge 0,\: \sum_{s=0}^L p_s = 1,\: \sum_{s=0}^L q_s p_s = r\right\}.
\end{equation}
Since the endpoint and peak values satisfy
\begin{align*}
\Phi(0) &= 0 < \mK^2 - 1, &
\Phi(q_{K-1}) &\ge \mu_{K,b} > \mK^2 - 1, &
\Phi(K) &= 0 < \mK^2 - 1,
\end{align*}
concavity makes $\{r\in[0,K]:\Phi(r)>\mK^2-1\}$ a bounded open interval $(r_{\mathrm{lo}},r_{\mathrm{hi}})$. Checking all $L+1$ points in exact rational arithmetic verifies the crossing segments $(1,2)$ and $(28,29)$ at $K=10,b=200$ ($r_{\mathrm{lo}}=527/467$, $r_{\mathrm{hi}}\approx 9.512366$) and $(1,2)$ and $(6,7)$ at $K=5,b=400$ ($r_{\mathrm{lo}}=1121/801$, $r_{\mathrm{hi}}\approx 3.949914$). Inside $(r_{\mathrm{lo}},r_{\mathrm{hi}})$, mixing orthogonal Rademacher parity algorithms \eqref{eq:extremal-parity} at the active envelope vertices achieves $C/D=\Phi(r)>\mK^2-1$.

\emph{Part~(b): $2\mathrm{D}$-rotation construction.}
Let $X_1,\dots,X_N\in\R^2$ be i.i.d.\ uniform on the circle of radius $\sqrt{2}$ ($\E[X_i]=0, \E[X_i X_i^\top]=I_2$). For $t\in[0,\pi/4]$, let
\[
R_t := \begin{pmatrix}\cos t & -\sin t \\ \sin t & \cos t\end{pmatrix},
\qquad
\operatorname{tr}(R_t^2) = 2\cos(2t),
\]
and set $B\equiv 0$ and $d_i^{(t)} := X_i^\top R_t \sum_{r\in S_{-k}} X_r$. Then $\theta_k\equiv 0$, and direct evaluation on every valid overlap cell $C_k$ (replacement count $r_k=b-a_k$) and every cross-fold pair $i\in I_k, j\in I_\ell$ ($k\neq\ell$) yields
\begin{align*}
D &= \E\big[(d_i^{(t)})^2\big] = 2L, &
\E\big[v_k^{(t)}\big] &= 2r_k = \frac{r_k}{L}\,D, \\
\E\big[d_i^{(t)} d_j^{(t)}\big] &= \operatorname{tr}(R_t^2) = 2\cos(2t), &
C(t) &= 2L\cos(2t) = \beta D \qquad (\beta = \cos(2t)\in[0,1]).
\end{align*}
Thus $\E[Q]=D$ on unit-weight uniform cells, strictly independent of $t$, while as $t$ varies from $0$ to $\pi/4$, $\E[\hat D]$ and every $\E[v_k]$ stay constant as $C$ drops from $D$ to $0$. Moreover, for any fixed single fold $k$, replacing every validation vector $X_i$ ($i\in I_k$) by $\tilde X_i := R_t^\top X_i$ preserves the joint law of $(X_1,\dots,X_N)$ and maps $(d_i^{(t)})_{i\in I_k}$ identically to $(d_i^{(0)})_{i\in I_k}$, matching every single fold's marginal law across $t\in[0,\pi/4]$.
\end{proof}

\subsection{Chord Bounds and Variance Amplification for Signed Weights}
\label{app:chords-proof}

\begin{appproposition}[Chord lower bound, $3$- and $4$-cell counterexamples, and zero-sum variance amplification]
\label{prop:chords}
Fix $K\ge 2$, $b\ge 3$, $L=(K-1)b$, and valid overlap cell sizes $2\le a_k < b$ on active folds ($r_k := b - a_k \in \{1,\dots,b-2\}$), with real (possibly signed) weights $w_k\in\R$ ($w_k=0$ if $a_k\in\{0,1,b\}$). Define $T(r) := \sum_{k: r_k > r} w_k$ ($0\le r\le b-3$), $U(m) := \sum_{r=0}^{m} T(r)$, and $R_s(w) := \sum_k w_k(1 - \rho_s(L - r_k))$ for $s\in\{1,\dots,L\}$.
\begin{enumerate}[label=(\alph*),leftmargin=1.6em]
\item \emph{Chord lower bound:} Suppose either (i) $\sum_k w_k(1-\phi(L-r_k))\ge L(\phi(L-b+3)-\phi(L-b+2))$ holds for every convex correlation curve $\phi$ on $\{0,\dots,L\}$ with $\phi(L)=1$ and non-increasing backward increments $\delta_r\ge 0$ (equivalently $U(b-3)\ge L$ and $U(m)\ge 0$ for all $0\le m\le b-4$), or (ii) active folds take at most two distinct valid cell sizes and $R_s(w)\ge c_s$ for all $s=1,\dots,L$. Then at degree $s=2$,
\begin{equation}
\label{eq:chord-lb}
R_2(w) \ge \frac{2(L - b + 2)}{L - 1}.
\end{equation}
\item \emph{All-degree counterexamples with three and four cell sizes:} With three or four distinct valid cell sizes, \eqref{eq:chord-lb} is strictly violated while $R_s(w)\ge c_s$ holds for all $s=1,\dots,L$:
\begin{itemize}[leftmargin=1.4em]
\item \emph{Three cell sizes:} $K=3, b=9, L=18$, $a=(2,3,4)$, $w=(34,-55,22)$ ($\sum_k w_k=1$) satisfies $R_s(w)\ge c_s$ for all $s=1,\dots,18$ (equality at $\{1\}$) yet $R_2(w) = 197/153 < 198/153 = 22/17$.
\item \emph{Four cell sizes:} $K=4, b=20, L=60$, $a=(2,4,6,8)$, $w=(435/2,-555,975/2,-150)$ ($\sum_k w_k=0$) satisfies $R_s(w)\ge c_s$ for all $s=1,\dots,60$ (equality at $\{1,2,49,\dots,60\}$) yet $R_2(w) = 80/59 < 84/59$.
\end{itemize}
\item \emph{Variance amplification for zero-sum contrasts:} Imposing zero-sum contrast weights ($\sum_k w_k=0$ and $\sum_k w_k(b-a_k)=L$) requires at least two distinct valid cell sizes. Under uncorrelated cell spreads with $\Var(v_k)\ge \sigma^2 D^2/a_k$ (or $\Sigma\succeq \sigma^2 D^2\operatorname{diag}(1/a_k)$ on $\{\sum_k w_k=0\}$), the original-scale standard deviation of $Q=\sum_k w_k v_k$ obeys
\begin{equation}
\label{eq:zerosum-sd-lb}
\mathrm{sd}(Q) \ge \frac{(K-1)\sigma D}{\sqrt{b\,V_x}} \ge \frac{16}{3\sqrt{3}}\cdot\frac{(K-1)\sigma D}{\sqrt{b}},
\qquad
V_x := \sum_{k=1}^K p_k^3 - \frac{\left(\sum_{k=1}^K p_k^2\right)^2}{\sum_{k=1}^K p_k} \le \frac{27}{256},
\end{equation}
where $p_k:=a_k/b\in(0,1)$ and $16/(3\sqrt{3})\approx 3.079201$. When cell spreads are uncorrelated and satisfy exact equality $\Var(v_k)=\sigma^2 D^2/a_k$ (or when the uniform reference variance is upper-bounded by $\sigma^2 D^2 K^2/b$), dividing by the uniform-design standard deviation $\sigma D K/\sqrt{b}$ multiplies the bound by $(K-1)/K$: at $K=10$, the relative standard-deviation lower bound is $(9/10)\cdot 16/(3\sqrt{3})\approx 2.771281$, and the discrete valid-cell design $a=(155,5,\dots,5)$ with $w=(-12,4/3,\dots,4/3)$ ($b=200$) attains $\sqrt{256/31}\approx 2.873685$.
\end{enumerate}
\end{appproposition}

\begin{proof}
\emph{Part~(a).} Expanding $1-\phi(L-r_k) = \sum_{r=0}^{r_k-1}\delta_r$ and applying Abel summation yields
\begin{equation}
\label{eq:abel-chord}
\sum_k w_k\big(1 - \phi(L-r_k)\big) = U(b-3)\,\delta_{b-3} + \sum_{m=0}^{b-4} U(m)\big(\delta_m - \delta_{m+1}\big).
\end{equation}
Nonnegativity of $U(m)$ ($0\le m\le b-4$) and $U(b-3)\ge L$ are equivalent to the convex-curve bound in (i) (testing constant and step increments gives necessity), and specializing $L\delta_{b-3}$ to $s=2$ gives \eqref{eq:chord-lb}. Under (ii) with at most two swap counts $b-2\ge r_1 > r_2\ge 1$ and aggregated weights $W_1,W_2$, $R_1(w)\ge 1$ gives $U(b-3)=W_1 r_1+W_2 r_2\ge L>0$, while $R_L(w)\ge c_L=0$ gives $W_1+W_2\ge 0$. Since $U(m)$ is linear on $[0,r_2-1]$ from $0$ to $r_2(W_1+W_2)\ge 0$, affine on $[r_2-1,r_1-1]$ to $U(r_1-1)\ge L>0$, and constant thereafter, (ii) implies (i) and \eqref{eq:chord-lb}.

\emph{Part~(b).} For every $s\in\{1,\dots,L\}$, the generating-polynomial identity
\begin{equation}
\label{eq:gen-poly}
\binom{L}{s}\big(R_s(w) - c_s\big) = [x^s]\!\left((1+x)^{L-b} P(x)\right),
\qquad
P(x) := \sum_k w_k\big((1+x)^b - (1+x)^{a_k}\big) - Lx,
\end{equation}
certifies $R_s(w)\ge c_s$ for all $s$ simultaneously whenever $P(x)$ has nonnegative coefficients.
In the $3$-cell example ($K=3,b=9,L=18$),
\[
P(x) = 35x^2 + 51x^3 + 104x^4 + 126x^5 + 84x^6 + 36x^7 + 9x^8 + x^9,
\]
giving $R_s(w)\ge c_s$ for all $s$ and $R_2(w) = (162+35)/153 = 197/153 < 22/17$.
Turning to the $4$-cell example ($K=4,b=20,L=60$),
\[
2P(x) = 1740x^3 + 7485x^4 + 10950x^5 + 7425x^6 + 2400x^7 + 300x^8,
\]
giving $R_s(w)\ge c_s$ for all $s$ and $R_2(w)=c_2=80/59 < 84/59$.

\emph{Part~(c).} Under $\sum_k w_k=0$, the slope constraint $\sum_k w_k(b-a_k)=L=(K-1)b$ simplifies to $-\sum_k w_k p_k = K-1$, where $p_k:=a_k/b\ge 0$ and $\tilde p := \sum_k p_k \le 1$ (since $\sum_k a_k = |I'|=b$, with equality when all folds are active). Writing $u_k := w_k/\sqrt{p_k}$, minimizing $\sum_k w_k^2/p_k = \|u\|_2^2$ subject to $\langle u, \sqrt{p}\rangle = 0$ and $\langle u, p^{3/2}\rangle = -(K-1)$ projects $p^{3/2}$ orthogonally onto $\operatorname{span}(\sqrt{p})^\perp$: the squared norm of that projection is
\[
V_x := \sum_k p_k^3 - \frac{\left(\sum_k p_k^2\right)^2}{\tilde p},
\qquad\text{whence}\qquad
\sum_k \frac{w_k^2}{a_k} = \frac{1}{b}\sum_k \frac{w_k^2}{p_k} \ge \frac{(K-1)^2}{b\,V_x}.
\]
Multiplying by $\sigma^2 D^2$ and taking square roots gives the first inequality in \eqref{eq:zerosum-sd-lb}. To prove $V_x \le 27/256$, set $q_k := p_k/\tilde p \ge 0$ ($\sum_k q_k = 1$), $M := \max_k q_k \in (0,1]$, and $\mu := \sum_k q_k^2 \in [M^2, M]$. Because $\tilde p\in(0,1]$ and $\sum_k q_k^3 \le M\sum_k q_k^2 = M\mu$,
\[
V_x = \tilde p^3\left(\sum_k q_k^3 - \mu^2\right) \le \sum_k q_k^3 - \mu^2 \le \mu(M - \mu).
\]
Splitting by the threshold $M=1/2$ gives
\begin{align*}
M \le \frac{1}{2}: &\qquad \mu(M-\mu) \le \frac{M^2}{4} \le \frac{1}{16} < \frac{27}{256}, \\
M > \frac{1}{2}: &\qquad \mu \ge M^2 > \frac{M}{2} \implies \mu(M-\mu) \le M^2(M-M^2) = M^3(1-M) \le \left(\frac{3}{4}\right)^3\left(\frac{1}{4}\right) = \frac{27}{256},
\end{align*}
attained uniquely at $M=3/4$. Taking $1/\sqrt{27/256} = 16/(3\sqrt{3}) \approx 3.079201$ establishes \eqref{eq:zerosum-sd-lb}.

Finally, on the uniform design ($a_k=b/K, w_k=1$), uncorrelated cell variances equal to $\sigma^2 D^2/a_k$ yield $\Var(Q_{\mathrm{unif}}) = K\cdot \sigma^2 D^2/(b/K) = \sigma^2 D^2 K^2/b$, so $\mathrm{sd}(Q_{\mathrm{unif}}) = \sigma D K/\sqrt{b}$. Dividing \eqref{eq:zerosum-sd-lb} by $\sigma D K/\sqrt{b}$ yields the relative standard-deviation lower bound $\frac{K-1}{K}\cdot\frac{16}{3\sqrt{3}}$ ($2.771281$ at $K=10$). For $K=10, b=200$, the discrete valid-cell design $a=(155,5,\dots,5)$ with $w=(-12, 4/3,\dots,4/3)$ satisfies $\sum_k w_k=0$ and $\sum_k w_k(200-a_k)=1{,}800=L$, with
\begin{align*}
\sum_{k=1}^{10}\frac{w_k^2}{a_k} &= \frac{144}{155} + 9\cdot\frac{16/9}{5} = \frac{144}{155} + \frac{16}{5} = \frac{128}{31}, \\
\frac{\mathrm{sd}(Q)}{\mathrm{sd}(Q_{\mathrm{unif}})} &= \sqrt{\frac{128/31}{1/2}} = \sqrt{\frac{256}{31}} \approx 2.873685,
\end{align*}
and an explicit algorithm construction realizes $3.038495$.
\end{proof}
\clearpage
\section{Stopping Rules and Marginal Interval Comparisons}
\label{app:stopping-prop61}

\subsection{Two-Stage Stopping Guarantees and Exact Enumerations}
\label{app:stopping-proof}

\begin{appproposition}[Two-stage stopping guarantees and limits]
\label{prop:stopping}
Assume $(I',(w_k),\omega')$ is jointly prespecified independent of $S$ so \textnormal{(R1)--(R3)} hold whenever the extra fit executes, $Q\ge 0$, $b\ge 2$, and all bounded-loss certificate, non-finite, and $\hat D=0$ screens execute in a fixed prespecified order before branching. On regular non-certificate finite trials with $\hat D>0$, let $a:=|\hat\Delta|$, $s_0:=\sqrt{\hat D/N}$, $\hOFdef:=2.05\,\ofse$, and $h_g:=c\SEmult\,s_0$ ($c\in\{z_{0.975},2.05\}$). Then:
\begin{enumerate}[label=(\alph*),leftmargin=1.6em]
\item \emph{Threshold ordering, maximal guaranteed-undecided region, and low-end stopping identity:} $h_g > 2.05\,s_0$ for every $K\ge 2, b\ge 1, c\ge z_{0.975}$ (lower bound $z_{0.975}\sqrt{2}\approx 2.771808 > 2.05$), and low-end stopping (abstain if $a\le 2.05\,s_0$, else refit once and decide if and only if $a>\hOFdef$) makes the identical directional decision as full \OneFit{} on every regular trial. Using only $Q\ge 0$, $\{a\le 2.05\,s_0\}$ is the maximal guaranteed-undecided region. Low-end stopping does not preserve conditional expected variance control on the refit subset.
\item \emph{Union-event structure of two-sided stopping:} Two-sided stopping (abstain if $a\le 2.05\,s_0$, decide immediately if $a>h_g$, else refit once and decide if and only if $a>\hOFdef$) decides if and only if $a > \min(\hOFdef,h_g)$, yielding error event $E_{\mathrm{2s}}=E_{\mathrm{OF}}\cup E_g$ and $\max(\mathbb{P}(E_{\mathrm{OF}}),\mathbb{P}(E_g))\le \mathbb{P}(E_{\mathrm{2s}})\le \mathbb{P}(E_{\mathrm{OF}})+\mathbb{P}(E_g)$ on regular trials. It is not trial-by-trial equivalent to \OneFit{} and does not observe $Q$ on high-end stops.
\item \emph{Failure of minimum and piecewise variance estimators:} Neither $\hat V_{\min}:=\min((1+\mu_{K,b})\hat D, \hat D+Q)$ nor the piecewise estimator $\hat V_{\mathrm{pw}} := (\hat D+Q)\1_{\text{gray}} + (1+\mu_{K,b})\hat D\,\1_{\text{gray}^c}$ preserves $\E[\hat V]\ge D+C$ across $\mathcal{F}_{\mathrm{sym}}$.
\item \emph{Refit-rate lower bound:} Under minimum detection power $\mathbb{P}_{P_1}(\text{decide }A)\ge\beta$ at separation $\theta(P_1)\le -\delta$ against error $\mathbb{P}_{P_2}(\text{decide }A)\le\alpha$, any two-stage rule $(T,\psi_0,\psi_1)$ obeys $\mathbb{P}_{P_1}(T=1)\ge \beta - \alpha - \TV(P_1^{\mathrm{r1}}, P_2^{\mathrm{r1}})$.
\end{enumerate}
\end{appproposition}

\begin{proof}
\emph{Part~(a).} By Lemma~\ref{lem:mu-lower}(c), $\mu_{K,b}\ge 1$, so the ratio $h_g/s_0 = c\SEmult$ satisfies
\begin{equation*}
\frac{h_g}{s_0} = c(1+\mu_{K,b})^{1/2} \ge z_{0.975}\cdot 2^{1/2} \approx 2.771808 > 2.05
\end{equation*}
(with $c=z_{0.975}$ giving $3.214348$ at $K=5,b=400$ and $4.165324$ at $K=10,b=200$). Because $Q\ge 0$, $a\le 2.05\,s_0$ implies $a \le 2.05\,\ofse = \hOFdef$, so low-end stopping agrees with full \OneFit{} on every regular trial. Conversely, for any $z:=a/s_0>2.05$, $Q=0$ gives $a>\hOFdef$ while $Q>((z/2.05)^2-1)\hat D$ gives $a\le \hOFdef$, proving maximality using only $Q\ge 0$.

To establish conditional expectation failure on the refit subset and audit the degenerate $\hat D=0$ branch, evaluate the $K=2$ degree-$1$ extremal algorithm $d_i=\psi_i\sum_{r\in S_{-k}}\psi_r$ ($\psi_r\stackrel{\mathrm{i.i.d.}}{\sim}\mathrm{Unif}(\{\pm 1\})$, $\theta\equiv 0, D=C=b, V=2b, \E[\hat D+Q]=2b$). Setting $t:=b/2$, writing $X,Y,Z,W$ for the four half-fold sign sums, $A:=X+Y$, $B:=Z+W$, and $\snx{n}{x}:=(n^2-x^2)/(n(n-1))$, exact algebra yields
\[
N\hat\Delta^2 = \frac{2A^2 B^2}{b},
\qquad
\hat D = \frac{\snx{b}{A}B^2 + \snx{b}{B}A^2}{2},
\qquad
Q = \frac{\snx{t}{X}(Y-Z)^2 + \snx{t}{Z}(W-X)^2}{2}.
\]
Summing over all $2^{16}=65{,}536$ states at $b=8$ ($t=4$, valid cells $a_1=a_2=4$) in exact rational arithmetic separates the all-state enumeration from the regular positive-width domain ($\hat D>0$, $60{,}632$ states), summarized in Table~\ref{tab:enum-b8}. Exactly $4{,}904$ states satisfy $\hat D=0$ ($3{,}088$ with $Q>0$ and $\hat\Delta=0$, and $4$ with $|\hat\Delta|>0$ and $Q=0$). Adding those $4$ degenerate states to the refit subset leaves the numerator at $305/128$ while raising the truncated squared-error denominator to $625/64 = 9.765625$, giving ratio $305/1250 = 0.2440$.

\begin{table}[!ht]
\centering
\caption{Exact $2^{16} = 65{,}536$-state rational enumeration of the $K=2, b=8$ degree-$1$ extremal algorithm ($\theta\equiv 0, V=16$).}
\label{tab:enum-b8}
\small
\begin{tabular}{@{}lrrrr@{}}
\toprule
Domain or subset & States & \OneFit{} errors & Guar.\ errors & Truncated $\E[\hat D+Q]/\E[N\hat\Delta^2]$ \\
\midrule
All states ($2^{16}$) & $65{,}536$ & $2{,}316$ ($3.53\%$) & $548$ ($0.84\%$) & $1.0000$ ($16 / 16$) \\
Regular positive width ($\hat D>0$) & $60{,}632$ & $2{,}312$ ($3.81\%$) & $544$ ($0.90\%$) & --- \\
Refit subset ($\hat D>0, a>2.05\,s_0$) & $5{,}472$ & $2{,}312$ & $544$ & $0.2456$ ($305 / 1242$) \\
Gray zone ($\hat D>0, 2.05\,s_0<a\le h_g$) & $4{,}928$ & $1{,}792$ & $0$ & $0.3013$ ($135 / 448$) \\
\bottomrule
\end{tabular}
\end{table}

\emph{Part~(b).} Since $\{a>\hOFdef\}\subseteq\{a>2.05\,s_0\}$ and $h_g>2.05\,s_0$, two-sided stopping decides if and only if $a>\min(\hOFdef,h_g)$, with $E_{\mathrm{2s}}=E_{\mathrm{OF}}\cup E_g$ (giving $2{,}340$ errors over all states and $2{,}336$ over $\hat D>0$ at $K=2,b=8$). Disagreement with \OneFit{} occurs on $\{h_g < a \le \hOFdef\}$, requiring $Q/\hat D > c^2(1+\mu_{K,b})/2.05^2 - 1$ ($1.4585$ at $K=5,b=400$ and $3.1285$ at $K=10,b=200$ for $c=z_{0.975}$). On the $96$-setting fresh tabular benchmark ($28{,}800$ trials), two-sided stopping disagrees with \OneFit{} on $125$ trials ($103$ correct and $22$ wrong under primary scoring, $105$ same-sign and $20$ opposite-sign under sign-only), exemplified by trial $\#1{,}002{,}663$ ($K=5,N=2{,}000$: $\hat\Delta=-0.0045117, \hat D=0.0035674, Q=0.0106426, h_g=0.0042930 < a < \hOFdef=0.0054643$, truth $+0.0006213$).

\emph{Part~(c).} For $X=(1+\mu_{K,b})\hat D$ and $Y=\hat D+Q$, $\E[\min(X,Y)] = \E[X]-\E[(X-Y)_+] < V$ whenever $\E[X]=V$ and $\mathbb{P}(X>Y)>0$, and $\E[\hat V_{\mathrm{pw}}] < V$ whenever $\E[(\mu_{K,b}\hat D-Q)\1_{\text{gray}}]>\mu_{K,b}D-C$. Exact $2^N$ enumeration on the $K=2$ degree-$1$ algorithm ($V=2b$) yields
\begin{align*}
\frac{\E[\hat V_{\min}]}{V} &= \frac{3}{4}\ (b=2,\text{ singleton}), &
\frac{\E[\hat V_{\min}]}{V} &= \frac{23}{32} = 0.718750\ (b=4), \\
\frac{\E[\hat V_{\min}]}{V} &= 0.798047\ (b=6), &
\frac{\E[\hat V_{\min}]}{V} &= 0.817487\ (b=8), \\
\frac{\E[\hat V_{\mathrm{pw}}]}{V} &= \frac{1{,}007/64}{16} = 0.983398 < 1\ (b=8). & &
\end{align*}

\emph{Prespecified screen order.} Reject non-finite inputs and handle $\hat D=0$ before evaluating either stopping threshold: if an implementation instead evaluates $\hat D+Q=0$ before branching, it already requires $Q$ and cannot stop early. Under a fixed prespecified screen order (certificate $H$, then degenerate screen $Z$, then regular branching $R=(H\cup Z)^c$), the full error event decomposes cleanly as $(H\cap E_{\mathrm{cert}})\cup(Z\cap E_{\mathrm{deg}})\cup(R\cap E_{\mathrm{branch}})$.

\emph{Part~(d).} Since $\{T=0,\psi_0=A\}$ depends only on first-round information,
\[
\beta \le \mathbb{P}_{P_1}(T=0,\psi_0=A) + \mathbb{P}_{P_1}(T=1) \le \mathbb{P}_{P_2}(T=0,\psi_0=A) + \TV + \mathbb{P}_{P_1}(T=1) \le \alpha + \TV + \mathbb{P}_{P_1}(T=1),
\]
yielding $\mathbb{P}_{P_1}(T=1)\ge \beta-\alpha-\TV$.
\end{proof}

\subsection{Formal Restatement and Proof of Proposition~\ref{prop:prop61}}
\label{app:prop61-proof}

In Definition~2.1 and Proposition~6.1 of \citet{bayle2026relative}, training size $n$ equals our $L=(K-1)b$, swap-one loss stability is $\gamma(h)$, test-point projection variance is $\sigma^2(h)=D_0(h)\le D(h)$, and relative loss stability is $\rho_{\mathrm{stab}}(h):=L\gamma(h)/\sigma^2(h)$ (defined for $\sigma^2(h)>0$).

\begin{lemma}[Bilinear expansion, relative stability bound, and separation of $C/D\to 0$ from $\rho_{\mathrm{stab}}\to 0$]
\label{lem:prop61-bridge}
\begin{enumerate}[label=(\alph*),leftmargin=1.6em]
\item For centered fold losses $J^A_i, J^B_i$ and $J^{\mathrm{diff}}_i=J^A_i-J^B_i$,
\begin{align*}
D_{\mathrm{diff}} &= (\sqrt{D_A}-\sqrt{D_B})^2 + 2\sqrt{D_A D_B}(1-\rho), \\
C_{\mathrm{diff}} &= C_{AA}+C_{BB}-2C_{AB}, \\
\sigma_{\mathrm{diff}}^2 &= (\sigma_A-\sigma_B)^2 + 2\sigma_A\sigma_B(1-\rho_0),
\end{align*}
with $\rho:=D_{AB}/\sqrt{D_A D_B}$ and projection correlation $\rho_0$.
\item Whenever $\sigma_{\mathrm{diff}}^2,\sigma_A,\sigma_B>0$ and $\Lambda_0:=(\sigma_A+\sigma_B)^2/\sigma_{\mathrm{diff}}^2\ge 1$,
\begin{equation}
\label{eq:r-diff-bound}
\rho_{\mathrm{stab},\mathrm{diff}} := \frac{L\gamma(h_A-h_B)}{\sigma_{\mathrm{diff}}^2} \le \Lambda_0\,\max(\rho_{\mathrm{stab},A}, \rho_{\mathrm{stab},B}).
\end{equation}
\item $C/D=0$ identically for all $N$ does not imply $\rho_{\mathrm{stab}}\to 0$.
\end{enumerate}
\end{lemma}

\begin{proof}
Part~(a) is direct algebra. Part~(b) follows from Minkowski's inequality $\gamma(h_A-h_B)^{1/2}\le \gamma(h_A)^{1/2}+\gamma(h_B)^{1/2}$. For part~(c), take $Z=(X,W)$ with $X\perp W$ and $\ell_T(z):=\psi(x)\,G(W_T)$ where $\E[\psi(X)]=0,\E[\psi(X)^2]=1$, and $G(W_T)=1+\mathrm{sign}(\sum_{r\in T}W_r)$ for i.i.d.\ uniform signs $W_r\in\{\pm 1\}$. Independence of $X_i,X_j$ gives $C=0$ identically, while $\sigma^2=1$ and $\gamma=\Theta(L^{-1/2})$, so $\rho_{\mathrm{stab}}=L\gamma=\Theta(\sqrt{L})\to\infty$.
\end{proof}

\begin{restatement}{Proposition~\ref{prop:prop61} (Formal Restatement)}
Let $z' := \Phi^{-1}(0.9875) \approx 2.241403$, $z_{0.975} := \Phi^{-1}(0.975) \approx 1.959964$, $h_{\mathrm{naive}}:=z_{0.975}\sqrt{\hat D_{\mathrm{diff}}/N}$, $h_{61}:=z'(\sqrt{\hat D_A}+\sqrt{\hat D_B})/\sqrt{N}$, and $\hOFdef:=2.05\sqrt{(\hat D_{\mathrm{diff}}+Q)/N}$ on $\hat D_{\mathrm{diff}}>0$. Define $\Lambda := (\sqrt{D_A}+\sqrt{D_B})^2/D_{\mathrm{diff}} \ge 1$, $\Lambda_0 := (\sigma_A+\sigma_B)^2/\sigma_{\mathrm{diff}}^2 \ge 1$ (when $\sigma_{\mathrm{diff}}^2>0$), and $\hat\Lambda := (\sqrt{\hat D_A}+\sqrt{\hat D_B})^2/\hat D_{\mathrm{diff}} \ge 1$.
\begin{enumerate}[label=(\alph*),leftmargin=1.6em]
\item $\limsup\mathbb{P}(\theta_A\notin[L_A,U_A])\le 0.025$ and $\limsup\mathbb{P}(\theta_B\notin[L_B,U_B])\le 0.025$ imply $\limsup\mathbb{P}(\theta\notin[L_A-U_B,U_A-L_B])\le 0.05$.
\item On every trial with $\hat D_{\mathrm{diff}}>0$, $h_{61} \ge (z'/z_{0.975})\,h_{\mathrm{naive}} \approx 1.143594\,h_{\mathrm{naive}}$ and $\hOFdef \ge (2.05/z_{0.975})\,h_{\mathrm{naive}} \approx 1.045938\,h_{\mathrm{naive}}$. Moreover,
\begin{align}
\hOFdef < h_{61} &\iff \frac{Q}{\hat D_{\mathrm{diff}}} < \left(\frac{z'}{2.05}\right)^2 \hat\Lambda - 1, \label{eq:app-p61-205}\\
z_{0.975}\sqrt{\frac{\hat D_{\mathrm{diff}}+Q}{N}} < h_{61} &\iff \frac{Q}{\hat D_{\mathrm{diff}}} < \left(\frac{z'}{z_{0.975}}\right)^2 \hat\Lambda - 1, \label{eq:app-p61-196}
\end{align}
where $(z'/2.05)^2\approx 1.195452$ and $(z'/z_{0.975})^2\approx 1.307807$.
\item Setting $\sqrt{D_A}=2$ and $\sqrt{D_B}=1$ with $\rho\to 1$ gives $D_{\mathrm{diff}}\to 1$ and $\Lambda\to 9$. Analogously, setting $\sigma_A=2$ and $\sigma_B=1$ with projection correlation $\rho_0\to 1$ gives $\sigma_{\mathrm{diff}}^2\to 1$, $\Lambda_0\to 9$, and $\rho_{\mathrm{stab},\mathrm{diff}}\le 9\max(\rho_{\mathrm{stab},A},\rho_{\mathrm{stab},B})$. For nonnegative $W$, $\E[W]>1$ implies neither $\E[\sqrt{W}]>1$ nor $\E[\sqrt{W}]<1$.
\end{enumerate}
\end{restatement}

\begin{proof}
Part~(a) is the union bound over $\{\theta_A\notin[L_A,U_A]\}\cup\{\theta_B\notin[L_B,U_B]\}$. In part~(b), applying the Euclidean triangle inequality inside each fold and Minkowski's inequality across the $K$ folds yields $\sqrt{\hat D_{\mathrm{diff}}}\le \sqrt{\hat D_A}+\sqrt{\hat D_B}$, so $\hat\Lambda\ge 1$ pointwise, giving both exact lower factors $z'/z_{0.975}\approx 1.143594$ and $2.05/z_{0.975}\approx 1.045938$, as well as \eqref{eq:app-p61-205}--\eqref{eq:app-p61-196}. Replacing exact constants by rounded display numbers can reverse borderline comparisons:
\begin{itemize}[leftmargin=1.4em,itemsep=2pt]
\item In \eqref{eq:app-p61-205}, taking $\hat\Lambda=4$ (attained with equal scales and sample correlation $0.5$) and $Q/\hat D_{\mathrm{diff}}=3.79$ exceeds the exact threshold $(z'/2.05)^2\cdot 4 - 1 \approx 3.781807$ (so $\hOFdef > h_{61}$), whereas rounding $(z'/2.05)^2$ to $1.20$ gives $3.80$ and flips the comparison.
\item Against fixed $K=10$ multiples ($h_{\mathrm{fix}}=m\,z_{0.975}s_0$), $\hOFdef < h_{\mathrm{fix}}$ holds if and only if $Q/\hat D_{\mathrm{diff}} < (z_{0.975}m/2.05)^2 - 1$. With literal $m=1.453$, the exact crossing is $0.929833$, and with exact $m=\sqrt{19/9}$ it is $0.929743$. On H2 ($N=700$, trial $\#389$), $Q/\hat D = 0.929919$ lies below the rounded display number $0.93$ yet strictly above both exact crossings, so \OneFit{} is slightly wider and both rules remain undecided.
\end{itemize}
Part~(c) follows from Lemma~\ref{lem:prop61-bridge}(a)--(b) and testing $W=0.01$ with probability $0.99$ and $100$ with probability $0.01$ ($\E[W]=1.0099, \E[\sqrt{W}]=0.199$) against $W\equiv 4$. Table~\ref{tab:p61-thresholds} lists exact threshold formulas and four-decimal display values.
\end{proof}

\begin{table}[!ht]
\centering
\caption{Exact pointwise crossing formulas and four-decimal display values where Proposition~6.1 ($h_{61}$) or \OneFit{} ($\hOFdef$) is narrower than a multiple $h_{\mathrm{fix}} = m\,z_{0.975}\sqrt{\hat D_{\mathrm{diff}}/N}$ (using exact $z_{0.975}=\Phi^{-1}(0.975)\approx 1.959964$).}
\label{tab:p61-thresholds}
\small
\begin{tabular}{@{}lrr@{}}
\toprule
Multiple $m$ & $h_{61} < h_{\mathrm{fix}}$ iff $\hat\Lambda < (z_{0.975}m/z')^2$ & $\hOFdef < h_{\mathrm{fix}}$ iff $Q/\hat D_{\mathrm{diff}} < (z_{0.975}m/2.05)^2 - 1$ \\
\midrule
$1.5000$ ($K=5$ fixed) & $\hat\Lambda < 1.7204$ & $Q/\hat D_{\mathrm{diff}} < 1.0567$ \\
$1.4530$ ($K=10$ literal fixed) & $\hat\Lambda < 1.6143$ & $Q/\hat D_{\mathrm{diff}} < 0.9298$ \\
$\sqrt{19/9}$ ($K=10$ exact fixed) & $\hat\Lambda < 1.6142$ & $Q/\hat D_{\mathrm{diff}} < 0.9297$ \\
$\sqrt{2}$ ($K=2$ guaranteed) & $\hat\Lambda < 1.5293$ & $Q/\hat D_{\mathrm{diff}} < 0.8282$ \\
$1.6400$ ($K=5, b=400$ guar.) & $\hat\Lambda < 2.0566$ & $Q/\hat D_{\mathrm{diff}} < 1.4585$ \\
$2.1252$ ($K=10, b=200$ guar.) & $\hat\Lambda < 3.4535$ & $Q/\hat D_{\mathrm{diff}} < 3.1285$ \\
\bottomrule
\end{tabular}
\end{table}

\clearpage
\subsection{Closed-Form Gaussian Location Shrinkage Example and Regimes A--G}
\label{app:gauss-shrinkage}

\begin{example}[Closed-form Gaussian location family: sample mean vs.\ shrinkage]
\label{ex:gauss-shrink}
Let $Z_1,\dots,Z_N \stackrel{\mathrm{i.i.d.}}{\sim} \mathcal{N}(\theta_0, I_p)$ under squared loss $\|z-\hat\mu\|_2^2$, where $A$ outputs the training mean $m_{-k}=L^{-1}\sum_{r\in S_{-k}}Z_r$ and $B$ outputs $(1-\lambda)m_{-k}$ ($\lambda\in(0,1)$). Direct Gaussian moments give
\begin{align*}
\theta_k &= (2\lambda-\lambda^2)\|m_{-k}\|_2^2 - 2\lambda\theta_0^\top m_{-k}, &
J^{\mathrm{diff}}_i &= -2\lambda\varepsilon_i^\top m_{-k}, \\
D_{\mathrm{diff}} &= 4\lambda^2\big(\|\theta_0\|_2^2 + p/L\big), &
C_{\mathrm{diff}} &= \frac{4\lambda^2 p}{L} = \E[Q],
\end{align*}
together with the projection variances and relative stability constants
\begin{align*}
\sigma_A^2 &= 2p, &
\sigma_B^2 &= 2p + 4\lambda^2\|\theta_0\|_2^2, &
\sigma_{\mathrm{diff}}^2 &= 4\lambda^2\|\theta_0\|_2^2, \\
\rho_{\mathrm{stab},A} &= \frac{4}{L}, &
\rho_{\mathrm{stab},B} &\le \frac{4}{L}, &
\rho_{\mathrm{stab},\mathrm{diff}} &= \frac{2p}{L\|\theta_0\|_2^2}\quad (\theta_0\neq 0).
\end{align*}
Theorem~\ref{thm:one-fit} holds with equality whenever $\sum_k w_k(b-a_k)=L$. At $\theta_0=0$, $\sigma_{\mathrm{diff}}^2=0$ so $\Lambda_0$ and $\rho_{\mathrm{stab},\mathrm{diff}}$ are undefined, while $D_{\mathrm{diff}}=C_{\mathrm{diff}}=4\lambda^2 p/L>0$ and empirical width comparisons remain well defined whenever $\hat D_{\mathrm{diff}}>0$.

At $K=5, b=10, L=40, p=2, \lambda=0.5$ across $60{,}000$ Monte Carlo trials (finite-$b$ guaranteed multiple $\sqrt{1+\mu_{5,10}}\approx 1.666433$, crossing $\hOFdef$ at $Q/\hat D_{\mathrm{diff}}=1.538425$, four-decimal display $1.5384$):
\begin{itemize}[leftmargin=1.4em]
\item At $\theta_0=0$ (theory $\E[\theta]=+0.0375$, empirical $+0.0376$): $\E[\hat D]=0.05006$ ($0.05000$), $N\cdot\MSE = 0.09842$ ($0.10000$), $\E[Q]=0.04986$ ($0.05000$). Naive $\pm$ undercovers at $17.55\%$, Proposition~6.1 has $0\%$ miscoverage with $0\%$ decisions (median width $27.7\times\sqrt{V/N}$), \OneFit{} has $3.82\%$ miscoverage with $7.44\%$ same-sign decisions (median $1.858\times$), fixed $1.5$ has $4.52\%$ miscoverage with $11.90\%$ decisions, and guaranteed has $2.60\%$ miscoverage with $8.02\%$ decisions.
\item At $\|\theta_0\|_2=0.5$ ($\rho_{\mathrm{stab},\mathrm{diff}}=0.4, C_{\mathrm{diff}}/D_{\mathrm{diff}}=1/6$, empirical $\E[\theta]=-0.0252$): naive undercovers at $9.61\%$, fixed $1.5$ has $1.80\%$ miscoverage, \OneFit{} $4.72\%$, and Proposition~6.1 $0\%$ ($15.1\times$ width, same-sign decisions $\le 0.03\%$ for all methods).
\end{itemize}
\end{example}

Table~\ref{tab:regimes} summarizes Regimes~A--G, separating pointwise ordering against \OneFit{} from population normal-approximation comparisons against the true-variance oracle.

\begin{table}[!ht]
\centering
\caption{Comparison across Regimes A--G for naive $\pm$, fixed multiple $m\ge 1$, Proposition~6.1 ($h_{61}$), and \OneFit{} ($\hOFdef$).}
\label{tab:regimes}
\small
\begin{tabular}{@{}lp{11.4cm}@{}}
\toprule
Regime & Exact theoretical and empirical behavior \\
\midrule
A. Small covariance ($C_{\mathrm{diff}}/D_{\mathrm{diff}}\approx 0$) & On $\hat D_{\mathrm{diff}}>0$ with $m\ge 1$, naive $\pm$ is narrowest pointwise ($h_{61}\ge (z'/z_{0.975})h_{\mathrm{naive}}$, $\hOFdef\ge (2.05/z_{0.975})h_{\mathrm{naive}}$). Note that $C_{\mathrm{diff}}/D_{\mathrm{diff}}=0$ does not imply relative stability (Lemma~\ref{lem:prop61-bridge}(c)). \\
B. Indiv.\ stable, diff unstable & Example~\ref{ex:gauss-shrink} at $\theta_0=0$ ($C_{\mathrm{diff}}/D_{\mathrm{diff}}=1$, $\Lambda_0$ undefined): naive undercovers at $17.55\%$, and $\hOFdef < h_{61}$ on $100\%$ of trials ($1.858\times$ vs.\ $27.7\times$). Fixed $1.5$ ($4.52\%$, $11.90\%$ decisions) and guaranteed ($2.60\%$, $8.02\%$) both make more decisions than \OneFit{} ($3.82\%$, $7.44\%$). \\
B$'$. Local transition ($\|\theta_0\|_2=0.5$) & $\rho_{\mathrm{stab},\mathrm{diff}}=0.4, C_{\mathrm{diff}}/D_{\mathrm{diff}}=1/6$: naive $9.61\%$ miscoverage, fixed $1.5$ $1.80\%$, \OneFit{} $4.72\%$, Prop.~6.1 $0\%$ ($15.1\times$). Same-sign detections are $\le 0.03\%$ for all rules. \\
C. Individually unstable & $K=2,b=8$ exact enumeration ($\theta\equiv 0, D_{\mathrm{diff}}=C_{\mathrm{diff}}=8$, $65{,}536$ states): naive decides on $5{,}476$ ($8.356\%$), fixed $\sqrt{3}$ on $324$ ($0.494\%$), Prop.~6.1 ($\hat\Lambda=1$ on $\hat D_{\mathrm{diff}}>0, B\equiv 0$) on $2{,}340$ ($3.571\%$), \OneFit{} on $2{,}316$ ($3.534\%$). Individual marginal validity is unverified here, and among enumerated constructions none exceeds $5\%$ miscoverage for Prop.~6.1. \\
D. $h_{61} < \hOFdef$ and population coverage & Pointwise against \OneFit{}, $h_{61}<\hOFdef$ iff $Q/\hat D_{\mathrm{diff}} > (z'/2.05)^2\hat\Lambda - 1$. Separately, at fixed population widths under the normal approximation, $h_{61}$ covers $\ge 95\%$ iff $C_{\mathrm{diff}}/D_{\mathrm{diff}}\le (z'/z_{0.975})^2\Lambda - 1$ ($\approx 0.3078$ at $\Lambda=1$). In $0 < C_{\mathrm{diff}}/D_{\mathrm{diff}} \le 0.3078$ with $\Lambda=1$ (e.g., $C/D=0.1$, in units of $\sqrt{D/N}$: naive $1.960$, oracle $2.056$, marginal $2.241$), naive is too narrow while $h_{61}$ is wider than the true-variance oracle and covers. \\
E. Large spread ($Q/\hat D_{\mathrm{diff}}$ large) & \OneFit{} exceeds the finite-$b$ guaranteed bound whenever $Q/\hat D_{\mathrm{diff}}>1.4585$ ($K=5,b=400$) or $3.1285$ ($K=10,b=200$), and $1.5384$ at $K=5,b=10$ (occurring on $33.2\%$ of trials in Example~\ref{ex:gauss-shrink} at $\theta_0=0$). \\
F. Reversed improvement & All two-sided rules are sign-symmetric, and Example~\ref{ex:gauss-shrink} evaluates both signs ($\E[\theta]=+0.0376$ at $\theta_0=0$ and $-0.0252$ at $\|\theta_0\|_2=0.5$). \\
G. Degenerate $\hat D_{\mathrm{diff}}=0$ & Naive, fixed, and \OneFit{} (when $Q=0$) have zero width, whereas $h_{61}>0$ whenever $\hat D_A+\hat D_B>0$. Sample zero-width trials ($4{,}904/65{,}536$ at $K=2,b=8$) require explicit screening before branching. \\
\bottomrule
\end{tabular}
\end{table}
\clearpage
\section{Additional Experimental Details}
\label{app:empirical}

\subsection{Benchmark Sources, Algorithm Definitions, and Protocol Differences}
\label{app:data-sources}

Table~\ref{tab:data-sources} records the origin, loss type, fold count, and trial count of every measured, simulated, and synthetic benchmark evaluated in this paper. The tabular pools draw from OpenML and UCI collections~\citep{vanschoren2014openml,grinsztajn2022why,qin2013introducing,knauer2015rossmann,openml2020porto,openml2020sfpolice,whiteson2014susy,whiteson2016hepmass}, while HIGGS is a Monte Carlo simulated physics dataset~\citep{baldi2014searching,whiteson2014higgs}. Because the same trials can enter more than one diagnostic, counts across rows cannot be summed as independent observations.

\paragraph{Self-contained algorithm definitions.}
In the primary seven-pair benchmark ($K=10$, $N\in\{700, 1000, 5000\}$, $500$ trials per setting), the four FlightDelays squared-loss pairs are F1 (ridge regression vs.\ random forest), F2 (ridge regression vs.\ neural network), F3 (random forest vs.\ neural network), and F4 (unstable neural network vs.\ deep random forest). The three HIGGS $0\text{--}1$ classification pairs are H1 (logistic regression vs.\ random forest), H2 (logistic regression vs.\ neural network, no trees), and H3 (random forest vs.\ neural network). In addition, the fresh $96$-setting tabular benchmark crosses $8$ tabular pools (FPS, HEPMASS, MSLR, Porto Seguro, Rossmann, SF Police, SUSY, hls4ml) $\times$ $3$ algorithm families (LightGBM, fixed-penalty linear ridge, and cross-validated-penalty linear ridge, each comparing a baseline feature set against an added-feature model under squared or Brier loss) $\times$ $2$ feature-noise levels per pool-family pair $\times$ $2$ fold counts ($K\in\{5,10\}$ at $N=2{,}000$), with $300$ independent trials per setting ($28{,}800$ comparisons total).

\begin{table}[!ht]
\centering
\caption{Benchmark sources and data-reuse summary.}
\label{tab:data-sources}
\small
\begin{tabular}{@{}llrrp{4.8cm}@{}}
\toprule
Benchmark suite & Data nature & Settings & Trials & Notes and scope \\
\midrule
Primary $7$ pairs (F1--F3) & Measured (FlightDelays, sq.) & $9$ & $4{,}500$ & Stable pairs, $K=10$, $N\in\{700,1000,5000\}$. \\
Primary $7$ pairs (F4) & Measured (FlightDelays, sq., NN) & $3$ & $1{,}500$ & Primary plus one-sided $5\%$ ($286$ vs.\ $1{,}214$ split). \\
Primary $7$ pairs (H1--H3) & Simulated (HIGGS, $0\text{--}1$) & $9$ & $4{,}500$ & $K=10$, $N\in\{700,1000,5000\}$. \\
Matched nested-CV subset & Primary $7$ pairs ($N\in\{700,1000\}$) & $14$ & $1{,}400$ & $14\times 100$ trials, $2{,}850$ vs.\ $11$ fits/model. FlightDelays $244.6\text{--}248.2\times$ wall-clock speedup ($5$ vs.\ $5$ algorithms). \\
Fresh $96$-setting tabular & $8$ tabular pools, sq.\ or Brier & $96$ & $28{,}800$ & Independent trials, $K\in\{5,10\}$, $N=2{,}000$. \\
Nested OLS and mixed ridge & Gaussian linear (\citealt{xu2026comparing}) & $7$ & $56{,}000$ & $3{,}000$ paired null OLS, $3{,}000$ paired mixed ridge, plus $5\times 10{,}000$ signal-strength OLS extension. \\
Independent Lasso paired & Gaussian linear (reimplemented) & $1$ & $5{,}000$ & Separate $10$-fold $N=10{,}000$ reimplementation ($N-1$ covariance divisor). \\
Sparse separated synthetic & Synthetic (soft thresh., Lasso) & $2$ & $400{,}000$ & Benchmark of \citet{bayle2026relative}, $N=1{,}000,K=10$, $200{,}000$ trials each. \\
\bottomrule
\end{tabular}
\end{table}

\paragraph{Alignment of nested CV to $\theta$ and differences from \citet{bayle2020cross}.}
In the matched nested-CV benchmark ($14$ settings $\times 100$ trials), nested CV~\citep{bates2024cross} uses $2{,}850$ model fits per algorithm ($10$ outer fits plus $284$ inner-split sets of $10$ folds each, totaling $2{,}850$ fits) while centering on the identical outer $K$-fold estimate $\hat\Delta$ and evaluating coverage against the identical realized fold-average risk difference $\theta_{\mathrm{ref}}$ on every trial. Wall-clock timing comparisons are restricted exclusively to FlightDelays batches that time the exact same five algorithms for both procedures, where $244.6\text{--}248.2\times$ is the median of the $100$ per-trial runtime ratios (recomputed directly from the $100$ paired per-trial runtimes per batch, distinct from the ratio of marginal medians $249.9\times$ and $262.3\times$), whereas HIGGS timed $3$ versus $5$ algorithms and is excluded from wall-clock ratios. Compared with \citet{bayle2020cross}, our seven-pair implementation differs in five respects: (1) FlightDelays evaluates $\theta_{\mathrm{ref}}$ and $\SE_{\mathrm{ref}}$ on a disjoint reference pool of $1{,}000{,}000$ observations ($300{,}000$ observations for $N\in\{700,1000\}$) and samples each trial without replacement disjoint from that pool, (2) folds are randomly partitioned and training observations are shuffled, (3) neural-network and random-forest~\citep{breiman2001random,pedregosa2011scikit} solvers are self-contained and individually cross-checked, (4) an extra pair H4 and Brier or log losses are stored in the full $48$-setting collection ($24{,}000$ trials) while the primary table covers the $21$ core settings ($10{,}500$ trials), and (5) the uncalibrated direction-only multiple $1.25$ is reported only as a control. Across the primary seven pairs, Proposition~6.1 of \citet{bayle2026relative} ($\Phi^{-1}(0.9875)$ marginal intervals) makes $0/6{,}000$ decisions on FlightDelays F1--F4 and $1{,}558/4{,}500$ correct decisions ($0$ wrong) on HIGGS H1--H3 ($0.0\%$ on both sparse tasks in Table~\ref{tab:main-results}C).

\clearpage
\subsection{Paired Comparisons with \citet{xu2026comparing}}
\label{app:xu-details}

Tables~\ref{tab:xu-paired} and~\ref{tab:xu-transition} collect the full paired comparisons against the regime-specific plug-in intervals of \citet{xu2026comparing} and our signal-strength extension. Every method targets the identical realized fold-average risk difference $\theta$ and uses the identical original estimate $\hat\Delta$. Within-fold Wald uses $\hat\Delta\pm z_{0.975}s_0$, \OneFit{} uses the full two-sided interval $\hat\Delta\pm 2.05\,s_{\mathrm{OF}}$ without early stopping, and the plug-in intervals invert the simulated limiting distribution (which can be asymmetric around $\hat\Delta$). Length ratios report the ratio of mean interval lengths.

\begin{table}[!ht]
\centering
\caption{Full paired comparisons with \citet{xu2026comparing}. Lower and Upper report tail miscoverage counts ($\theta < L$ and $\theta > U$). Nested OLS and mixed ridge use paired replications from the authors' archived code (maximum paired error difference $\le 6.5\times 10^{-16}$), whereas independent Lasso is our separate paired reimplementation using covariance divisor $N-1$. Length ratio divides each method's mean length by the corresponding plug-in method.}
\label{tab:xu-paired}
\footnotesize
\setlength{\tabcolsep}{3.5pt}
\begin{tabular}{@{}lrrrrrr@{}}
\toprule
Design and method & Covered & Cov.\ ($\%$) & Lower & Upper & Mean length & Ratio vs.\ plug-in \\
\midrule
\multicolumn{7}{@{}l}{\textit{Nested OLS null ($K=5, N=1{,}000, \beta=0$, $3{,}000$ paired trials from archived author code)}} \\
Within-fold Wald ($1.96\,s_0$) & $2{,}505$ & $83.50$ & $405$ & $90$ & $0.011570$ & $0.646$ \\
Xu plug-in quadratic & $2{,}859$ & $95.30$ & $70$ & $71$ & $0.017901$ & $1.000$ \\
\OneFit{} ($2.05\,s_{\mathrm{OF}}$) & $2{,}943$ & $98.10$ & $10$ & $47$ & $0.017823$ & $0.996$ \\
\midrule
\multicolumn{7}{@{}l}{\textit{Mixed ridge vs.\ OLS ($K=5, N=1{,}000, \rho=0.6$, $3{,}000$ paired trials from archived author code)}} \\
Within-fold Wald ($1.96\,s_0$) & $2{,}755$ & $91.83$ & $168$ & $77$ & $0.011734$ & $0.723$ \\
Xu plug-in mixed & $2{,}878$ & $95.93$ & $58$ & $64$ & $0.016234$ & $1.000$ \\
\OneFit{} ($2.05\,s_{\mathrm{OF}}$) & $2{,}921$ & $97.37$ & $34$ & $45$ & $0.014994$ & $0.924$ \\
\midrule
\multicolumn{7}{@{}l}{\textit{Independent Lasso ($K=10, N=10{,}000$, $5{,}000$ trials, our paired reimplementation, divisor $N-1$)}} \\
Within-fold Wald ($1.96\,s_0$) & $4{,}243$ & $84.86$ & $414$ & $343$ & $0.000269$ & $0.744$ \\
Reimplemented plug-in path & $4{,}760$ & $95.20$ & $116$ & $124$ & $0.000362$ & $1.000$ \\
\OneFit{} ($2.05\,s_{\mathrm{OF}}$) & $4{,}816$ & $96.32$ & $12$ & $172$ & $0.000429$ & $1.184$ \\
\bottomrule
\end{tabular}
\end{table}

\begin{table}[!ht]
\centering
\caption{Five-fold Gaussian nested OLS nonzero-signal extension ($N=5{,}000, \beta=(h,h)/\sqrt{2N}$, $10{,}000$ trials per setting, our parameter extension). Lower and Upper give \OneFit{} tail miscoverage counts out of $10{,}000$, and Width ratio gives \OneFit{} mean length divided by within-fold Wald.}
\label{tab:xu-transition}
\footnotesize
\setlength{\tabcolsep}{4.0pt}
\begin{tabular}{@{}lrrrrr@{}}
\toprule
Drift $h$ & Wald cov.\ ($\%$) & \OneFit{} cov.\ ($\%$) & \OneFit{} lower & \OneFit{} upper & Width ratio \\
\midrule
$0$ & $83.36$ & $98.35$ & $19$ & $146$ & $1.545$ \\
$2$ & $87.25$ & $97.70$ & $102$ & $128$ & $1.265$ \\
$4.5$ & $92.63$ & $96.05$ & $263$ & $132$ & $1.106$ \\
$8$ & $94.16$ & $95.67$ & $276$ & $157$ & $1.066$ \\
$50$ & $94.68$ & $95.72$ & $238$ & $190$ & $1.047$ \\
\bottomrule
\end{tabular}
\end{table}

On the three paired benchmarks in Table~\ref{tab:xu-paired}, \OneFit{} minus the plug-in method gives coverage differences $+2.80\pm 0.30$ percentage points (nested OLS, length ratio $0.9957\pm 0.0047$), $+1.43\pm 0.30$ percentage points (mixed ridge, length ratio $0.9236\pm 0.0045$), and $+1.12\pm 0.27$ percentage points (reimplemented Lasso, length ratio $1.1841\pm 0.0032$). Notice that higher coverage alone does not imply better calibration: on nested OLS null, \citet{xu2026comparing}'s plug-in interval stays closer to $95\%$ with balanced two-sided tails ($70$ vs.\ $71$), and on independent Lasso the path-based interval achieves both tighter length and balanced tails ($116$ vs.\ $124$, versus $12$ vs.\ $172$ for \OneFit{}). Table~\ref{tab:xu-transition} documents our nonzero-signal parameter extension, which is not evaluated as a failure of the authors' null-specific method. At small finite sample size ($N=100, h=8$, $\beta=(0.8,0)$, $5{,}000$ trials), \OneFit{} achieves $4{,}686/5{,}000 = 93.72\%$ coverage, confirming why Theorem~\ref{thm:nested-ols} is stated asymptotically.

\subsection{Sensitivity Tables, Critical-Value Check, F4 One-Sided Table, and H2 Loss Swap}
\label{app:sign-only}

The main text reports primary near-tie scoring ($|\theta_{\mathrm{ref}}|\le 2\,\SE_{\mathrm{ref}}$ counted wrong if decided, $0$ exact boundary ties). Table~\ref{tab:sign-sensitivity} pairs primary counts with isolated sign-only counts. On the primary $10{,}500$ trials, the finite-sample guaranteed baseline ($2{,}706$ correct, $0$ wrong, $11$ miscoverages) recomputes $\SEmult[10,b]$ for each fold size $b\in\{70,100,500\}$ (whereas substituting the large-$b$ limit $2.1231$ gives $2{,}719$ correct, $0$ wrong, and $11$ miscoverages). To isolate the role of $c=2.05$ versus the overlap spread $Q$, evaluating \OneFit{} at $c=z_{0.975}$ yields $4{,}663$ correct and $4$ wrong decisions with $253$ miscoverages ($2.41\%$, stable FlightDelays F1--F3: $2{,}202$ correct, $1$ wrong), compared with $4{,}471$ correct, $4$ wrong, and $189$ miscoverages ($1.80\%$, F1--F3: $2{,}100$ correct, $1$ wrong) at $c=2.05$. Both exceed fixed $1.453$ ($1{,}730$ correct, $0$ wrong) on F1--F3.

\begin{table}[!ht]
\centering
\caption{Primary near-tie scoring and isolated sign-only sensitivity counts across the seven-pair and $96$-setting fresh tabular ($K\in\{5,10\}$) benchmarks.}
\label{tab:sign-sensitivity}
\scriptsize
\setlength{\tabcolsep}{2.4pt}
\begin{tabular}{@{}llrrrrrl@{}}
\toprule
 & & \multicolumn{2}{c}{Primary} & \multicolumn{3}{c}{Sign-only} & \\
\cmidrule(lr){3-4}\cmidrule(lr){5-7}
Benchmark & Method & Corr. & Wrg. & Corr. & Wrg. & Undec. & Notes \\
\midrule
Primary $7$ pairs & \OneFit{} ($c=2.05$) & $4{,}471$ & $4$ & $4{,}471$ & $4$ & $6{,}025$ & $189$ miscov.\ ($1.80\%$) \\
($10{,}500$ trials) & \OneFit{} ($c=z_{0.975}$) & $4{,}663$ & $4$ & $4{,}663$ & $4$ & $5{,}833$ & $253$ miscov.\ ($2.41\%$) \\
 & Finite-$b$ guar.\ $\SEmult$ & $2{,}706$ & $0$ & $2{,}706$ & $0$ & $7{,}794$ & Recomputed per $b$ ($11$ miscov.) \\
 & Fixed $1.453$ & $4{,}449$ & $8$ & $4{,}450$ & $7$ & $6{,}043$ & Diff: F4 $N=5{,}000$ trial \#416 \\
 & Direction-only $1.25$ & $5{,}231$ & $23$ & $5{,}235$ & $19$ & $5{,}246$ & Uncalibrated control \\
\midrule
Fresh $96$-setting & \OneFit{} & $8{,}569$ & $70$ & $8{,}584$ & $55$ & $20{,}161$ & Squared or Brier loss \\
($28{,}800$ trials) & Fixed $\mK$ & $8{,}853$ & $134$ & $8{,}872$ & $115$ & $19{,}813$ & $\OneFit{}-\mK$: $-284$ corr., $-64$ wrg. \\
 & Direction-only $1.25$ & $9{,}360$ & $308$ & $9{,}415$ & $253$ & $19{,}132$ & Uncalibrated control \\
 & Naive $\pm$ & $10{,}250$ & $770$ & --- & --- & --- & Baseline without refitting \\
 & Finite-$b$ guar.\ $\SEmult$ & $8{,}447$ & $31$ & $8{,}450$ & $28$ & $20{,}322$ & Worst-case bound without refitting \\
 & Two-sided stopping & $8{,}672$ & $92$ & $8{,}689$ & $75$ & $20{,}036$ & High-end stop ($c=1.96$) \\
\bottomrule
\end{tabular}
\end{table}

Table~\ref{tab:f4-onesided} reports the one-sided $\alpha=0.05$ evaluation on measured unstable pair F4 ($1{,}500$ trials testing whether the unstable neural network $A$ beats deep RF $B$: $286$ non-improvements and $1{,}214$ improvements). Each rule uses its own one-sided $\alpha=0.05$ critical constant ($z_{0.95}\approx 1.64485$ times $m$, $t_{0.95,9}\approx 1.83311$ for Nadeau--Bengio, and the normal-scaled heuristic $2.05\,z_{0.95}/z_{0.975}\approx 1.72041$ for \OneFit{}, rather than a separate one-sided quadratic-chaos quantile). On F4 (squared loss), the bounded-loss certificate triggers on $0/1{,}500$ trials.

\begin{table}[!ht]
\centering
\caption{One-sided $\alpha=0.05$ evaluation on measured FlightDelays unstable pair F4 ($1{,}500$ trials testing whether NN beats deep RF, with bounded-loss certificate triggering $0/1{,}500$ times). Within-fold and pooled variance baselines correspond to Theorems~4 and~5 of \citet{bayle2020cross}. Bold marks the two rules sharing global expected variance control $\E[\hat V]\ge V$.}
\label{tab:f4-onesided}
\small
\begin{tabular}{@{}lrrrrr@{}}
\toprule
Procedure & False ($/286$) & False ($\%$) & Wilson $95\%$ CI & Detect ($/1{,}214$) & Detect ($\%$) \\
\midrule
Naive $\pm$ (within-fold var.) & $54$ & $18.9$ & $[14.8\%, 23.8\%]$ & $97$ & $8.0$ \\
Pooled out-of-fold variance & $54$ & $18.9$ & $[14.8\%, 23.8\%]$ & $97$ & $8.0$ \\
Direction-only $1.25$ (no refit) & $29$ & $10.1$ & $[7.2\%, 14.2\%]$ & $42$ & $3.5$ \\
Nadeau--Bengio corrected $t$ & $18$ & $6.3$ & $[4.0\%, 9.7\%]$ & $25$ & $2.1$ \\
Fixed $1.453$ (no refit) & $15$ & $5.2$ & $[3.2\%, 8.5\%]$ & $23$ & $1.9$ \\
\textbf{\OneFit{}} & $\mathbf{4}$ & $\mathbf{1.4}$ & $[0.5\%, 3.5\%]$ & $\mathbf{10}$ & $\mathbf{0.8}$ \\
\textbf{No-refit bound $\SEmult$} & $\mathbf{1}$ & $\mathbf{0.3}$ & $[0.1\%, 2.0\%]$ & $\mathbf{1}$ & $\mathbf{0.1}$ \\
\bottomrule
\end{tabular}
\end{table}

Tables~\ref{tab:h2-loss-swap} and~\ref{tab:fresh-pools} give the complete H2 rescoring breakdown ($1{,}500$ trials, where $3/1{,}500$ trials have zero width for both rules under $0\text{--}1$ loss, and \OneFit{} minus fixed $1.453$ miscoverage shifts from $+3$ to $+50$ under Brier and $+49$ under log loss) and the per-pool breakdown of the $96$-setting fresh tabular benchmark. On tree-based H3, fixed $1.453$ already decides $1{,}492/1{,}500$ (Brier) and $1{,}490/1{,}500$ (log), leaving only $8$ and $10$ trials of headroom, where \OneFit{} records net correct differences of $-3$ and $-1$.

\begin{table}[!ht]
\centering
\caption{H2 (logistic regression vs.\ neural network, no trees) evaluated on identical $1{,}500$ trials of predicted probabilities under $0\text{--}1$, Brier, and log losses. Under $0\text{--}1$ loss, both rules have zero width on $3/1{,}500$ trials ($885/1{,}497 = 59.1\%$ of positive-width trials, $885/1{,}500 = 59.0\%$ overall).}
\label{tab:h2-loss-swap}
\small
\begin{tabular}{@{}lrrr@{}}
\toprule
Metric & $0\text{--}1$ loss & Brier loss & Log loss \\
\midrule
\multicolumn{4}{@{}l}{\textit{Fixed $1.453$ ($1{,}500$ trials)}} \\
\quad Correct & $976$ & $1{,}184$ & $1{,}183$ \\
\quad Wrong & $0$ & $1$ & $1$ \\
\quad Undecided & $524$ & $315$ & $316$ \\
\quad Miscoverage count ($/1{,}500$) & $25$ & $12$ & $12$ \\
\midrule
\multicolumn{4}{@{}l}{\textit{\OneFit{} ($1{,}500$ trials)}} \\
\quad Correct & $818$ & $1{,}388$ & $1{,}389$ \\
\quad Wrong & $0$ & $1$ & $1$ \\
\quad Undecided & $682$ & $111$ & $110$ \\
\quad Miscoverage count ($/1{,}500$) & $28$ & $62$ & $61$ \\
\midrule
Correct diff (\OneFit{} $-$ Fixed) & $-158$ & $+204$ & $+206$ \\
Miscoverage diff (\OneFit{} $-$ Fixed) & $+3$ & $+50$ & $+49$ \\
Median width ratio (\OneFit{} $/$ Fixed) & $1.075$ & $0.765$ & $0.765$ \\
Median $Q/\hat D$ & $1.231$ & $0.129$ & $0.129$ \\
Positive-width trials with \OneFit{} wider ($\%$) & $59.1$ & $0.0$ & $0.0$ \\
Zero-width trials (both rules) & $3$ & $0$ & $0$ \\
Median true SNR ($|\theta_{\mathrm{ref}}|/\mathrm{SD}$) & $3.14$ & $3.92$ & $3.92$ \\
\bottomrule
\end{tabular}
\end{table}

\begin{table}[!ht]
\centering
\caption{Per-pool breakdown of the $96$-setting fresh tabular benchmark ($3{,}600$ comparisons per pool, $28{,}800$ total, squared or Brier loss, primary scoring). Differences report \OneFit{} minus Fixed $\mK$.}
\label{tab:fresh-pools}
\footnotesize
\begin{tabular}{@{}lrrrrrr@{}}
\toprule
 & \multicolumn{2}{c}{\OneFit{}} & \multicolumn{2}{c}{Fixed $\mK$} & \multicolumn{2}{c}{\OneFit{}$-\mK$} \\
\cmidrule(lr){2-3}\cmidrule(lr){4-5}\cmidrule(lr){6-7}
Pool ($3{,}600$ each) & Corr. & Wrg. & Corr. & Wrg. & Corr. & Wrg. \\
\midrule
FPS & $1{,}804$ & $7$ & $1{,}806$ & $12$ & $-2$ & $-5$ \\
HEPMASS & $1{,}806$ & $0$ & $1{,}816$ & $15$ & $-10$ & $-15$ \\
MSLR & $125$ & $30$ & $226$ & $37$ & $-101$ & $-7$ \\
Porto Seguro & $59$ & $8$ & $96$ & $9$ & $-37$ & $-1$ \\
Rossmann & $1{,}760$ & $9$ & $1{,}818$ & $14$ & $-58$ & $-5$ \\
SF Police & $6$ & $6$ & $30$ & $24$ & $-24$ & $-18$ \\
SUSY & $1{,}206$ & $5$ & $1{,}253$ & $9$ & $-47$ & $-4$ \\
hls4ml & $1{,}803$ & $5$ & $1{,}808$ & $14$ & $-5$ & $-9$ \\
\midrule
All $8$ pools ($28{,}800$ total) & $8{,}569$ & $70$ & $8{,}853$ & $134$ & $-284$ & $-64$ \\
\bottomrule
\end{tabular}
\end{table}

\subsection{Decision Transitions and Bounded-Loss Certificate Attribution}
\label{app:transitions-cert}

On the $96$-setting fresh tabular benchmark ($28{,}800$ per-trial records), comparing \OneFit{} against fixed $\mK$ per trial under primary scoring shows that both decide correctly on $8{,}506$ trials, both err on $34$, both abstain on $19{,}714$, fixed $\mK$ alone decides on $447$ trials ($347$ correct, $100$ wrong), and \OneFit{} alone decides on $99$ trials ($63$ correct, $36$ wrong), yielding $348$ fewer decisions overall ($-284$ correct, $-64$ wrong). Comparing \OneFit{} against two-sided stopping ($c=1.96$) gives Table~\ref{tab:transitions}: on all $18{,}091$ low-end trials both abstain (low-end stopping lies strictly on the diagonal across all $28{,}800$ trials), while on the $8{,}478$ high-end trials ($a>h_g$), \OneFit{} decides identically on $8{,}353$ trials and abstains on $125$ ($103$ correct and $22$ wrong under primary scoring, $105$ same-sign and $20$ opposite-sign under sign-only).

\begin{table}[!ht]
\centering
\caption{Exact $3\times 3$ directional decision transition matrix (\OneFit{} rows vs.\ two-sided stopping columns, $c=1.96$) on the $96$-setting fresh tabular benchmark ($28{,}800$ trials). Low-end stopping agrees with \OneFit{} on all $28{,}800$ trials.}
\label{tab:transitions}
\small
\begin{tabular}{@{}lrrrrrr@{}}
\toprule
 & \multicolumn{3}{c}{Primary scoring ($|\theta_{\mathrm{ref}}|\le 2\,\SE_{\mathrm{ref}}$ wrong)} & \multicolumn{3}{c}{Sign-only scoring (no near-tie penalty)} \\
\cmidrule(lr){2-4}\cmidrule(lr){5-7}
\OneFit{} $\backslash$ Two-sided stop & Correct & Wrong & Undecided & Correct & Wrong & Undecided \\
\midrule
Correct & $8{,}569$ & $0$ & $0$ & $8{,}584$ & $0$ & $0$ \\
Wrong & $0$ & $70$ & $0$ & $0$ & $55$ & $0$ \\
Undecided & $103$ & $22$ & $20{,}036$ & $105$ & $20$ & $20{,}036$ \\
\bottomrule
\end{tabular}
\end{table}

Excess miscoverage stems from three distinct mechanisms:
\begin{itemize}[leftmargin=1.4em]
\item \emph{Discrete $0\text{--}1$ variance collapse:} Near ties under bounded discrete $0\text{--}1$ loss can collapse within-fold variance, and prepending the no-refit bounded-loss certificate of Appendix~\ref{app:zero-one-cert} prevents this failure (dropping significant undercoverage flags across $60$ ten-fold $0\text{--}1$ diagnostic settings from $18/60$ to $0/60$ for both fixed $1.453$ and \OneFit{}). On the primary seven pairs (Table~\ref{tab:main-results}A), studentized rules run without the certificate, while in archived logs the certificate triggers on $82/4{,}500$ HIGGS trials (all on H2: $75$ at $N=700$, $7$ at $N=1{,}000$, $0$ miscoverages), shifting $10{,}500$-trial totals to \OneFit{} $4{,}464$ correct and $4$ wrong ($176$ miscoverages) vs.\ fixed $1.453$ $4{,}447$ correct and $8$ wrong ($142$ miscoverages) and leaving the $1{,}400$-trial nested subset unchanged ($477$ vs.\ $481$ correct, $1$ wrong each).
\item \emph{Cross-fold covariance amplification:} Controlled in expectation by both $(1+\mu_{K,b})\hat D$ and $\hat D+Q$, with exact ten-fold crossings in Table~\ref{tab:p61-thresholds}.
\item \emph{Non-Gaussian and post-selection tails:} Not removed by expected variance control alone (Proposition~\ref{prop:cov-ce}).
\end{itemize}

\subsection{$96$-Setting Lead-Size Breakdown}
\label{app:gap-f5}

\begin{figure}[!ht]
\centering
\includegraphics[width=0.86\textwidth]{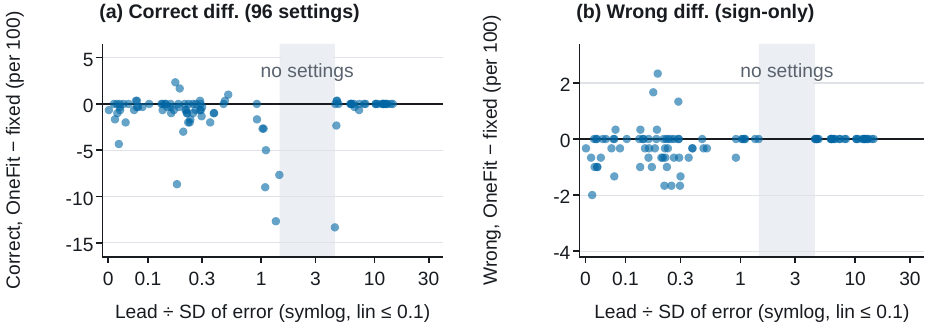}
\caption{\textbf{Sign-only decision differences across the $96$-setting fresh tabular benchmark.} Across $8$ pools ($300$ trials per setting, $K\in\{5,10\}$ vs.\ fixed $\mK\in\{1.500,1.453\}$), panels plot $\OneFit{}-\text{fixed}$ per $100$ trials vs.\ normalized true lead $|\theta_{\mathrm{ref}}|/\mathrm{SD}(\hat\Delta-\theta)$ (symlog x-axis, linear inside $0.1$). The $68$ low-lead settings ($\le 1.4435$) sum to $-240$ correct and $-60$ wrong, and the $28$ high-lead settings ($\ge 4.4626$) sum to $-48$ correct and $0$ wrong. No sampled settings fall inside $[1.45,4.45]$.}
\label{fig:confirm96-gap}
\end{figure}

Figure~\ref{fig:confirm96-gap} plots setting-level differences $\OneFit{} - \text{fixed }\mK$ under sign-only scoring ($300$ trials per setting, totals $-288$ correct and $-60$ wrong across all $96$ settings, distinct from Table~\ref{tab:main-results}B's primary near-tie totals $-284$ and $-64$, with fixed $\mK$ also leading in every one of the $8$ pools under sign-only scoring) against normalized true lead $|\theta_{\mathrm{ref}}|/\mathrm{SD}(\hat\Delta-\theta)$ (symlog scale, linear inside $0.1$). Exactly $68$ settings lie below $1.4435$ (sign-only totals $-240$ correct, $-60$ wrong) and $28$ settings lie at or above $4.4626$ (sign-only totals $-48$ correct, $0$ wrong), leaving $[1.45,4.45]$ empty. That gap reflects the sampled settings rather than a prespecified switching threshold.

\subsection{Recomputation Scope and Software Reproducibility}
\label{app:cvtrace}

Verification follows three tiers matching the archived experimental records: (i) counts, paired bootstrap intervals ($40{,}000$ resamples within $(\text{dataset}, N)$ strata for the seven-pair marginal $97.5\%$ CIs $[-0.45,+0.88]$ and $[-0.10,+0.01]$), paired \citet{xu2026comparing} summaries, and $3\times 3$ transitions on the seven-pair, $96$-setting fresh tabular, matched nested-CV, and synthetic sparse benchmarks were recomputed deterministically from archived per-trial records (and paired summary statistics in \texttt{xu2026\_same\_data.json}) using exact $z_{0.975}=\Phi^{-1}(0.975)\approx 1.959964$ (truncating to $1.96$ shifts only trial $267$ of F4 at $N=700$, changing guaranteed miscoverages from $11$ to $10$), (ii) algebraic counterexamples, generating-polynomial identities, $2^N$ state enumerations ($K=2,b\le 8$), and the Theorem~\ref{thm:nested-ols} probability certificates were checked by deterministic directed-rounding, integer-arithmetic, and rational-arithmetic scripts, and (iii) \codereponote.

\end{document}